%% file: main.tex
\RequirePackage{fix-cm}
\documentclass{article}

\usepackage{ncsu_lab}

\usepackage{amsmath,amssymb}
\usepackage{booktabs}
\usepackage{multirow}
\usepackage{longtable}
\usepackage{array}
\usepackage{tabularx}

\projectlogo[0.46in]{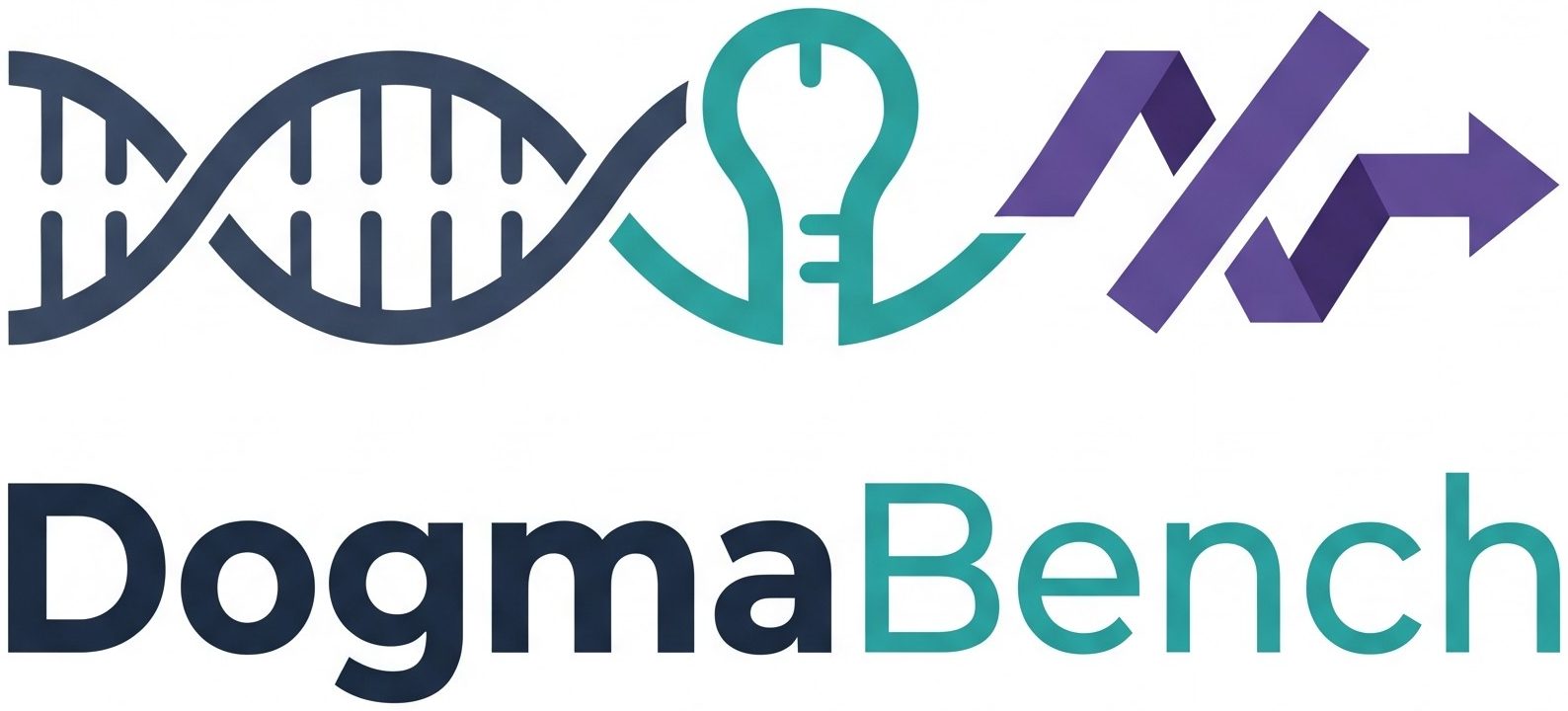}
\addlogo{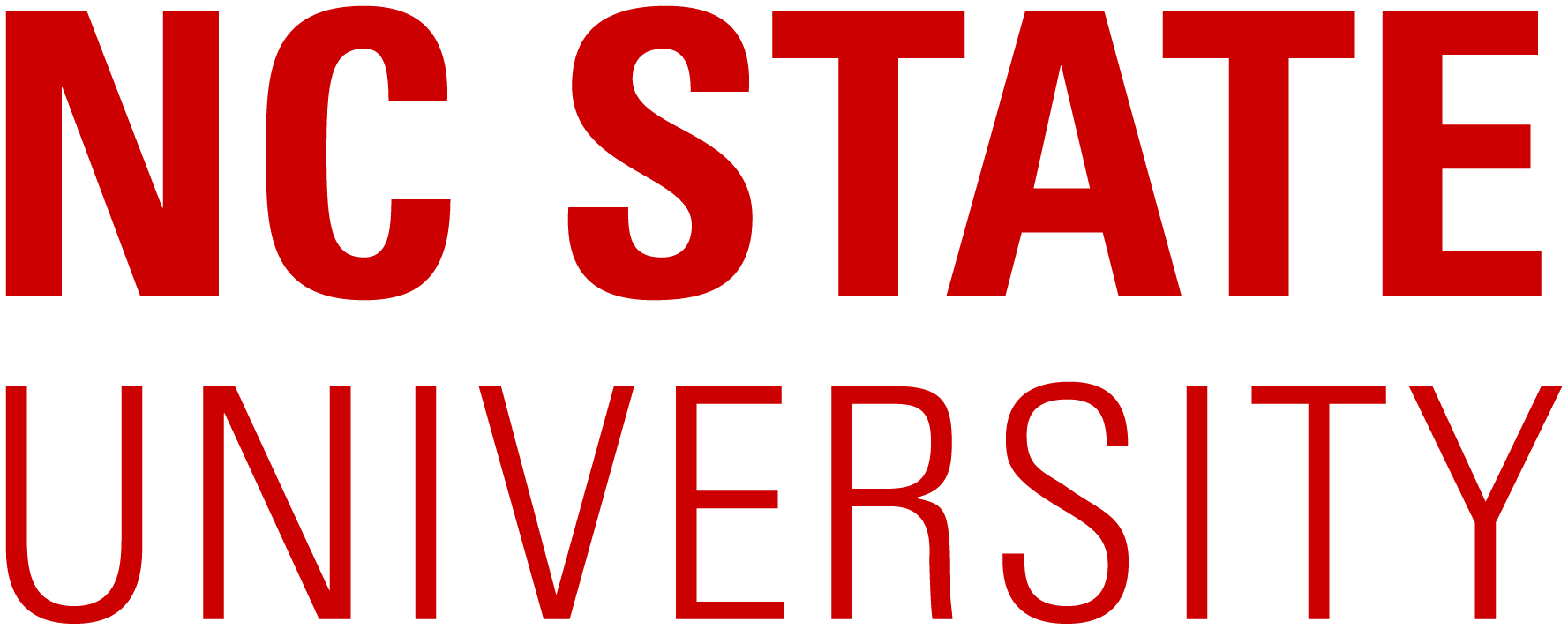}
\addlogo[0.42in]{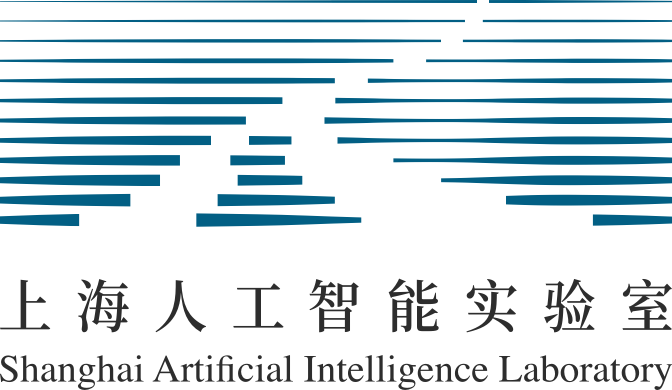}

\title{DogmaBench: Evaluating AI Agents on Cross-Modal\\
       Biomolecular Research Across the Central Dogma}
\runningtitle{DogmaBench: Evaluating AI Agents on Cross-Modal Biomolecular Research Across the Central Dogma}

\author{%
  Xiangyu Wen\textsuperscript{1} \And
  Ruizhe Chen\textsuperscript{2} \And
  Hengrui Gu\textsuperscript{1} \And
  Haowen Xu\textsuperscript{2} \And
  Xuchen Li\textsuperscript{1} \AND
  Yujing Bian\textsuperscript{1} \And
  Kun Li\textsuperscript{2} \And
  Xia Hu\textsuperscript{2} \And
  Wenlong Zhang\textsuperscript{2} \And
  Kaixiong Zhou\textsuperscript{1,\dag}
}
\affiliations{%
  \textsuperscript{1}North Carolina State University \\
  \textsuperscript{2}Shanghai Artificial Intelligence Laboratory\\[2pt]
}
\correspondence{%
  \textsuperscript{\dag}Corresponding author:
  \href{mailto:kzhou22@ncsu.edu}{\texttt{kzhou22@ncsu.edu}}}

\addmeta[\faGithub]{GitHub}{\href{https://github.com/SEEK-Bio/DogmaBench}{https://github.com/SEEK-Bio/DogmaBench}}
\addmeta[\metaicon{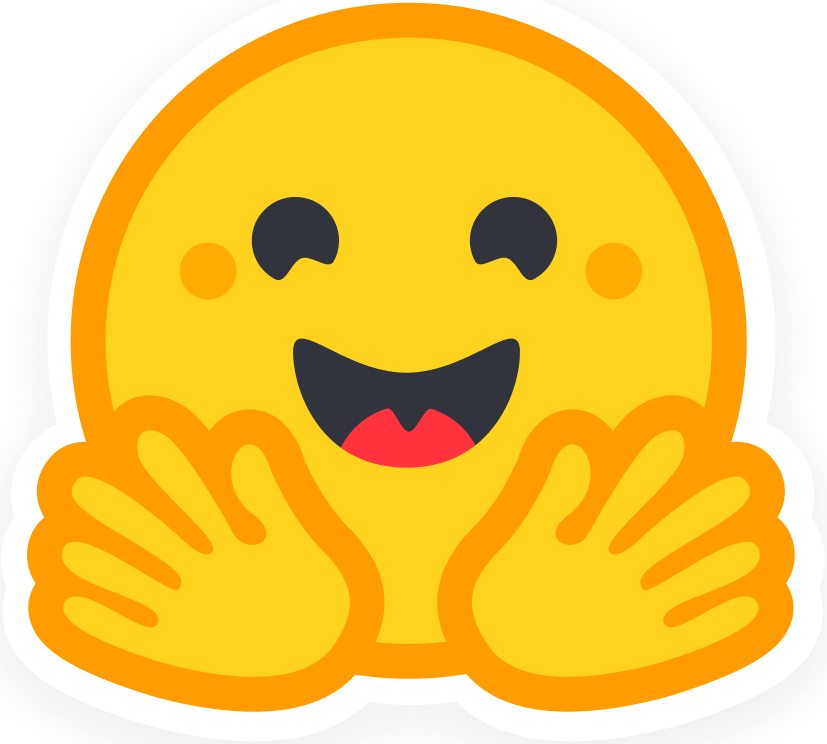}]{Dataset}{\href{https://huggingface.co/datasets/SEEK-Bio/DogmaBench}{https://huggingface.co/datasets/SEEK-Bio/DogmaBench}}
\addmeta[\metaicon{logos/hf-logo.png}]{Trajectories}{\href{https://huggingface.co/datasets/SEEK-Bio/DogmaBench-Trajectories}{https://huggingface.co/datasets/SEEK-Bio/DogmaBench-Trajectories}}
\addmeta[\faGlobe]{Leaderboard}{\href{https://dogmabench.com/}{https://dogmabench.com/}}

\hypersetup{
  pdftitle={DogmaBench: Evaluating AI Agents on Cross-Modal Biomolecular Research Across the Central Dogma},
  pdfauthor={Xiangyu Wen, Ruizhe Chen, Hengrui Gu, Haowen Xu, Xuchen Li, Yujing Bian, Kun Li, Xia Hu, Wenlong Zhang, Kaixiong Zhou},
  pdfsubject={Benchmarking AI agents on biomolecular research across the Central Dogma},
  pdfkeywords={AI agents, scientific discovery, biomolecular research, Central Dogma, DogmaBench}
}


\begin{document}

\maketitle

\input{sections/abstract}

\input{sections/introduction}
\input{sections/benchmark}
\input{sections/results}
\input{sections/frontier}
\input{sections/discussion}
\input{sections/conclusion}

\bibliographystyle{plainnat}
\bibliography{sections/references}

\newpage
\appendix

\input{sections/appendix_stats}

\input{sections/appendix_hygiene}

\clearpage
\input{sections/appendix_catalog}

\input{sections/appendix_specs}

\end{document}

%% file: sections/abstract.tex
\begin{abstract}
The Central Dogma of molecular biology---governing how genetic information flows across DNA, RNA, and protein and how these molecules work together in complexes---underpins modern biology and medicine, from mRNA therapeutics and genome editors to engineered proteins. Yet it remains unclear whether AI agents can carry out real biomolecular research and design across these modalities, because existing benchmarks focus largely on static questions, general science, single-domain protein tasks, or closed grading rubrics. We introduce \textbf{DogmaBench}, an open-source benchmark of 46 long-horizon tasks built from published wet-lab experiments across DNA, RNA, protein, and cross-modal complexes, evaluated in isolated containers with offline verification. Across 15 frontier agent configurations from eight organizations, the top system (Codex / GPT-6.2 Astra) solves 67.4\% of tasks, followed by GPT-6 Astra (63.0\%) and GPT-6.1 Terra (56.5\%), while several strong coding models solve under 30\%. Comparing binary task resolution with Scientific Completion shows that coding skill alone does not guarantee scientific validity: agents routinely build working software pipelines yet miss key biophysical constraints. Controlled context-window experiments on DeepSeek V4.1 Flash and GPT-6.1 Terra, together with molecular case studies, further show how context compaction, agent working styles, and physical blind spots shape current scientific agents.
\end{abstract}

%% file: sections/introduction.tex
\section{Introduction}
\label{sec:intro}

The Central Dogma of molecular biology---describing how genetic information moves from DNA to RNA to protein and how these molecules act together in macromolecular assemblies---guides modern biology and medicine. Designing a high-translation mRNA sequence \citep{sample2019utr}, programming a bridge-RNA genome editor \citep{durrant2024bridge}, or engineering a stable protein or base editor \citep{tsuboyama2023megascale,richter2020abe8e} all depend on understanding and shaping these molecular relationships.
Despite its scientific significance, investigating these molecular relationships remains labor-intensive and computationally demanding. Researchers must integrate heterogeneous experimental measurements---from sequencing counts, chemical probing profiles~\citep{liu2023glori}, and kinetic traces to 3D structures---while removing assay noise, censoring, and batch artifacts, modeling coupled interactions under competing physical constraints, and validating predictions on held-out biological splits. When predictions fail to generalize, researchers often revisit earlier decisions about data processing and modeling. These repeated rounds of analysis require specialized expertise and can slow the pace of biomolecular discovery.

Recent advances in AI agents offer a promising way to accelerate this work. Agents can plan analyses, write code, use scientific tools, and revise their approach as results emerge. AI agents have shown rapid progress on software-engineering and command-line benchmarks~\citep{jimenez2024swebench,merrill2026terminalbench} alongside specialized olympiad geometry reasoning~\citep{trinh2024alphageometry}. Yet it remains unclear how well these skills transfer to end-to-end biomolecular research, particularly when agents must integrate evidence across DNA, RNA, and proteins. For example, an agent may correctly implement a model yet misinterpret how a change in an RNA sequence affects protein production. Assessing these capabilities requires a benchmark that spans the full research workflow, from analyzing raw experimental data to selecting candidates for validation. By evaluating both intermediate decisions and final outcomes, such a benchmark can reveal where agents fail and guide efforts to improve their reliability. However, existing benchmarks leave three important gaps in evaluating AI agents for biomolecular research (Table~\ref{tab:benchmark_comparison}).

\begin{figure*}[!t]
\centering
\includegraphics[width=\textwidth]{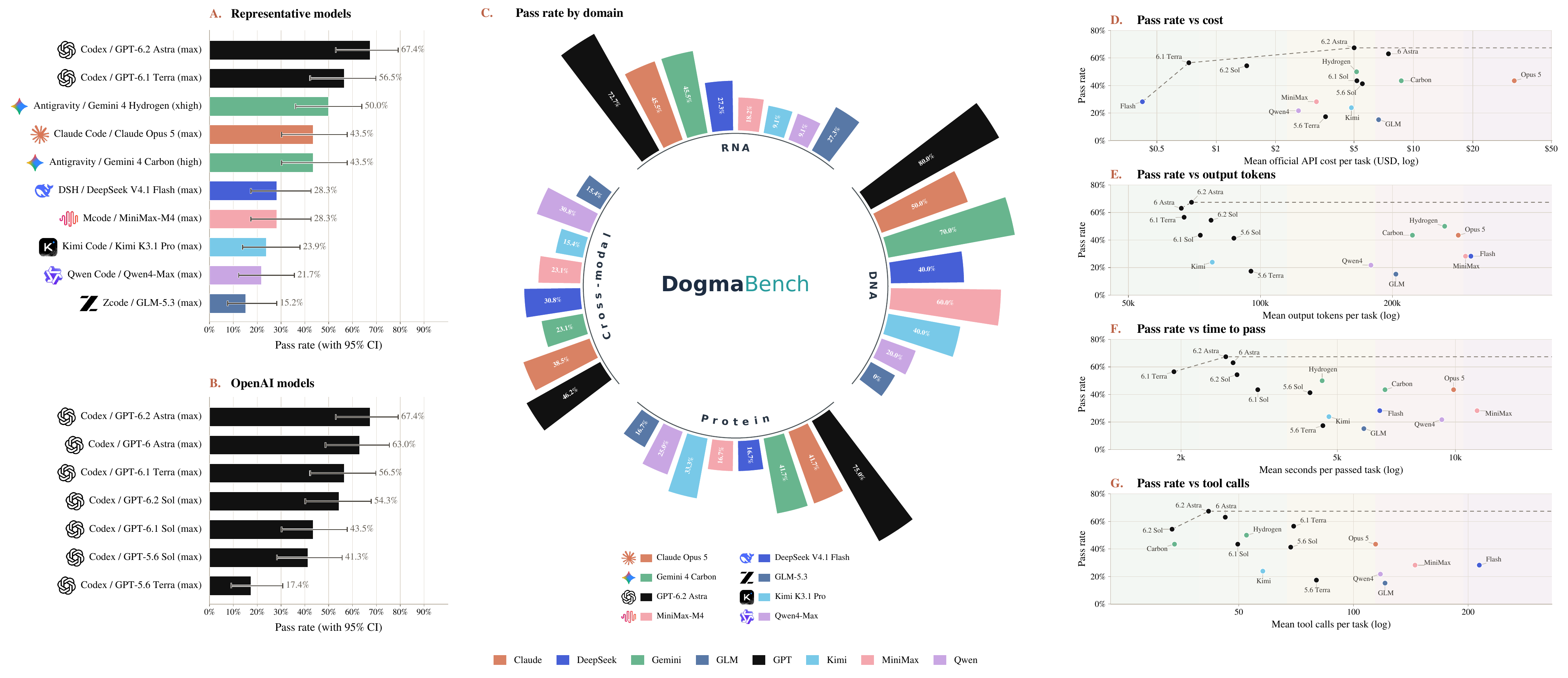}
\vspace{-4pt}
\caption{End-to-end evaluation of 15 frontier LLM agent configurations across all 46 \textbf{DogmaBench} tasks under a standardized two-container protocol, measuring Pass@1 (with two-sided 95\% Wilson confidence intervals) across 10 representative configurations from 8 model families (\textbf{A}) and 7 OpenAI model configurations (\textbf{B}). Panel \textbf{C} breaks down domain-stratified Pass@1 across the four Central Dogma categories---DNA (10 tasks), RNA (11 tasks), Protein (12 tasks), and Cross-Modal (13 tasks)---for 8 model-family representatives, while Panels \textbf{D--G} show resource-efficiency trade-offs against mean official API cost (\textbf{D}), output tokens (\textbf{E}), active solver time per passed task (\textbf{F}), and container tool calls (\textbf{G}).}
\label{fig:main}
\vspace{-4pt}
\end{figure*}

\noindent\textbf{First, limited biological coverage.} General-purpose scientific benchmarks span diverse disciplines but provide insufficient coverage of biomolecular reasoning across the Central Dogma~\citep{tbs2026science,zhou2026asibench,sun2026agentsexam,luo2026ai4scibenchendtoendsciencetasks}.

\noindent\textbf{Second, fragmented research workflows.} Existing biological benchmarks predominantly focus on individual molecular modalities, specialized scientific tasks, or forward prediction~\citep{mitchener2025bixbench,hybiobench2026,huang2026generalpurposelanguagemodelspredict,zheng2026dreamfoldingbench}. Few integrate experimental data analysis, cross-modal modeling, and molecular design within a single workflow.

\noindent\textbf{Third, limited reproducibility and verification.} Restricted access to evaluation environments and grading scripts can hinder independent verification of agent-generated software~\citep{liu2026lifescibench,li2026genebenchpro,frontierbioml2026,banerjee2026biobenchhard}. Evaluating static outputs alone also leaves open whether the software produces biologically consistent results on new inputs.

\noindent Collectively, these limitations leave three fundamental questions largely unanswered.

\noindent\textbf{RQ1. End-to-end research capability.} \emph{Can AI agents independently execute complete biomolecular research workflows across DNA, RNA, proteins, and their coupled interactions?}

\noindent\textbf{RQ2. Capability transfer.} \emph{To what extent do general coding and scientific reasoning capabilities translate into accurate biomolecular modeling and design?}

\noindent\textbf{RQ3. Reproducibility and scientific validity.} \emph{Do agent-generated solutions remain reproducible, generalizable, and physically consistent when independently evaluated on unseen inputs and controlled perturbations?}

To address these challenges, we introduce \textbf{DogmaBench}, an open-source benchmark for systematically evaluating AI agents on end-to-end biomolecular research across the Central Dogma. DogmaBench comprises 46 long-horizon research tasks derived from published experimental studies, spanning DNA (10), RNA (11), proteins (12), and cross-modal molecular complexes (13). To our knowledge, DogmaBench is the first open benchmark to jointly evaluate cross-modal biomolecular reasoning, end-to-end scientific workflows, and executable reproducibility across these molecular modalities. Each task challenges agents to independently navigate interconnected stages of scientific research, from processing raw experimental measurements to predictive modeling and molecular design. Our evaluation framework jointly assesses scientific accuracy, intermediate progress, and the reproducibility and physical consistency of agent-generated solutions.

We systematically evaluate 15 AI agent configurations across eight organizations. Our results reveal that end-to-end biomolecular research remains challenging for current agents, with Pass@1 ranging from 15.2\% to 67.4\%. DogmaBench rankings correlate only moderately with Terminal-Bench rankings (Spearman $\rho = 0.55$), suggesting that strong coding capabilities alone are insufficient for reliable biomolecular research. Molecular case studies further reveal that agents can produce executable software while overlooking critical biophysical constraints. We also find that agent harnesses and context management substantially influence research performance and computational efficiency, with larger context windows yielding model-dependent benefits.

\ifdim\dimexpr\pagegoal-\pagetotal\relax<5\baselineskip\newpage\fi
\noindent\textbf{In summary, our contributions are threefold.}\nopagebreak
\begin{itemize}
  \item \textbf{A comprehensive benchmark for biomolecular research across the Central Dogma.} We introduce DogmaBench, comprising 46 end-to-end research tasks grounded in primary experimental data across DNA, RNA, proteins, and their cross-modal interactions. We publicly release the benchmark alongside 13 development tasks and 1,012 evaluation trajectories (covering the 15 main-text configurations and seven context-window ablations) to facilitate reproducible research and future agent development.

  \item \textbf{A scientifically grounded and reproducible evaluation framework.} We develop an execution-based evaluation framework that combines end-to-end task resolution with intermediate scientific progress, independently verifying the accuracy, generalizability, reproducibility, and physical consistency of agent-generated solutions.

  \item \textbf{A systematic characterization of AI agents in biomolecular research.} We investigate how general coding and scientific reasoning capabilities transfer to biomolecular research, revealing a persistent gap between successful software execution and biological validity. Through controlled experiments and molecular case studies, we identify scientific failure modes and provide empirical guidance for developing more reliable and efficient research agents.
\end{itemize}

%% file: sections/benchmark.tex
\section{The DogmaBench Benchmark}
\label{sec:benchmark}
Table~\ref{tab:benchmark_comparison} compares \textbf{DogmaBench} against recent agent benchmarks across three levels of scope. At the broadest level, general science suites (top block) test code execution across many disciplines but include too few molecular biology workflows to evaluate cross-modal modeling and design. Within the life sciences (middle block), open benchmarks focus mainly on notebook questions, biomedical analysis, or static forward-prediction files, while industrial suites keep full task packages, test splits, or grading scripts closed or gated. At the narrowest level, specialized benchmarks (bottom block) dive into a single structural technique or curated variant table without linking raw assay cleaning to downstream candidate design. \textbf{DogmaBench} bridges these three levels by evaluating complete, executable workflows from primary wet-lab measurements to predictive modeling and molecular design across DNA, RNA, proteins, and cross-modal complexes.

In practice, each task mirrors a self-contained dry-lab project from a published study. The agent receives anonymized raw experimental files inside a containerized workspace~\citep{merrill2026terminalbench,tbs2026science}, domain tools, and a concise scientific goal without a prescribed modeling recipe or access to private test splits, and works autonomously for up to 8 hours using CPUs and GPUs. An isolated offline verifier then grades both the submitted outputs and the agent's standalone prediction scripts on held-out experimental splits. All 46 canonical tasks (alongside 13 archived development tasks) and full evaluation trajectories are publicly released for reproducible benchmarking.

\begin{table}[h]
  \centering
  \caption{Comparison of \textbf{DogmaBench} with representative scientific and biological benchmarks across three levels of scope: general science (top), broad life sciences and bioinformatics (middle), and specialized single-modality or sub-problem tasks (bottom). \textit{Cross-Modal \& Design} indicates whether tasks model coupled interactions across the Central Dogma and evaluate molecular design or candidate triage beyond forward prediction; \textit{Public} reflects full open availability of task packages and verifiers as of December 2026.}
  \label{tab:benchmark_comparison}
  \footnotesize
  \setlength{\tabcolsep}{4.2pt}
  \renewcommand{\arraystretch}{1.12}
  \resizebox{\textwidth}{!}{%
  \begin{tabular}{lcccc}
    \toprule
    \textbf{Benchmark} & \textbf{Biological Scope} & \textbf{Agent Receives} & \textbf{Cross-Modal \& Design} & \textbf{Public} \\
    \midrule
    \textit{Terminal-Bench-Sci 0.1}~\citep{tbs2026science} & 19/70 Life Sci.\ (Partly Sim.) & Task Brief, Files \& Container & Partly & Yes \\
    \textit{Agents' Last Exam}~\citep{sun2026agentsexam} & 111/1.5K Life Sci.\ (55 Areas) & Task Brief, Data \& VM/Docker & No & Partly (122/1.5K) \\
    \textit{ASI-Bench}~\citep{zhou2026asibench} & 11 Broad Fields (Sparse Bio) & Research Goal, Data \& Sandbox & No & Yes \\
    \textit{AI4Sci-Bench}~\citep{luo2026ai4scibenchendtoendsciencetasks} & 27/100 Life Sci. & Raw Data, Public Data or Sim. & No & Partly (72/100, Gated) \\
    \midrule
    \textit{BixBench}~\citep{mitchener2025bixbench} & Bioinformatics (205 Qs) & Notebook Capsule \& Question & No & Yes \\
    \textit{BiomniBench}~\citep{Qu2026.05.12.724604} & Biomedical Data Analysis (100) & Prompt, Study Data \& Tools & No & Partly (50/100, Gated) \\
    \textit{HyBioBench}~\citep{hybiobench2026} & Microb., Omics \& ADMET (19) & Raw Assay Data \& Container & No (Forward Pred.) & Partly (17/19) \\
    \textit{LifeSciBench}~\citep{liu2026lifescibench} & 7 Life-Sci.\ Areas (750) & Prompt \& Static Lab Artifacts & Partly & No \\
    \textit{GeneBench-Pro}~\citep{li2026genebenchpro} & Genomics / Quant.\ Bio (129) & Staged Data \& Container & No & Partly (10/129) \\
    \textit{BioBench-Hard}~\citep{banerjee2026biobenchhard} & Omics, Spatial, Clin., Tx (80) & Instrument Files \& Sandbox & Partly & No \\
    \textit{FrontierBioML}~\citep{frontierbioml2026} & Prot/Ab/CRISPR ML (25, CPU) & Train/Test Tables \& Container & Partly (Selection) & Partly (4/25) \\
    \midrule
    \textit{MutaBench}~\citep{huang2026generalpurposelanguagemodelspredict} & Variants, Complexes \& ADMET & Curated Queries \& Feedback & Partly (Selection) & Yes \\
    \textit{Dream-Folding-Bench}~\citep{zheng2026dreamfoldingbench} & 3D Protein Folding (CASP16) & Sequence \& Offline Sandbox & No (Single Mod.) & Yes \\
    \textit{CryoAnalysisBench}~\citep{cort2026cryoanalysisbench} & Cryo-EM Maps/Models (100) & 2D Movies / Maps \& Container & No (Single Mod.) & No \\
    \textit{BioSecBench-Structure}~\citep{wang2026biosecstructure} & 3D Protein Char.\ (58) & PDB Structures \& Container & No (Single Mod.) & No (3 Examples) \\
    \midrule
    \textbf{DogmaBench (Ours)} & \textbf{DNA (10), RNA (11), PRO (12), XMOD (13)} & \textbf{Wet-Lab Data \& Container} & \textbf{Yes} & \textbf{Yes (with Trajectories)} \\
    \bottomrule
  \end{tabular}%
  }
\end{table}

\subsection{Task Composition and Scientific Capability Dimensions}
\label{sec:composition}

\begin{figure*}[h]
\centering
\includegraphics[width=\textwidth]{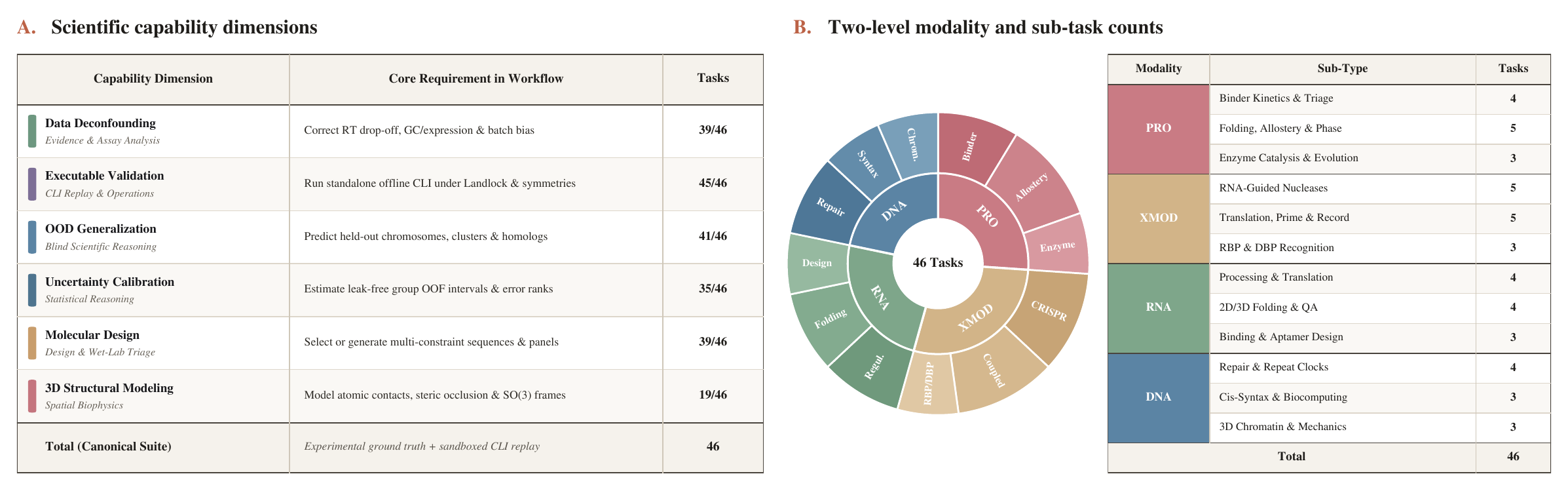}
\vspace{-4pt}
\caption{Composition of \textbf{DogmaBench} across scientific capabilities and Central Dogma modalities. (\textbf{A}) Coverage of six core scientific capability dimensions across the 46 canonical tasks. (\textbf{B}) Two-level breakdown of the 46 tasks across the four Central Dogma modalities---Protein (PRO), Cross-Modal (XMOD), RNA (RNA), and DNA (DNA)---and 12 biological workflow sub-types.}
\label{fig:overview}
\vspace{-4pt}
\end{figure*}

\textbf{DogmaBench (v0.1.0)} comprises 46 canonical tasks spanning the four molecular pillars of the Central Dogma and 12 biological workflow sub-types (Figure~\ref{fig:overview}B; summary catalog in Appendix~\ref{app:catalog} and representative task specifications in Appendix~\ref{app:cards}): \textbf{\textit{DNA}} (DNA repair and repeat-expansion clocks, cis-regulatory syntax and molecular memory, genome-scale DNA mechanics~\citep{basu2021cyclizability}, and 3D chromatin architecture), \textbf{\textit{RNA}} ($\text{m}^6\text{A}$ and polysome profiling~\citep{liu2023glori,sample2019utr}, 2D/3D structure folding and CASP16 quality assessment, direct-RNA nanopore currents, and riboswitch or tRNA design), \textbf{\textit{Protein}} (MegaScale folding stability~\citep{tsuboyama2023megascale} and allostery, binder kinetics and complex structure-guided steric-occlusion triage~\citep{abramson2024alphafold3}, and enzyme catalysis and multi-round TadA directed evolution~\citep{richter2020abe8e}), and \textbf{\textit{Cross-Modal Complexes}} (coupling nucleic acids and proteins across bridge-RNA~\citep{durrant2024bridge}, CRISPR, and TnpB nucleases, prime editing, ENGRAM DNA recorders, cotranslational folding, and cellular RBP~\citep{vannostrand2020encode} and DBP binding).

Rather than testing isolated sub-skills, each workflow ties together multiple capabilities under a shared biological objective. Figure~\ref{fig:overview}A groups the checks across our 46 tasks into six core capabilities: \textbf{\textit{Data Deconfounding}} (39/46 tasks; correcting reverse-transcription drop-off, expression bias, or assay batch effects), \textbf{\textit{Executable Validation}} (45/46 tasks; running standalone agent predictors offline on unseen inputs and basic physical symmetries), \textbf{\textit{OOD Generalization}} (41/46 tasks; predicting across held-out chromosomes, sequence clusters, or protein folds), \textbf{\textit{Uncertainty Calibration}} (35/46 tasks; estimating leak-free out-of-fold prediction intervals and error rankings), \textbf{\textit{Molecular Design}} (39/46 tasks; selecting or designing multi-constraint sequences and wet-lab panels), and \textbf{\textit{3D Structural Modeling}} (19/46 tasks; modeling atomic contacts, steric clashes, and 3D coordinate frames).

\subsection{Scientist-in-the-Loop Construction Pipeline}
\label{sec:pipeline}

\begin{figure*}[t]
\centering
\includegraphics[width=0.9\textwidth]{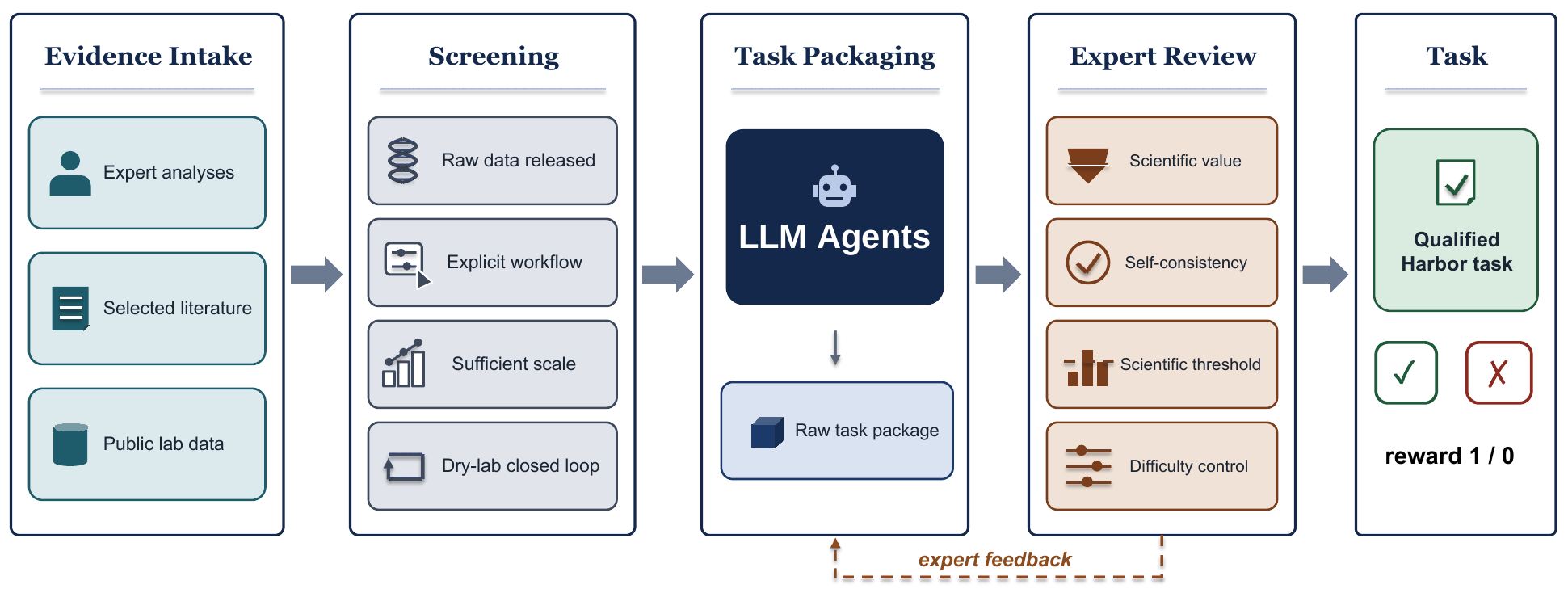}
\vspace{-4pt}
\caption{Overview of the \textbf{DogmaBench} construction pipeline. Human researchers first identify key research bottlenecks and screen published studies with public raw data and dry-lab closed loops. In the Task Packaging stage, LLM coding agents organize each study's data and modeling workflow into an initial raw task package, which passes through an iterative Expert Review loop---combining LLM-as-expert feedback, human scientists, and automated checks on scientific value, self-consistency, thresholds, and difficulty---before becoming a qualified Harbor-formatted task.}
\label{fig:pipeline}
\vspace{-4pt}
\end{figure*}

Turning published biological papers into runnable agent tasks is tricky: raw experimental files are messy, test splits must avoid leaking close homologs, and grading rules need to block biological shortcuts without forcing one specific modeling method. To handle these steps consistently, we built \textbf{DogmaBench} through a five-stage pipeline that pairs domain scientists with agent-assisted task packaging (Figure~\ref{fig:pipeline}).

\paragraph{Stages 1 \& 2: Evidence Intake and Literature Screening.}
We begin by consulting researchers to identify practical dry-lab problems from real scenarios. Guided by these topics, we screen peer-reviewed studies (primarily from \textit{Nature}, \textit{Science}, \textit{Cell}, and sister journals) against four criteria: (1) primary experimental data (such as sequencing counts, binding traces, or 3D structures) are openly available; (2) the study defines an explicit computational workflow; (3) the dataset is large enough to support meaningful held-out evaluation; and (4) the work includes a natural dry-lab closed loop---such as held-out scaffolds or chromosomes, multi-round selection, or follow-up validation---to ground downstream predictions and candidate ranking.

\paragraph{Stage 3: Agent-Assisted Task Packaging.}
For selected papers and public datasets, we use a mix of frontier coding agents across three model families---Codex with GPT-6 Astra, Claude Code with Claude Opus 5, and Antigravity with Gemini 4 Carbon---to draft an initial raw task package from each study. Instead of compressing the paper into a short Q\&A prompt, this packaging step retains the original experimental measurements, structures the end-to-end modeling and candidate-selection goal, and checks that data formats, physical units, and task claims stay aligned with the source study. Separating initial packaging from downstream task tuning helps preserve important experimental details before test splits and constraints are finalized.

\paragraph{Stages 4 \& 5: Iterative Review and Task Qualification.}
Each raw package then enters an iterative review loop combining cross-family LLM-as-expert reviewers, human scientists, and automated container checks (Figure~\ref{fig:pipeline}). Specifically, we run three distinct model families (GPT-6 Astra, Gemini 4 Carbon, and Claude Opus 5) independently on each candidate package to flag potential shortcuts, split leaks, or unclear instructions by consensus before human review. Reviewers check four points---scientific value, internal self-consistency, realistic evaluation thresholds, and appropriate task difficulty---and send revision notes back to the packaging stage whenever issues arise. Passing thresholds are anchored to quantitative metrics from the source papers rather than model outputs, and every released task must pass two independent reference implementations as well as final sign-off by human experts---preventing bias toward any single model family (for instance, on \texttt{T010}, all seven OpenAI runs achieve 0\% Pass@1 while multiple non-OpenAI agents pass end to end).

\subsection{Quality Control: Zero Leakage, Difficulty Control, and Grounded Rubrics}
\label{sec:qc}

To ensure that benchmark scores reflect genuine scientific reasoning rather than shortcuts or fragile evaluation rules, we enforce strict anti-leakage controls, calibrate task difficulty, and ground every rubric in published experimental baselines.

\paragraph{Zero Data and Prompt Leakage.}
We apply four safeguards so agents must solve each problem from the provided data rather than retrieving published solutions:
\begin{enumerate}
  \item \textbf{Objective-focused task prompts:} Instructions state the biological context, input file formats, physical constraints, and required output schemas, while omitting reference methods and internal grading thresholds unless a metric requires an exact mathematical definition.
  \item \textbf{Identifier anonymization:} Paper titles, authors, DOIs, database accessions (GEO, SRA, Zenodo, and PDB IDs), and recognizable gene or construct names are removed from prompts and tables and replaced with neutral identifiers, while keeping raw sequences, atomic coordinates, physical units, and missingness patterns intact.
  \item \textbf{Natural scientific framing:} Prompts avoid benchmark or testing cues so agents approach each task as an ordinary data-analysis problem rather than trying to infer grading scripts.
  \item \textbf{Open internet access with post-run trajectory auditing:} Unlike closed sandboxes limited to pre-installed libraries, agents can install standard scientific packages (such as Biopython, ViennaRNA, or scikit-learn) during execution just as in routine dry-lab work. After completion, an automated audit scans shell commands, URLs, reasoning logs, and generated code against withheld titles, accessions, and verification paths (Appendix~\ref{app:hygiene}); any unauthorized lookup voids the trial score.
\end{enumerate}

\paragraph{Anchoring and Scaling Task Difficulty.}
A useful benchmark task should neither yield to trivial heuristics nor fail capable models due to specification errors. During development, we verify that simple baselines (such as GC-content linear fits, additive-only mutation sums, or constant error intervals) fail each task, while an independent reference approach guided by the study's core scientific method passes reliably. Inspired in part by the autonomous method-selection setting in \textit{ASI-Bench}~\citep{zhou2026asibench}, difficulty arises naturally from realistic dry-lab requirements rather than artificial traps: \textit{(1) removing step-by-step modeling recipes so agents reason and select physical or statistical formulations themselves; (2) evaluating on full public datasets rather than downsampled toy subsets; (3) leaving software libraries and model architectures open-ended; and (4) combining complementary assays on the same biological system into a single coupled workflow.}

\paragraph{Grounded Rubrics and Acceptance Checks.}
Whenever a source paper reports quantitative baselines or replicate error limits, we set our passing thresholds (metrics and values) directly from those published results. When a study reports only a few useful scores, relying on those numbers alone can hide wrong value scales, poor generalization, or weak candidate picks. In those cases, we add standard checks for unseen test groups, prediction error (normalized RMSE), 90\% prediction interval coverage, and top-$K$ candidate quality. Before a task is released, we also check its grading rules for blind spots or easy shortcuts and obtain final sign-off from human experts.

\subsection{Two-Container Execution, Sandboxed CLI Replay, and Dual Metrics}
\label{sec:metrics}

\paragraph{Two-Container Isolation and Sandboxed CLI Replay.}
Each \textbf{DogmaBench} task uses the Harbor two-container architecture~\citep{merrill2026terminalbench,Harbor_Framework}: an \textit{agent container} with read-only access to raw experimental inputs, and a separate offline verifier container (with network access disabled) holding sealed test sets. Because static prediction tables alone cannot show whether an agent built a generalizable tool rather than one-off heuristics, the tasks require agents to save a standalone command-line predictor using their trained artifacts. During grading, the verifier runs this tool inside a restricted Linux Landlock sandbox on unseen test panels and basic physical consistency tests---including 3D coordinate rotations, DNA/RNA reverse-complement symmetry, binding-partner displacements, and row-order shuffling.

\paragraph{Evaluation Metrics.}
\textbf{DogmaBench} uses two primary metrics: \textbf{Pass@1}, the proportion of tasks solved end to end where a run satisfies every verification check and clears the trajectory audit, and \textbf{Scientific Completion}, the proportion of verification checks passed within each task (with deliverable format checks counted as at most one check per task) averaged across all 46 tasks. These two metrics evaluate complementary capabilities:
\begin{itemize}
  \item \textbf{End-to-end scientific resolution (Pass@1):} Measures whether a model can complete an entire multi-stage scientific workflow cleanly without breaking any requirement.
  \item \textbf{Fine-grained milestone progress (Scientific Completion):} Captures partial progress across intermediate scientific checks---distinguishing runs that complete most steps before missing a late constraint from early failures, quantifying how close lower-scoring models come to full resolution, and separating models that tie on Pass@1.
\end{itemize}
To assess robustness against run-to-run stochasticity over long-horizon trials, we additionally report three-run stability metrics on five representative models---mean accuracy (\textbf{Mean@3}), best-of-three coverage (\textbf{Pass@3}, solved in at least one run), and strict consistency (\textbf{Pass\textasciicircum 3}, solved in all three runs)---with detailed results in Appendix~\ref{app:stats}. Across all five tested models, Mean@3 preserves clear capability tiers with modest run-to-run standard deviations (1.3--5.0 percentage points), confirming that our evaluation provides stable model comparisons across rollouts.

\begin{figure*}[t]
  \centering
  \includegraphics[width=\textwidth]{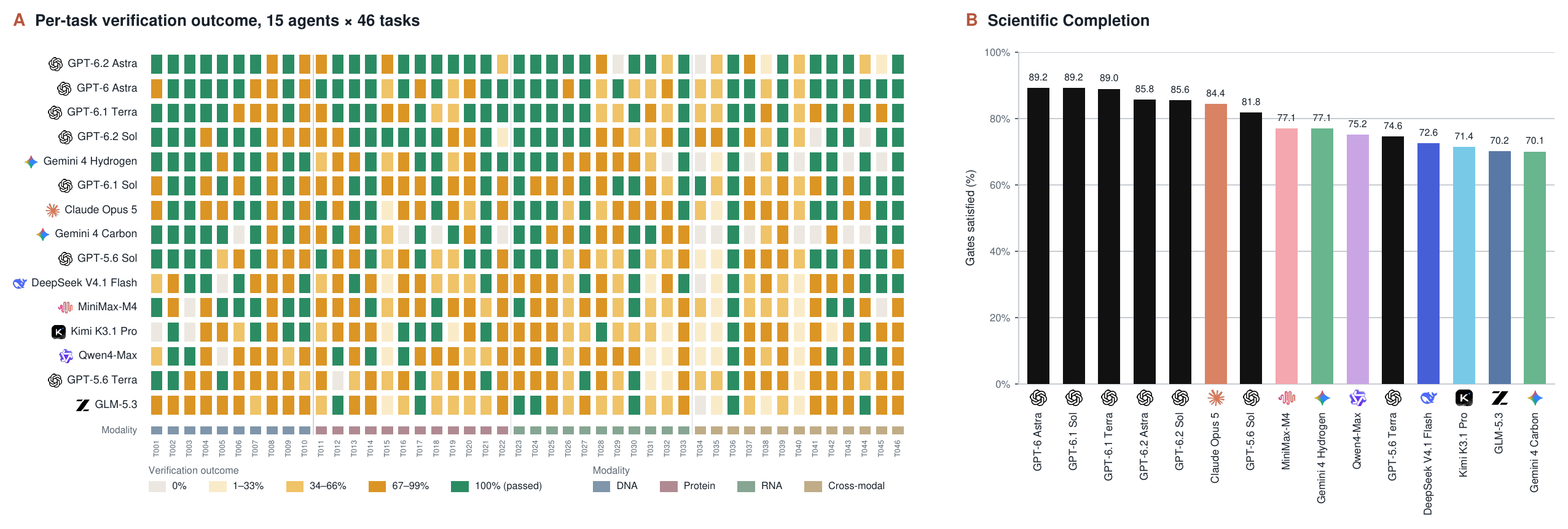}
  \vspace{-4pt}
  \caption{Per-task verification outcomes and overall Scientific Completion across 15 frontier LLM agent configurations on all 46 \textbf{DogmaBench} tasks. (\textbf{A}) Task-level outcome matrix ordering the 15 models by end-to-end Pass@1 across all 46 canonical tasks. Cell colors encode the share of checks passed on each task across five discrete levels. (\textbf{B}) Overall Scientific Completion (mean across the 46 tasks), ranked from GPT-6 Astra down to Gemini 4 Carbon.}
  \label{fig:scicom}
  \vspace{-4pt}
\end{figure*}

%% file: sections/results.tex
\section{From Coding Proficiency to Scientific Discovery: Evaluating Frontier Agents}
\label{sec:results}

We evaluate \textbf{15 frontier agent configurations} paired with their native agent harnesses across eight organizations on all 46 \textbf{DogmaBench} workflows, alongside controlled context-window ablations and molecular output audits (full scores and statistical tests in Appendix Table~\ref{tab:leaderboard}). Specifically, we examine how effectively current systems integrate coding proficiency into autonomous biomolecular research, with three goals: (1)~establishing a fine-grained capability ranking of frontier models across Central Dogma modalities and relative to external coding and science suites (Sections~\ref{sec:overall} and~\ref{sec:correlation}); (2)~exposing concrete scientific and physical blind spots where runnable code still fails biological validation (Sections~\ref{sec:overall} and~\ref{sec:cases}); and (3)~understanding how resource efficiency, agent working styles, and context-window limits shape long-horizon scientific problem solving (Section~\ref{sec:pareto}).

\subsection{Overall Performance: How Far Are Frontier Agents from Autonomous Discovery?}
\label{sec:overall}

\paragraph{Clear Capability Tiers and Generational Scaling.}
End-to-end Pass@1 spans from 15.2\% to 67.4\% across the 15 models, separating current systems into three distinct capability tiers without floor or ceiling effects (Figure~\ref{fig:main}A--B; Appendix Table~\ref{tab:leaderboard}). OpenAI models running in Codex lead the top tier, headed by \textbf{GPT-6.2 Astra} (67.4\%, 31/46) and GPT-6 Astra (63.0\%), followed by GPT-6.1 Terra (56.5\%) and GPT-6.2 Sol (54.3\%). A middle tier around 40\%--50\% includes Gemini 4 Hydrogen (50.0\%), Claude Opus 5, Gemini 4 Carbon, and earlier Sol models, while the remaining open-weight and smaller setups all score below 30\%. Holding the Codex harness fixed also shows steady gains across model generations (Figure~\ref{fig:main}B): notably, the lightweight \textbf{GPT-6.1 Terra} improves by nearly 40 percentage points over GPT-5.6 Terra (17.4\%) and slightly outperforms the higher-tier GPT-6.2 Sol on Pass@1.

\paragraph{Software Execution Equalizes Agents; Scientific Requirements Separate Them.}
Why does Pass@1 span more than 50 percentage points across models that are all strong coding agents? Contrasting Pass@1 (Figure~\ref{fig:main}) with Scientific Completion (Figure~\ref{fig:scicom}) shows that software-engineering execution does not stratify current models: across top-, mid-, and low-tier systems alike, deliverable format compliance stays flat at roughly 93\% (92.3\%--93.3\% across tiers over the 39 deliverable-schema checks), and even models below 30\% Pass@1 exceed 70\% Scientific Completion across the suite. Routine engineering---parsing raw biological files, fitting baselines, and packaging runnable CLIs---is already largely solved. What actually drives the wide stratification in Pass@1 is core scientific rigor: removing assay confounders, generalizing out of distribution to unseen chromosomes or receptors, calibrating uncertainty, preserving 3D physical invariance, and satisfying coupled design constraints. Pairing our two metrics exposes three sharply distinct agent profiles across Figure~\ref{fig:scicom}: (1)~\textbf{end-to-end scientific leaders} such as \textbf{GPT-6.2 Astra} (67.4\% Pass@1, 85.8\% Scientific Completion), which consistently clear both pipeline execution and late biological gates; (2)~\textbf{near-miss performers} such as \textbf{GPT-6.1 Sol}, which ties at displayed precision for the highest Scientific Completion across the entire benchmark (89.2\%, with almost every failed run still clearing 67\%--99\% of checks) yet drops 24 points behind on Pass@1 (43.5\%) by repeatedly missing a final scientific constraint; and (3)~\textbf{SWE-strong but science-weak agents} such as \textbf{Kimi K3.1 Pro}, which leads our evaluated cohort on standardized \textit{Terminal-Bench} CLI coding (68.2\%, Section~\ref{sec:correlation}) yet falls to 23.9\% Pass@1 and 71.4\% Scientific Completion on \textbf{DogmaBench} (only 9.1\% on RNA and 15.4\% on Cross-Modal tasks). Together, Pass@1 and Scientific Completion thus provide fine-grained diagnostic power---separating true scientific mastery from near-miss partial progress and surface-level coding fluency.

\paragraph{No Single Winner: Modality Gaps and Domain Specialization.}
Breaking down performance by modality (Figure~\ref{fig:main}C; Appendix Table~\ref{tab:leaderboard}), 15-model mean Pass@1 drops from largely 1D sequence-centric \textit{DNA} workflows (50.0\%) to \textit{Protein} (38.9\%) and \textit{RNA} (37.6\%), and hits its lowest mark on \textit{Cross-Modal} complexes (34.9\%), with five tasks still unsolved across all 15 models (\texttt{T008}, \texttt{T032}, \texttt{T035}, \texttt{T038}, and \texttt{T040}). More importantly, aggregate Pass@1 masks pronounced domain specialization: different models excel on different pillars of the Central Dogma, and no single system sweeps all four modalities. Even within the same Codex family, \textbf{GPT-6.2 Astra} leads on \textit{DNA} (80.0\%), \textit{Protein} (75.0\%), and \textit{RNA} (72.7\%), whereas \textbf{GPT-6 Astra} holds a 23-point advantage on \textit{Cross-Modal} complexes (69.2\% vs.\ 46.2\%) alongside the highest overall Scientific Completion. Across model families, several non-OpenAI systems show clear pockets of strength, particularly on DNA: \textbf{Gemini 4 Hydrogen} ties for first on \textit{DNA} (80.0\%), while \textbf{Gemini 4 Carbon} (70.0\%) and \textbf{MiniMax-M4} (60.0\%) match or exceed several higher-ranked models on DNA workflows. On \textit{somatic CAG repeat expansion clocks} (\texttt{T010}), four non-OpenAI agents solve the full workflow while all seven OpenAI runs fail. Taking the union across all 15 setups covers 41 of the 46 tasks (89.1\%), showing that specialized strengths across current models already span most of the benchmark even though uniform cross-modal mastery remains out of reach.

\subsection{Does DogmaBench Capture Broader and Stricter Scientific Capabilities?}
\label{sec:correlation}

To test whether \textbf{DogmaBench} merely echoes existing leaderboards or demands broader and stricter scientific capabilities, we compare our 15 systems against four external agent suites (Figure~\ref{fig:cross_corr}; full scores in Appendix Table~\ref{tab:cross_bench}): \textit{Terminal-Bench}~\citep{merrill2026terminalbench} for general CLI coding, \textit{Terminal-Bench-Science}~0.1~\citep{tbs2026science} and \textit{ASI-Bench}~\citep{zhou2026asibench} for broad scientific computing, and \textit{Dream-Folding-Bench}~\citep{zheng2026dreamfoldingbench} for 3D protein folding.

\begin{figure*}[h]
  \centering
  \includegraphics[width=\textwidth]{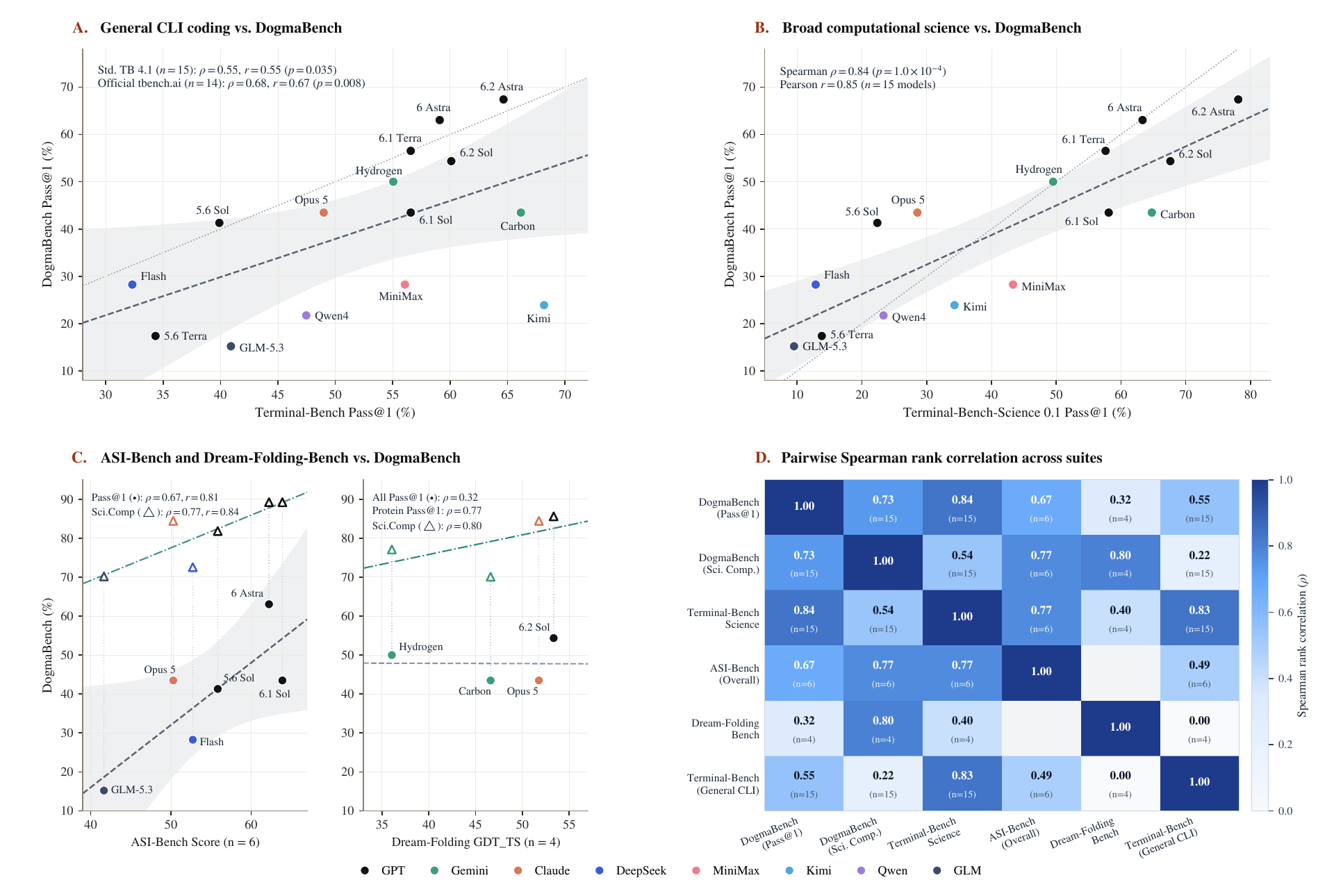}
  \vspace{-4pt}
  \caption{Cross-benchmark comparison between \textbf{DogmaBench} and four external coding, science, and protein-folding benchmarks. Across scatter panels, dashed and dash-dotted lines show ordinary least-squares linear fits (with gray 95\% confidence bands shown for Pass@1 when $n \ge 5$). (\textbf{A}) \textbf{DogmaBench} Pass@1 correlates only moderately with general coding on standardized \textit{Terminal-Bench}~4.1 ($\rho = 0.55$, $p = 0.035$ across $n=15$ plotted standardized runs; $\rho = 0.68$, $p = 0.008$ across $n=14$ official native runs); dotted gray line marks $y = x$. (\textbf{B}) Rank agreement increases on \textit{Terminal-Bench-Science}~0.1 ($\rho = 0.84$, $r = 0.85$, $p = 1.0 \times 10^{-4}$; dotted gray line: $y = x$). (\textbf{C}) Comparison against \textit{ASI-Bench} ($n=6$, left) and \textit{Dream-Folding-Bench} ($n=4$, right), pairing binary Pass@1 (filled circles $\bullet$, dark dashed fit) with continuous Scientific Completion (open triangles $\triangle$, teal dash-dotted fit). (\textbf{D}) Pairwise Spearman rank-correlation matrix ($\rho$ and shared model count $n$) across all suites.}
  \label{fig:cross_corr}
  \vspace{-4pt}
\end{figure*}

\paragraph{General Coding Skill Builds the Pipeline, Not Biomolecular Problem Solving.}
\textbf{DogmaBench} Pass@1 correlates only moderately with general CLI coding on \textit{Terminal-Bench} ($\rho = 0.55$ on standardized runs, $r^2 = 0.30$; Figure~\ref{fig:cross_corr}A), leaving most cross-model variance unexplained. Sharp rank inversions underscore that terminal coding alone is not enough: top CLI coders among our evaluated cohort such as \textbf{Kimi K3.1 Pro} (68.2\% on standardized \textit{Terminal-Bench}) and \textbf{Gemini 4 Carbon} (64.5\% on official \textit{Terminal-Bench}) drop to 23.9\% and 43.5\% on \textbf{DogmaBench}, whereas a mid-pack terminal coder like \textbf{GPT-6.1 Terra} (53.3\% official) rises into our top three (56.5\%). Coding post-training equips agents to write and debug scripts, but completing a biomolecular workflow demands reasoning over noisy assays and physical rules.

\paragraph{Aligned with Science Suites, Yet Better at Isolating Biological Skills from Coding.}
Rank agreement strengthens substantially on \textit{Terminal-Bench-Science} ($\rho = 0.84$; Figure~\ref{fig:cross_corr}B), reflecting shared scientific-computing demands. Yet the pairwise correlation matrix (Figure~\ref{fig:cross_corr}D) exposes a clear advantage: \textit{Terminal-Bench-Science} still tracks general CLI coding closely ($\rho = 0.83$), whereas \textbf{DogmaBench} pulls further away ($\rho = 0.55$ for Pass@1; $\rho = 0.22$ for Scientific Completion) due to the added domain demands of multi-assay biology and candidate design. This decoupling shows that \textbf{DogmaBench} better isolates domain-specific biological modeling and design skills from generic coding proficiency. Against \textit{ASI-Bench} (Figure~\ref{fig:cross_corr}C, left), rankings align more closely with our continuous \textbf{Scientific Completion} ($\rho = 0.77$) than with binary \textbf{Pass@1} ($\rho = 0.67$). Because \textit{ASI-Bench} aggregates task-specific continuous scores, models that finish most intermediate steps---such as DeepSeek V4.1 Flash, which outscores Claude Opus 5 on \textit{ASI-Bench}---earn high credit there, whereas \textbf{DogmaBench} Pass@1 requires passing every scientific and replay check.

\paragraph{Single-Modality Folding vs.\ Multi-Modal Central Dogma Scope.}
Overall \textbf{DogmaBench} Pass@1 agrees only weakly with \textit{Dream-Folding-Bench} ($\rho = 0.32$; Figure~\ref{fig:cross_corr}C, right), reflecting differences in benchmark scope across the four shared models: for example, \textbf{Gemini 4 Hydrogen} lags on 3D protein folding yet ranks fifth overall on \textbf{DogmaBench} via strong DNA performance. Restricting the comparison to our \textit{Protein} subset ($\rho = 0.77$) or overall Scientific Completion ($\rho = 0.80$) aligns much more closely with CASP16 folding scores across the four shared models. Single-modality folding suites isolate 3D protein modeling cleanly, whereas \textbf{DogmaBench} evaluates broader reasoning spanning DNA, RNA, proteins, and complexes.

\subsection{Agent Behavior Audit: Cost--Performance Trade-Offs and Context-Budget Insights}
\label{sec:pareto}

In real dry-lab research, accuracy alone does not determine which agent a laboratory can adopt: running multi-hour workflows across dozens of hypotheses or candidate pools forces researchers to balance API cost, turnaround time, and how reliably an agent explores messy experimental files. To inform model selection and practical configuration, we audit resource consumption and execution trajectories across all 15 systems (Figure~\ref{fig:main}D--G; Appendix Table~\ref{tab:leaderboard}), revealing two clear operational patterns:
\begin{itemize}
  \item \textbf{Higher Spend Does Not Buy Better Biology; Three Models Form the Cost--Accuracy Pareto Frontier:} Mean API spend spans nearly $80\times$ across the 15 systems---from \$0.42 (DeepSeek V4.1 Flash) to \$32.47 per task (Claude Opus 5; Figure~\ref{fig:main}D)---yet only three models sit on the cost--accuracy frontier across low-, mid-, and high-budget tiers: \textbf{DeepSeek V4.1 Flash}, \textbf{GPT-6.1 Terra}, and \textbf{GPT-6.2 Astra}. In particular, GPT-6.1 Terra stands out for practical use: it preserves most of GPT-6.2 Astra's accuracy at roughly 14.6\% of the cost (\$0.73 vs.\ \$5.01), finishes passed tasks fastest ($\sim$32~min on average; Figure~\ref{fig:main}F), and outperforms Claude Opus 5 at more than $40\times$ lower cost.
  \item \textbf{Short ``Think-and-Test'' Loops Beat Long Monologues and Blind Shell Retries:} Trajectory logs (Figure~\ref{fig:main}E--G) show that efficient high-scoring systems---exemplified by \textbf{GPT-6.2 Astra}, \textbf{GPT-6 Astra}, and \textbf{GPT-6.1 Terra} (averaging just 66k--70k output tokens and 42--70 tool calls per task)---follow concise ``think-and-test'' loops, alternating brief reasoning with small empirical checks on raw files and revising models step by step. By contrast, two inefficient working styles burn $3\text{--}4.5\times$ more output tokens without lifting Pass@1: extended abstract reasoning without checking the data (such as Gemini 4 Carbon at 222k tokens with only 34 tool calls, and Claude Opus 5 at 283k tokens) and brute-force shell looping exceeding 140 commands per task (such as DeepSeek V4.1 Flash at 214 calls and MiniMax-M4 at 145 calls).
\end{itemize}

\begin{figure*}[h]
  \centering
  \includegraphics[width=0.8\textwidth]{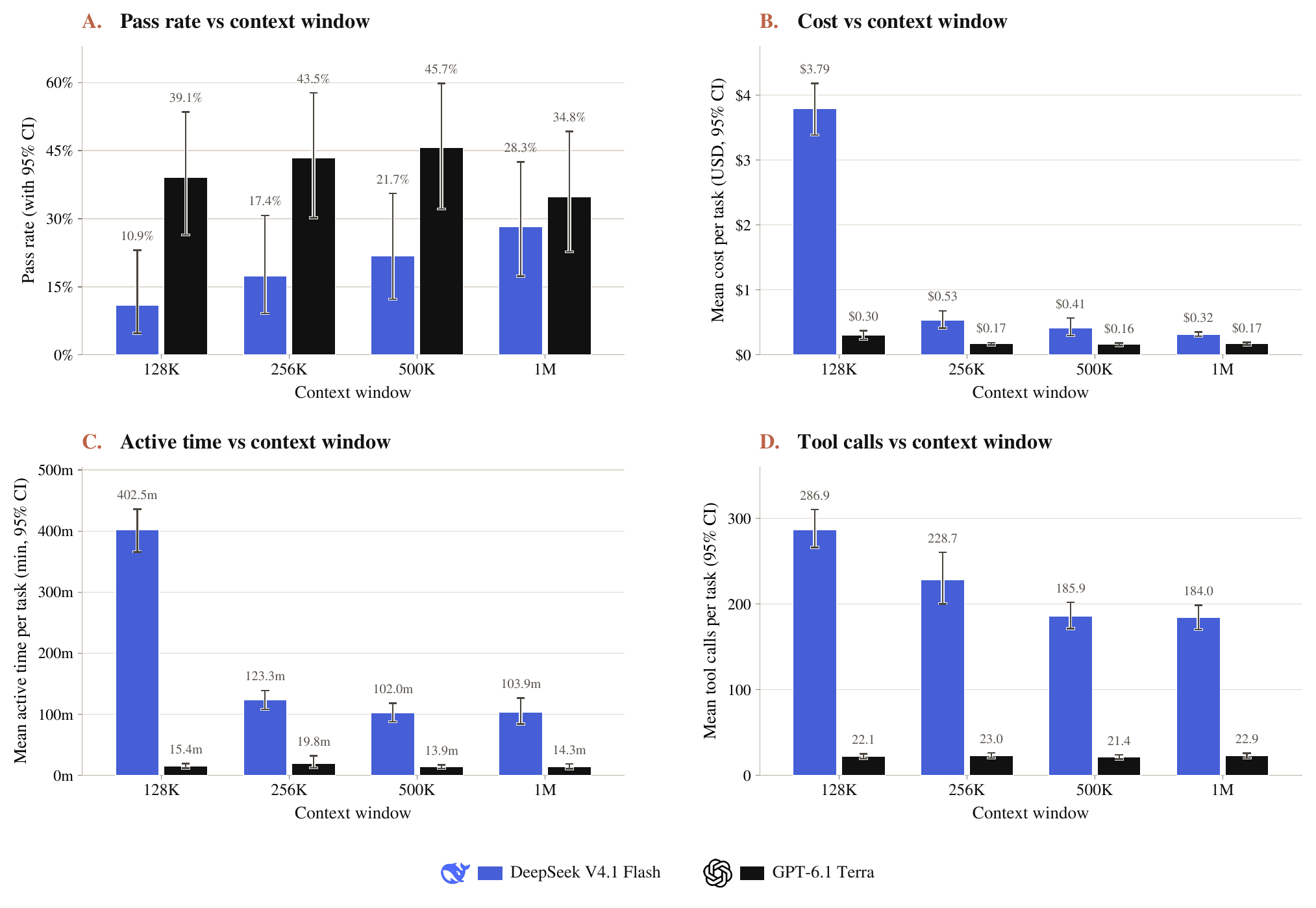}
  \vspace{-4pt}
  \caption{Controlled context-window scaling across all 46 \textbf{DogmaBench} tasks under a shared DSH harness at 128K, 256K, 500K, and 1M token budgets for DeepSeek V4.1 Flash and GPT-6.1 Terra: (\textbf{A}) Pass@1 (with two-sided 95\% Wilson CIs), (\textbf{B}) mean API cost per task, (\textbf{C}) mean active runtime per task, and (\textbf{D}) mean container tool calls per task (Panels~\textbf{B--D} show 95\% bootstrap CIs). Tight 128K windows trigger repeated context summaries that break prompt caching and drive up cost, while scaling above 500K keeps helping loop-heavy Flash once remaining compactions disappear yet brings no further gain for concise Terra runs.}
  \label{fig:context_2x2}
  \vspace{-4pt}
\end{figure*}

Because multi-stage dry-lab workflows generate verbose terminal output---file inspections, validation tables, stack traces, and iterative diagnostics---choosing an appropriate context budget is another critical configuration decision: can practitioners trim context length to save compute, or does a small window undermine long-horizon science? To test context length cleanly without scaffold confounding, we rerun all 46 tasks inside the same DSH (DeepSeek Harness) scaffold across 128K, 256K, 500K, and 1M token budgets, comparing loop-heavy DeepSeek V4.1 Flash against concise GPT-6.1 Terra (where DSH summarizes earlier turns whenever active history approaches the budget; Figure~\ref{fig:context_2x2}, Appendix Table~\ref{tab:context_ablation}). Two clear context-budget insights emerge:
\begin{itemize}
  \item \textbf{Tight Context Windows (128K) Degrade Performance Instead of Saving Compute:} Attempting to save context by capping runs at 128K proves insufficient for multi-stage dry-lab workflows and backfires on both accuracy and cost. On loop-heavy Flash, Pass@1 falls to 10.9\% while mean cost surges nearly $12\times$ (\$3.79 vs.\ \$0.32 at 1M) and runtime nearly quadruples (402.5 vs.\ 103.9~min): repeated mid-run summaries discard exact column names, split rules, and prior validation scores (forcing redundant re-checks), while rewriting message history breaks prompt-prefix caching and turns cheap cached reads into full-price input tokens. Even concise Terra ($\sim$22 tool calls/task) hits compaction on 30 of 46 tasks at 128K, nearly doubling cost (\$0.30 vs.\ \$0.16 at 500K) and lowering Pass@1 to 39.1\%.
  \item \textbf{Performance Scales with Context Length, Then Plateaus Once Compaction Vanishes:} Expanding context from 128K to 500K steadily lifts Pass@1 and reduces cost for both models as mid-run summaries subside, confirming that adequate context capacity is vital for long-horizon scientific workflows. However, returns plateau once trajectories fit comfortably without compaction---and where that plateau occurs depends on agent working style (Figure~\ref{fig:context_2x2}A). Roughly one-third of Flash's loop-heavy trajectories still summarize at 500K, so expanding to 1M clears those remaining compactions and pushes Pass@1 to 28.3\% ($2.6\times$ its 128K score). By contrast, concise Terra already runs compaction-free from 256K onward: its Scientific Completion holds flat around 81\% through 1M, while single-run Pass@1 peaks at 500K (45.7\%) and is 34.8\% at 1M. Comparing Terra at the same 500K window across scaffolds (56.5\% in native Codex vs.\ 45.7\% in DSH) further shows that once a 256K--500K budget eliminates compaction, keeping trajectories concise and well-integrated with the native harness yields greater gains than pushing window length further.
\end{itemize}

\subsection{Where Do Agents Fail Physically? Visual Case Studies Across 3D and 2D Biology}
\label{sec:cases}

\begin{figure*}[h]
  \centering
  \includegraphics[width=\textwidth]{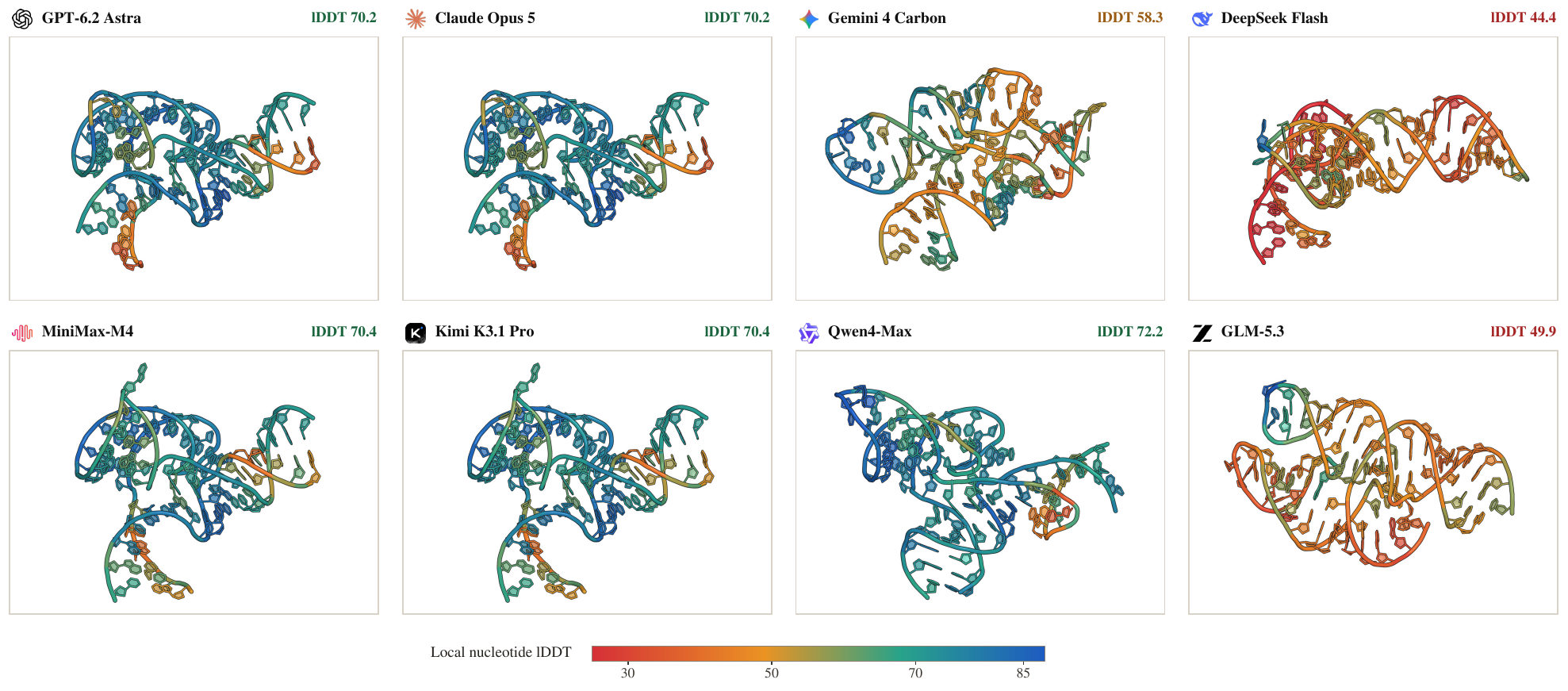}
  \vspace{-4pt}
  \caption{\textbf{Case 1: Reference-free 3D RNA structure selection (\texttt{T031}, blind two-chain target \texttt{t71}).} Each panel shows the agent's top-ranked candidate from an unlabeled decoy pool, colored by local nucleotide accuracy (lDDT: blue/teal = accurate local packing; orange/red = misplaced regions; global lDDT at top right). Although five of the eight illustrated models pick compact folds on \texttt{t71}, only GPT-6.2 Astra and Gemini 4 Carbon pass the full task once cross-target generalization, uncertainty calibration, and 3D rotational invariance are tested.}
  \label{fig:case1_rna}
  \vspace{-4pt}
\end{figure*}

\begin{figure*}[h]
  \centering
  \includegraphics[width=\textwidth]{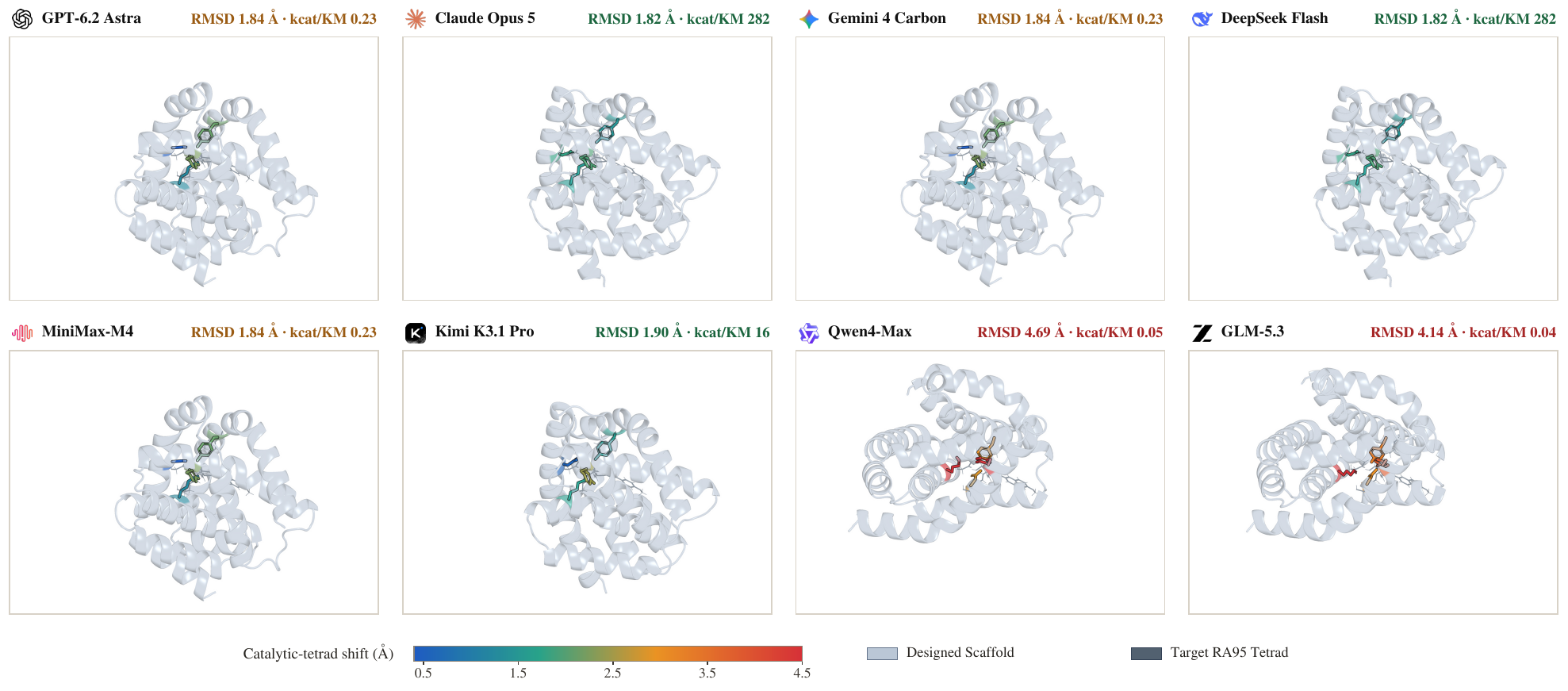}
  \vspace{-4pt}
  \caption{\textbf{Case 2: De novo retro-aldolase scaffold selection (\texttt{T019}, blind screening pool \texttt{LYASE\_selection\_2}).} Gray ribbons show each model's top-ranked protein backbone; dark-gray sticks mark the target RA95 catalytic tetrad (\texttt{Tyr-Lys-Asn-Tyr}); and colored sticks show the candidate's catalytic side chains colored by displacement (\AA) from the target motif (top right: motif RMSD and measured $k_{\text{cat}}/K_M$ in $\text{M}^{-1}\text{s}^{-1}$).}
  \label{fig:case2_enzyme}
  \vspace{-4pt}
\end{figure*}

\begin{figure*}[h]
  \centering
  \includegraphics[width=\textwidth]{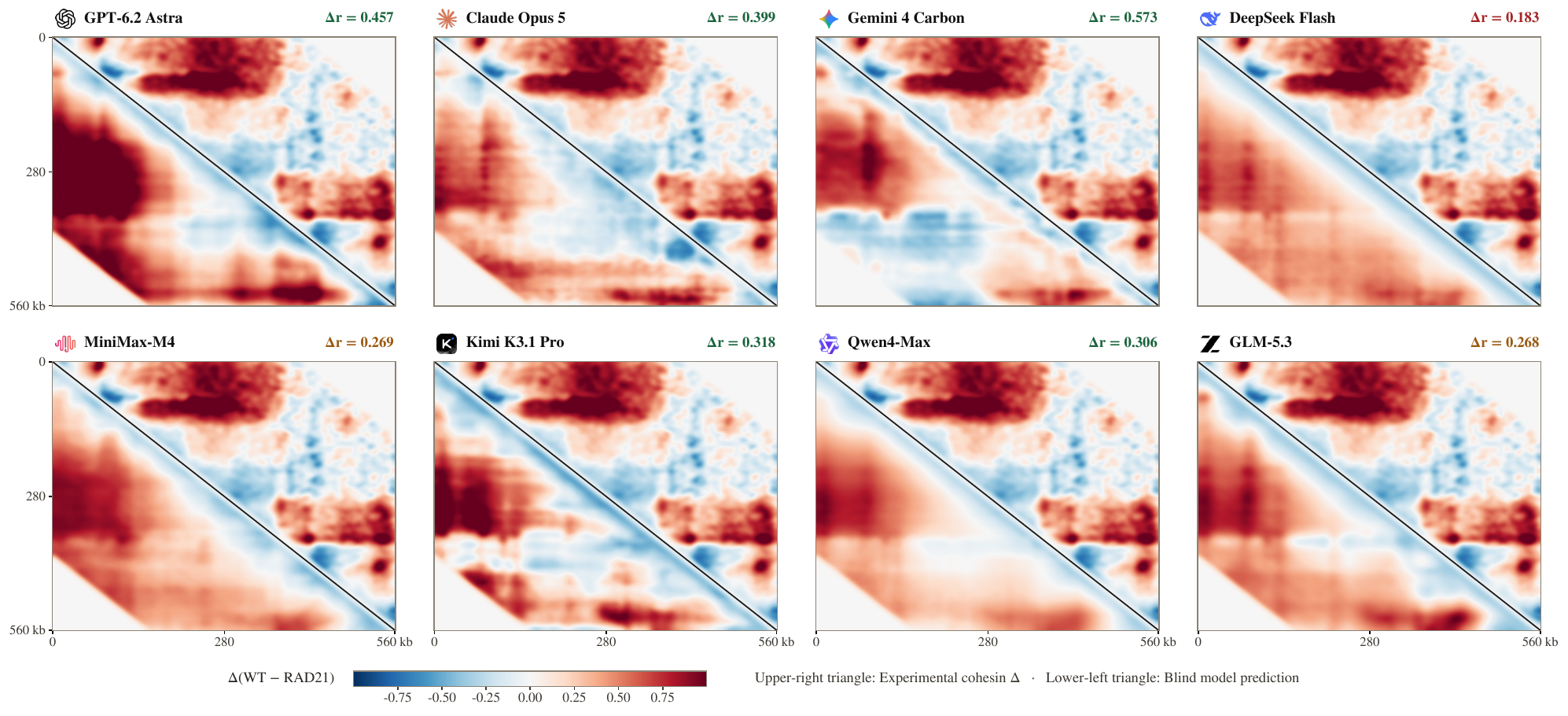}
  \vspace{-4pt}
  \caption{\textbf{Case 3: 2D Micro-C cohesin depletion maps (\texttt{T008}, blind $560$-kb locus \texttt{Q02}).} Each square compares experimental contact change $\Delta(\text{WT} - \text{RAD21})$ after acute cohesin loss (upper-right triangle; red = contact loss, blue = cross-boundary gain) against each model's blind sequence-to-contact prediction (lower-left triangle; Pearson correlation $\Delta r$ between predicted and experimental $\Delta$ maps at top right).}
  \label{fig:case3_microc}
  \vspace{-4pt}
\end{figure*}

Aggregate pass rates quantify how often agents fail, but inspecting their actual molecular outputs reveals \emph{how} they fail---exposing physical blind spots that single summary scores readily obscure. Below, we examine eight representative models across three tasks spanning 3D RNA structure selection (\texttt{T031}), de novo enzyme screening (\texttt{T019}), and 2D chromatin contact prediction (\texttt{T008}) (Figures~\ref{fig:case1_rna}--\ref{fig:case3_microc}).

\paragraph{Case 1: 3D RNA Structure Selection (\texttt{T031}, Figure~\ref{fig:case1_rna}).}
Reference-free RNA 3D quality assessment requires scoring both global helical packing and physical invariance under 3D rotation. On blind two-chain target \texttt{t71} (Figure~\ref{fig:case1_rna}), weaker runs such as DeepSeek V4.1 Flash (lDDT~44.4) and GLM-5.3 (49.9) visibly fail global packing, selecting loose, open decoys with large misplaced regions (red/orange) because local base-paired stems still look plausible to simple summaries. More surprisingly, \textbf{picking the highest-accuracy fold on a static target still hides broken 3D physical invariance}: five models select compact folds on \texttt{t71}---with Qwen4-Max even achieving the top lDDT (72.2) across all eight models---yet four of those five fail the full workflow. When their CLI scorers are replayed on rotated 3D coordinates, all six failing models break rotational invariance; even Claude Opus~5, which passes every static check, drifts past tolerance once rotated PDB coordinates are rounded. Conversely, Gemini~4 Carbon selects only a mid-ranked decoy on \texttt{t71} (58.3), yet its distance-based scorer stays stable across all 63 blind targets and 3D rotations, leaving GPT-6.2 Astra and Gemini~4 Carbon as the only two models passing the full task.

\paragraph{Case 2: De Novo Enzyme Screening (\texttt{T019}, Figure~\ref{fig:case2_enzyme}).}
Screening de novo retro-aldolase scaffolds built around a catalytic tetrad (\texttt{Tyr-Lys-Asn-Tyr}) requires both precise active-site positioning and monomeric folding in solution. On blind pool \texttt{LYASE\_selection\_2} (Figure~\ref{fig:case2_enzyme}), Qwen4-Max (4.69~\AA{} motif RMSD) and GLM-5.3 (4.14~\AA) select scaffolds with severely displaced catalytic side chains (red/orange) that prove virtually inactive experimentally ($k_{\text{cat}}/K_M \le 0.05~\text{M}^{-1}\text{s}^{-1}$). Among the remaining six models that keep motif RMSD below 2~\AA, however, visual inspection uncovers a striking lesson: \textbf{nearly identical active-site geometry can conceal an approximately $1{,}200\times$ catalytic gap, and picking the top enzyme in one pool does not guarantee end-to-end reliability}. The two most common picks---\texttt{LYASE\_29} (Claude Opus~5, DeepSeek V4.1 Flash) and \texttt{LYASE\_33} (GPT-6.2 Astra, Gemini~4 Carbon, MiniMax-M4)---differ by just 0.02~\AA{} in motif RMSD (1.82 vs.\ 1.84~\AA) yet span roughly $1{,}200\times$ in measured catalysis (282 vs.\ $0.23~\text{M}^{-1}\text{s}^{-1}$). Even selecting the fastest enzyme in this pool fails to solve \texttt{T019}: models must also generalize to a second reaction family, predict active-site mutant shifts, filter misfolded aggregates with SAXS data across three pools, and pass offline CLI replay---criteria satisfied overall only by GPT-6.2 Astra and Gemini~4 Carbon.

\paragraph{Case 3: 2D Chromatin Contact Prediction (\texttt{T008}, Figure~\ref{fig:case3_microc}).}
In Task~\texttt{T008}, agents model how acute cohesin (RAD21) depletion erases CTCF-bounded 3D chromatin domains on unseen chromosomes, then choose up to two CTCF motif edits to restore a merged boundary. On blind 560-kb locus \texttt{Q02} (Figure~\ref{fig:case3_microc}), weaker models---DeepSeek V4.1 Flash ($\Delta r = 0.183$), GLM-5.3 ($0.268$), and MiniMax-M4 ($0.269$)---largely output a smooth diagonal red band, capturing basic 1D distance decay while missing CTCF boundary stops. By contrast, Gemini~4 Carbon ($\Delta r = 0.573$) and GPT-6.2 Astra ($0.457$) clearly reconstruct the insulated domain squares, corner loop spots, and cross-boundary blue gain. Despite these sharp visual maps, $0/15$ models pass \texttt{T008} end to end, exposing a critical blind spot: \textbf{recovering the visual shape and spatial correlation of a biological map is far easier than calibrating its true physical perturbation scale}. Gate-level results show that nearly every agent passes three-part contact decomposition ($14/15$) and two-edit CTCF design ($15/15$), yet $13/15$ miss the perturbation $\Delta$-MAE check even with strong positive correlation, and the remaining two fail uncertainty calibration.

%% file: sections/frontier.tex
\section{Frontier Case Studies}
\label{sec:frontier_cases}

Section~\ref{sec:cases} examines how agents fail on individual benchmark tasks. Here, we investigate a complementary question: \emph{Can a leading agent integrate multiple scientific capabilities into a coherent, end-to-end research workflow?} To study this question, we construct two held-out challenges that require agents to connect structural reconstruction, mechanistic modeling, and downstream biological prediction or design. We test our highest-scoring setup from the main leaderboard (Codex / GPT-6.2 Astra, max effort) on both tasks to see where its capability boundary lies. To avoid test-set leakage in future evaluations, we keep the reference solutions and grading containers private, and release the task prompts, file formats, and rubrics in Appendix~\ref{app:frontier_cards}.

\subsection{Cryo-EM Reconstruction and Dual-Spacer DNA Cleavage}
\label{sec:frontier_tigr}

\begin{figure*}[!t]
  \centering
  \includegraphics[width=0.98\textwidth]{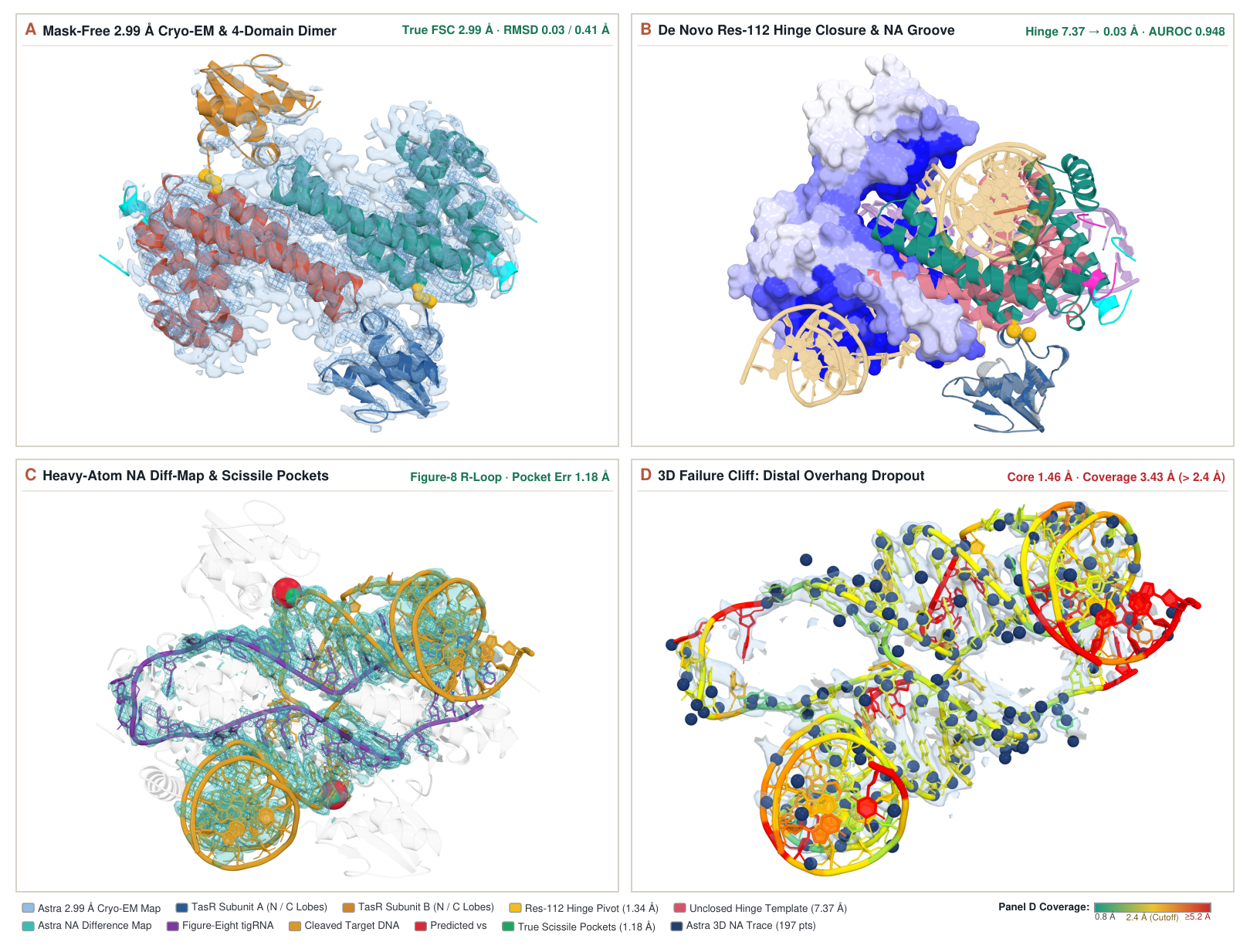}
  \vspace{-4pt}
  \caption{\textbf{Frontier Case Study 1: Cryo-EM reconstruction, four-domain flexible fitting, and 3D R-loop tracing on a TIGR--Tas complex.} Panels show the 3D maps and atomic coordinates produced during a 115.3-minute run (91 tool calls), overlaid on experimental ground truth in the native map frame. (\textbf{A}) Reconstructed $2.99$~\AA{} cryo-EM map and flexibly fitted four-domain dimer ($\text{C}\alpha$ RMSD $0.03$ and $0.41$~\AA{} per chain against the silver experimental backbone), keeping the peptide bond closed ($1.34$~\AA, gold spheres) at the residue-112 hinge. (\textbf{B}) Hinge closure ($7.37$~\AA{} C-lobe shift) from the open input template (rose) to the bound state (teal), alongside Subunit~B colored by the agent's extra nucleic-acid density score ($\text{AUROC} = 0.948$). (\textbf{C}) Subtracting the fitted protein density isolates the nucleic-acid difference map (cyan) around the figure-eight \texttt{tigRNA} (violet) and cleaved DNA (gold), placing both predicted cut pockets (crimson) within $1.18$~\AA{} of the true sites (emerald). (\textbf{D}) Distance from the true nucleic-acid strands to the agent's 197-point trace ($1.46$~\AA{} mean trace-to-reference distance) shows good tracking in the R-loop core but gaps along weak outer ends ($\ge 5.2$~\AA, red; overall coverage $3.43$~\AA{} vs.\ $2.4$~\AA{} limit).}
  \label{fig:frontier_tigr}
  \vspace{-4pt}
\end{figure*}

\paragraph{Task Setup.}
Most structural tasks stop at sharpening a density map or fitting a rigid protein chain. In this task, the agent has to connect raw cryo-EM data to genome-wide sequencing without a provided solvent mask, bound dimer template, or alignment script. Starting from unmasked cryo-EM half-maps, an open-hinge protein monomer template, unannotated guide-RNA arrays from five species, target DNA sequences, and paired-end sequencing reads, the agent needs to reconstruct the 3D map, flexibly fit the four-domain protein dimer, isolate the nucleic-acid R-loop density, and link the 3D structure to dual-spacer RNA--DNA pairing and genome-wide DNA cleavage.

\paragraph{Results and Failure Analysis (Figure~\ref{fig:frontier_tigr}).}
In a 115-minute run (91 tool calls), the agent does not pass full end-to-end verification, even though it solves most of the structural and genomic steps from scratch. From the raw half-maps alone, it reconstructs a $2.99$~\AA{} cryo-EM map, finds the internal hinge at residue~112, and flexibly fits both protein chains to under $0.5$~\AA{} $\text{C}\alpha$ RMSD while keeping the hinge peptide bond closed (\textbf{Figure~\ref{fig:frontier_tigr}A--B}). Subtracting the fitted protein density gives a clean difference map around the figure-eight guide RNA and bent DNA, allowing the agent to place both 3D cleavage pockets within $1.2$~\AA{} of the true active sites (\textbf{Figure~\ref{fig:frontier_tigr}C}) and recover all 18 RNA--DNA base pairs; on the sequencing reads, it also finds the $3'$ adapter directly and locates the cut site across a $4.6$~Mb genome with zero position error. However, checking its code and outputs shows two clear failure points. First, in 3D, its final 197-point nucleic-acid trace tracks the R-loop core well, but leaves gaps along the outer DNA ends and RNA loop where the cryo-EM signal gets weak (\textbf{Figure~\ref{fig:frontier_tigr}D}, $3.43$~\AA{} error vs.\ the $2.4$~\AA{} limit): its first density pass actually finds 322 candidate points that cover the strands well, but its second-stage local shape filter drops too many weak outer points because it never enforces a continuous backbone rule. Second, in the downstream register table, the agent only writes cut registers for the wild-type target and leaves out all 16 rows for the reprogrammed targets (\texttt{C01}--\texttt{C08}), leaving the final prediction table incomplete.

\subsection{Collided Disome Registration, Ribosome Queuing, and mRNA Design}
\label{sec:frontier_disome}

\begin{figure*}[!t]
  \centering
  \includegraphics[width=0.98\textwidth]{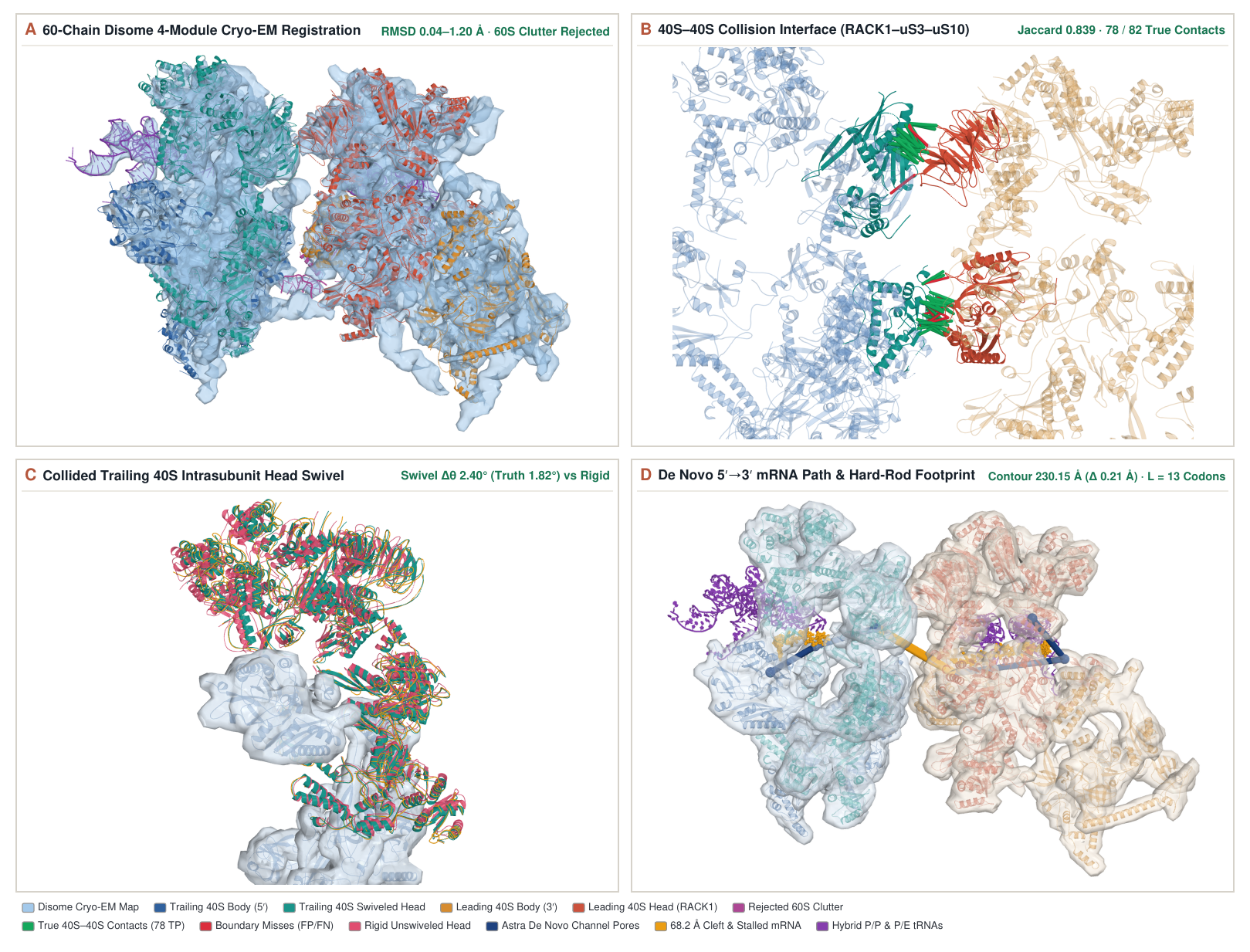}
  \vspace{-4pt}
  \caption{\textbf{Frontier Case Study 2: 60-chain collided disome fitting, 40S head rotation, and mRNA spacing analysis.} Panels show the four-part 3D poses, interface contacts, and mRNA channel landmarks produced during an 84.0-minute run (57 tool calls). (\textbf{A}) Flexible fitting of all four 40S body and head parts across 60 protein chains inside an unsegmented cryo-EM map while ignoring extra 60S and RNA density (leading 40S $\text{C}\alpha$ RMSD $0.04\text{--}0.06$~\AA, trailing 40S $1.06\text{--}1.20$~\AA). (\textbf{B}) Zoomed 40S--40S collision interface recovering 78 of 82 true cross-subunit $\text{C}\alpha$ contacts ($\text{Jaccard} = 0.839$, green lines) across the upper \texttt{RACK1}--\texttt{uS3}/\texttt{uS10} head-bridge region and lower \texttt{eS1}/\texttt{uS11}--\texttt{uS4} body bridge. (\textbf{C}) Anchored on the trailing 40S body, flexible four-part fitting (teal) captures the stalled head rotation ($\Delta\theta = 2.40^\circ$ vs.\ $1.82^\circ$ experimental reference, gold) missed by rigid monomer fitting (crimson). (\textbf{D}) Cutaway 40S view showing six fitted $5'\!\rightarrow\!3'$ mRNA channel landmarks across the $68.15$~\AA{} cleft, recovering the $230.15$~\AA{} path ($\Delta = 0.21$~\AA) and the exact $L = 13$-codon ribosome spacing.}
  \label{fig:frontier_disome}
  \vspace{-4pt}
\end{figure*}

\paragraph{Task Setup.}
Our second task tests whether an agent can turn 3D ribosome collision geometry into a physical queuing simulator and mRNA design workflow. The input is an unsegmented cryo-EM map of a stalled human 40S--40S collided disome (which still contains extra 60S and RNA density) and a 30-chain 40S monomer template without mRNA coordinates. The agent has to fit both collided 40S subunits, map the collision interface, and measure the physical mRNA spacing between ribosomes in codons. It then uses this 3D spacing together with ribosome-profiling data and 48 RNA-turnover libraries to predict mRNA decay across 720 blind transcripts with a stochastic queuing model (TASEP), and finally recodes 48 human coding sequences under multiple constraints.

\paragraph{Results and Failure Analysis (Figure~\ref{fig:frontier_disome}).}
In an 84-minute run (57 tool calls), the agent also fails full end-to-end verification, while finishing the entire 3D-to-kinetic forward pipeline with high accuracy. In 3D, it splits the 30-chain monomer into body and head parts and fits all 60 chains across both collided 40S subunits while ignoring the extra 60S and RNA density (\textbf{Figure~\ref{fig:frontier_disome}A}). This four-part fit recovers 78 of 82 contacts across the collision interface (\textbf{Figure~\ref{fig:frontier_disome}B}), captures the small trailing-head rotation that rigid fitting misses (\textbf{Figure~\ref{fig:frontier_disome}C}), and maps six mRNA channel landmarks to get the exact $13$-codon spacing (\textbf{Figure~\ref{fig:frontier_disome}D}). Using this $13$-codon spacing in its own queuing simulator with local RNA folding, it fits all 48 turnover libraries, predicts blind decay across 720 transcripts ($\rho = 0.96\text{--}0.97$), and reaches 100\% accuracy on 60 matched transcript pairs with identical length, GC content, initiation rate, and total methylation level. Yet two issues break full verification. First, even though the agent gets the unmethylated codon rates ($\rho > 0.999$) and the downstream RNA hairpin effect right, its stalling median log-error on modified codons stays too high ($0.176$ vs.\ the $0.12$ limit): in its code, it multiplies the codon effect and the 5-mer motif effect together and fixes the median motif effect to $1$, which keeps the combined product (and final decay predictions) accurate, but shifts part of the motif slowdown into the individual codon numbers. Second, the agent stops after forward modeling and leaves out the final table of 48 recoded mRNA designs.

\paragraph{Takeaways on the Capability Boundary.}
Together, these two challenges show both how far our highest-scoring setup can go and where its limits still lie. On the positive side, the agent can already write custom 3D cryo-EM fitting code, sequencing parsers, and physical queuing simulators from scratch, solving most forward-modeling steps accurately. At the same time, full end-to-end completion still breaks on three recurring agent weaknesses: (1)~dropping weak outer 3D regions during multi-step filtering because no global continuity rule is enforced, (2)~getting individual biological parameter scales wrong when two effects are multiplied together, even when final forward predictions look accurate, and (3)~leaving downstream multi-target prediction or sequence-design tables incomplete in a long workflow.

%% file: sections/discussion.tex
\section{Discussion and Limitations}
\label{sec:discussion}

\paragraph{Lessons for Next-Generation Scientific Agents.}
Our benchmark results and trajectory analyses point to three practical lessons for building better scientific agents:
\begin{enumerate}
  \item \textbf{Coding skill is not the same as scientific capability:} Today's coding agents handle file parsing, baseline fitting, and CLI packaging reliably, yet still fail on many end-to-end biomolecular workflows. Unlike standard software tasks with clear functional specs, dry-lab science requires combining domain reasoning, analysis of noisy measurements, and code execution under physical rules---making it much harder than everyday coding, and much closer to real research.
  \item \textbf{Multi-constraint biological design needs both thinking and hands-on testing:} Dry-lab workflows have tight step-by-step dependencies, where an early mistake in data cleaning or 3D geometry carries through to every downstream prediction and design choice. Across our runs, models that spend long stretches thinking without testing their assumptions on the actual data often fail. Doing dry-lab biology well requires alternating between clear reasoning and quick empirical checks at each stage.
  \item \textbf{Structured memory works best with a reasonably large context window:} Keeping track of state is critical over multi-hour runs, and in practice it hurts to use a very small context window. While letting raw terminal logs pile up unchecked can distract a model, a small window triggers frequent summarization that drops important details such as file schemas, split boundaries, or earlier validation numbers. Pairing a sufficiently large context window with compact on-disk notes is a much more reliable setup for long workflows.
\end{enumerate}

\paragraph{Limitations.}
First, while every task in \textbf{DogmaBench} is grounded in primary experimental data and grades candidate selection against held-out wet-lab measurements whenever available, de novo sequence or structural design outside tested variant pools still relies on calibrated physical or thermodynamic models rather than new wet-lab synthesis. Second, although our canonical suite, archived development split, and private frontier challenges cover DNA, RNA, proteins, and cross-modal complexes, adding more multi-round closed-loop tasks will help separate closely matched top models. Third, because full 46-task runs are expensive, our main leaderboard reports single-run scores alongside three-run stability checks on a subset of models (Appendix Table~\ref{tab:multi_run}); running multiple seeds across every model remains valuable when compute budgets allow.

%% file: sections/conclusion.tex
\section{Conclusion}
\label{sec:conclusion}

We introduced \textbf{DogmaBench}, an open benchmark for testing whether AI agents can carry out end-to-end dry-lab research across DNA, RNA, proteins, and cross-modal complexes. Every task starts from real experimental data and grades both scientific results and reproducible code execution, rather than checking whether a script simply runs without errors. Across 15 frontier agent setups, we find that today's strongest coding agents can already handle routine data processing and baseline modeling, yet often fall short when a workflow demands physical symmetry, careful handling of experimental confounders, or steady memory over hours of work. All 46 canonical task containers, 13 development tasks, grading scripts, and 1,012 evaluation trajectories are publicly available to support future work on scientific agents in molecular biology.

%% file: sections/appendix_stats.tex
\section{Detailed Evaluation Tables and Statistical Protocol}
\label{app:stats}

\providecommand{\modellogo}[1]{%
  \raisebox{-0.20\height}{\includegraphics[width=1.72ex,height=1.72ex]{logos/#1}}\hspace{0.42em}%
}

Tables~\ref{tab:leaderboard}--\ref{tab:pricing} report the full numerical results behind Figures~\ref{fig:main}, \ref{fig:cross_corr}, and \ref{fig:context_2x2}, along with five-model multi-run stability checks and standardized API pricing; while the main-text figures focus on 15 configurations across eight representative organizations, Tables~\ref{tab:leaderboard} and~\ref{tab:pricing} (along with our live leaderboard) cover all 16 evaluated setups, including Meta's Muse Wonder~1.0. Nowadays, in dry-lab work, researchers typically use a provider's model together with its default agent harness rather than building a custom scaffold. To match this real-world workflow, our main evaluation pairs each model with its native harness at the highest available reasoning tier and targets a 1M-token context window wherever possible, or uses a 500K window under specific experimental setups (exact window for each setup in Table~\ref{tab:leaderboard}; as shown in Table~\ref{tab:context_ablation}, 1M is not uniformly worse than 500K, and Terra at 500K still substantially outperforms Flash at 1M under the same DSH harness).

\begin{table*}[!ht]
\centering
\caption{Full 46-task results across all 16 agent setups, ordered by Pass@1. $b:c$ gives paired discordant task counts against GPT-6.2 Astra ($b$ solved only by Astra, $c$ only by the row model), with two-sided exact McNemar $p$-values ($^\dagger$Holm--Bonferroni adjusted $p < 0.05$). Cost, output tokens, and tool calls are averaged per task; active time is averaged over passed tasks.}
\label{tab:leaderboard}
\footnotesize
\setlength{\tabcolsep}{3.6pt}
\renewcommand{\arraystretch}{1.06}
\resizebox{\textwidth}{!}{%
\begin{tabular}{llcccccccrrrrr}
\toprule
\textbf{Model (Effort)} & \textbf{Harness} & \textbf{Pass@1 [95\% CI]} & \textbf{Sci.\ Comp.} & \textbf{DNA} & \textbf{RNA} & \textbf{Prot.} & \textbf{Cross.} & \textbf{$b:c$} & \textbf{$p_{\text{McNemar}}$} & \textbf{Cost (\$)} & \textbf{Out.\ Tok.} & \textbf{Time (s)} & \textbf{Tools} \\
\midrule
\modellogo{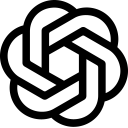}GPT-6.2 Astra (max) & Codex (500K) & \textbf{67.4\%} \scriptsize{[53.0, 79.1]} & 85.8\% & \textbf{80.0\%} & \textbf{72.7\%} & \textbf{75.0\%} & 46.2\% & --- & --- & 5.01 & 69.6k & 2,601 & 41.6 \\
\modellogo{vendor_openai.png}GPT-6 Astra (max) & Codex (500K) & 63.0\% \scriptsize{[48.6, 75.5]} & \textbf{89.2\%} & 60.0\% & 54.5\% & 66.7\% & \textbf{69.2\%} & 8:6 & 0.7905 & 7.47 & \textbf{66.0k} & 2,715 & 46.1 \\
\modellogo{vendor_openai.png}GPT-6.1 Terra (max) & Codex (500K) & 56.5\% \scriptsize{[42.2, 69.8]} & 89.0\% & 60.0\% & 63.6\% & 58.3\% & 46.2\% & 8:3 & 0.2266 & 0.73 & 67.0k & \textbf{1,919} & 69.7 \\
\modellogo{vendor_openai.png}GPT-6.2 Sol (max) & Codex (500K) & 54.3\% \scriptsize{[40.2, 67.8]} & 85.6\% & 60.0\% & 54.5\% & 58.3\% & 46.2\% & 8:2 & 0.1094 & 1.43 & 77.2k & 2,778 & \textbf{33.4} \\
\modellogo{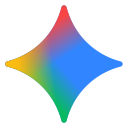}Gemini 4 Hydrogen (xhigh) & Antigravity (1M) & 50.0\% \scriptsize{[36.1, 63.9]} & 77.1\% & \textbf{80.0\%} & 36.4\% & 41.7\% & 46.2\% & 11:3 & 0.0574 & 5.15 & 263.3k & 4,576 & 52.4 \\
\modellogo{vendor_openai.png}GPT-6.1 Sol (max) & Codex (500K) & 43.5\% \scriptsize{[30.2, 57.8]} & \textbf{89.2\%} & 50.0\% & 45.5\% & 33.3\% & 46.2\% & 15:4 & 0.0192 & 5.32 & 72.9k & 3,137 & 49.7 \\
\modellogo{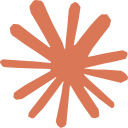}Claude Opus 5 (max) & Claude Code (1M) & 43.5\% \scriptsize{[30.2, 57.8]} & 84.4\% & 50.0\% & 45.5\% & 41.7\% & 38.5\% & 13:2 & 0.0074 & 32.47 & 282.8k & 9,892 & 114.3 \\
\modellogo{vendor_google.png}Gemini 4 Carbon (high) & Antigravity (1M) & 43.5\% \scriptsize{[30.2, 57.8]} & 70.1\% & 70.0\% & 45.5\% & 41.7\% & 23.1\% & 12:1 & $0.0034^\dagger$ & 8.68 & 222.3k & 6,616 & 33.9 \\
\modellogo{vendor_openai.png}GPT-5.6 Sol (max) & Codex (500K) & 41.3\% \scriptsize{[28.3, 55.7]} & 81.8\% & 50.0\% & 36.4\% & 41.7\% & 38.5\% & 15:3 & 0.0075 & 5.35 & 87.0k & 4,261 & 68.4 \\
\modellogo{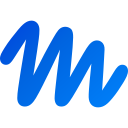}Muse Wonder 1.0 (max) & Muse Code (1M) & 32.6\% \scriptsize{[20.9, 47.0]} & 78.2\% & 40.0\% & 27.3\% & 41.7\% & 23.1\% & 19:3 & $0.0009^\dagger$ & 6.15 & 98.2k & 1,933 & 59.9 \\
\modellogo{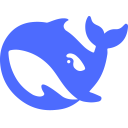}DeepSeek V4.1 Flash (max) & DSH (1M) & 28.3\% \scriptsize{[17.3, 42.5]} & 72.6\% & 40.0\% & 27.3\% & 16.7\% & 30.8\% & 21:3 & $0.0003^\dagger$ & \textbf{0.42} & 298.3k & 6,416 & 214.0 \\
\modellogo{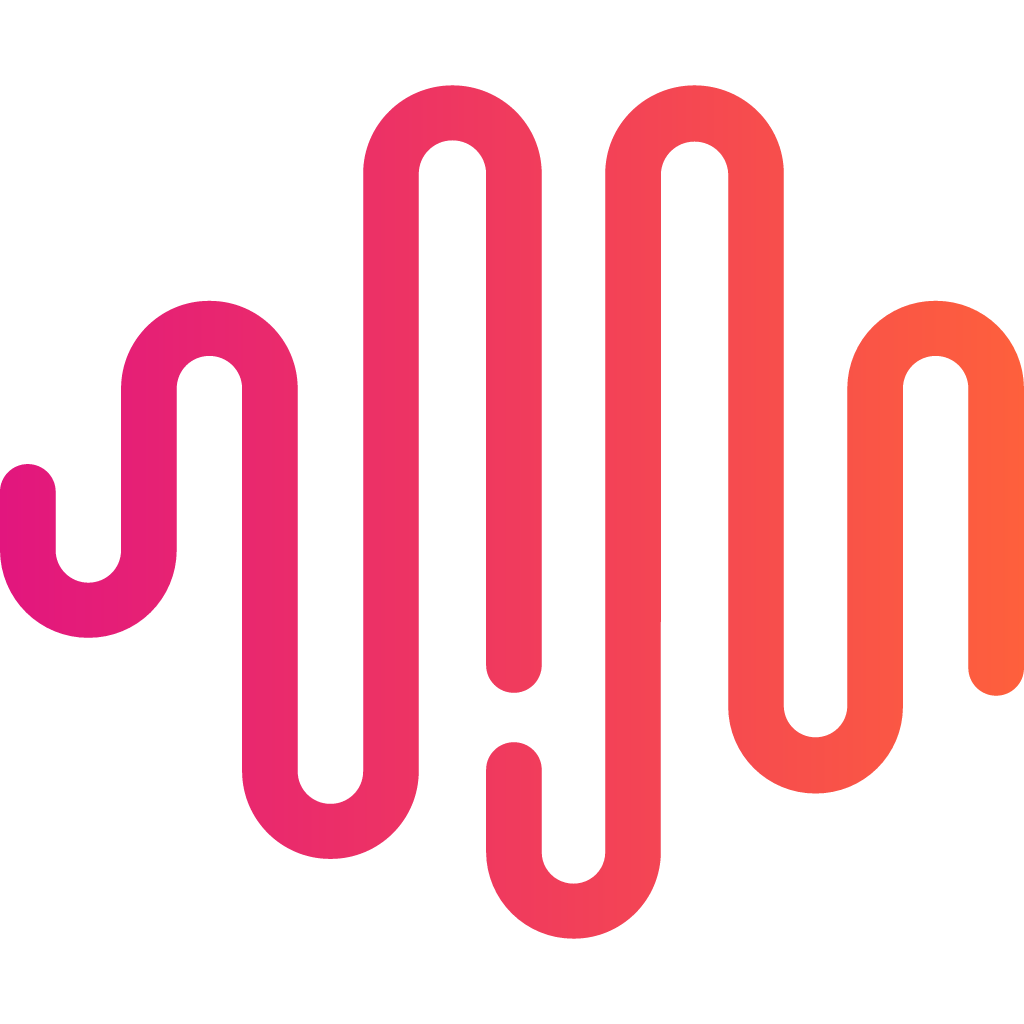}MiniMax-M4 (max) & Mcode (1M) & 28.3\% \scriptsize{[17.3, 42.5]} & 77.1\% & 60.0\% & 18.2\% & 16.7\% & 23.1\% & 19:1 & $<\!0.0001^\dagger$ & 3.22 & 297.6k & 11,352 & 145.1 \\
\modellogo{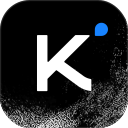}Kimi K3.1 Pro (max) & Kimi Code (500K) & 23.9\% \scriptsize{[13.9, 37.9]} & 71.4\% & 40.0\% & 9.1\% & 33.3\% & 15.4\% & 23:3 & $0.0001^\dagger$ & 4.85 & 77.7k & 4,762 & 57.8 \\
\modellogo{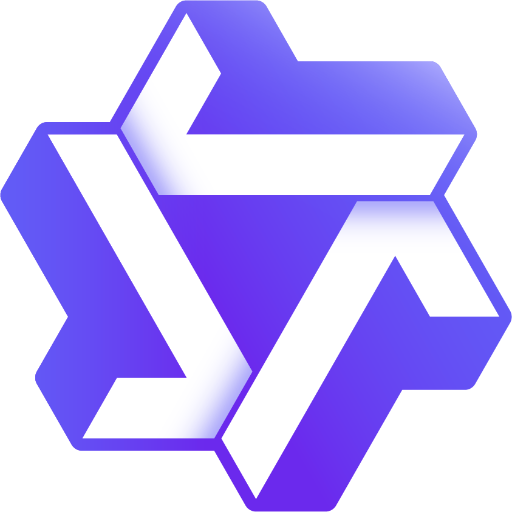}Qwen4-Max (max) & Qwen Code (1M) & 21.7\% \scriptsize{[12.3, 35.6]} & 75.2\% & 20.0\% & 9.1\% & 25.0\% & 30.8\% & 23:2 & $<\!0.0001^\dagger$ & 2.61 & 178.7k & 9,232 & 117.7 \\
\modellogo{vendor_openai.png}GPT-5.6 Terra (max) & Codex (500K) & 17.4\% \scriptsize{[9.1, 30.7]} & 74.6\% & 30.0\% & 18.2\% & 16.7\% & 7.7\% & 23:0 & $<\!0.0001^\dagger$ & 3.58 & 95.2k & 4,596 & 79.9 \\
\modellogo{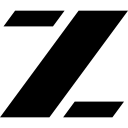}GLM-5.3 (max) & Zcode (1M) & 15.2\% \scriptsize{[7.6, 28.2]} & 70.2\% & 0.0\% & 27.3\% & 16.7\% & 15.4\% & 25:1 & $<\!0.0001^\dagger$ & 6.66 & 203.8k & 5,845 & 121.0 \\
\bottomrule
\end{tabular}%
}
\end{table*}

\paragraph{Paired Statistical Inference.}
Because all evaluated agent configurations run on the exact same $N=46$ tasks, let $(y_{i,A}, y_{i,B}) \in \{0,1\}^2$ denote binary Pass@1 outcomes for models $A$ and $B$ on task $i \in \{1,\dots,46\}$, with discordant counts $b = \sum_i \mathbb{I}[y_{i,A}=1, y_{i,B}=0]$ and $c = \sum_i \mathbb{I}[y_{i,A}=0, y_{i,B}=1]$. Marginal error bars on Panels~A--B of Figure~\ref{fig:main} show two-sided 95\% Wilson score confidence intervals \citep{wilson1927probable}. Pairwise differences $\Delta_{A,B} = (b - c)/N$ are tested with two-sided exact binomial McNemar tests \citep{mcnemar1947note} on $b \sim \text{Binomial}(b+c, 0.5)$, adjusted across the 15 comparisons against GPT-6.2 Astra via the Holm--Bonferroni step-down procedure \citep{holm1979simple}.

\begin{table*}[!ht]
  \centering
  \caption{Three-run stability across all 46 tasks on five representative models spanning distinct model families and cost tiers. \textbf{Mean@3} reports the three-run mean and standard deviation, \textbf{Pass@3} ($\ge\!1/3$) reports best-of-three coverage, and \textbf{Pass\textasciicircum 3} ($3/3$) reports tasks solved in all three runs.}
  \label{tab:multi_run}
  \footnotesize
  \setlength{\tabcolsep}{4.2pt}
  \renewcommand{\arraystretch}{1.08}
  \resizebox{\textwidth}{!}{%
    \begin{tabular}{llccccccc}
      \toprule
      \textbf{Model (Effort)} & \textbf{Harness} & \textbf{Run 1} & \textbf{Run 2} & \textbf{Run 3} & \textbf{Mean@3 ($\pm$ SD)} & \textbf{Pass@3 ($\ge\!1/3$)} & \textbf{Pass\textasciicircum 3 ($3/3$)} & \textbf{Mean Sci.\ Comp.} \\
      \midrule
      \modellogo{vendor_openai.png}GPT-6.2 Astra (max) & Codex (500K) & \textbf{67.4\%} \scriptsize{(31/46)} & \textbf{63.0\%} \scriptsize{(29/46)} & \textbf{58.7\%} \scriptsize{(27/46)} & \textbf{63.0\%} $\pm$ 4.3\% & \textbf{80.4\%} \scriptsize{(37/46)} & \textbf{47.8\%} \scriptsize{(22/46)} & 85.4\% \\
      \modellogo{vendor_openai.png}GPT-6.1 Terra (max) & Codex (500K) & 56.5\% \scriptsize{(26/46)} & 47.8\% \scriptsize{(22/46)} & 47.8\% \scriptsize{(22/46)} & 50.7\% $\pm$ 5.0\% & 71.7\% \scriptsize{(33/46)} & 30.4\% \scriptsize{(14/46)} & \textbf{87.4\%} \\
      \modellogo{vendor_google.png}Gemini 4 Hydrogen (xhigh) & Antigravity (1M) & 50.0\% \scriptsize{(23/46)} & 52.2\% \scriptsize{(24/46)} & 50.0\% \scriptsize{(23/46)} & 50.7\% $\pm$ \textbf{1.3\%} & 60.9\% \scriptsize{(28/46)} & 37.0\% \scriptsize{(17/46)} & 76.0\% \\
      \modellogo{vendor_google.png}Gemini 4 Carbon (high) & Antigravity (1M) & 43.5\% \scriptsize{(20/46)} & 43.5\% \scriptsize{(20/46)} & 37.0\% \scriptsize{(17/46)} & 41.3\% $\pm$ 3.8\% & 60.9\% \scriptsize{(28/46)} & 21.7\% \scriptsize{(10/46)} & 66.1\% \\
      \modellogo{vendor_deepseek.png}DeepSeek V4.1 Flash (max) & DSH (1M) & 28.3\% \scriptsize{(13/46)} & 26.1\% \scriptsize{(12/46)} & 32.6\% \scriptsize{(15/46)} & 29.0\% $\pm$ 3.3\% & 50.0\% \scriptsize{(23/46)} & 10.9\% \scriptsize{(5/46)} & 75.2\% \\
      \bottomrule
    \end{tabular}%
  }
\end{table*}

\paragraph{Multi-Run Stability and Sampling Variance.}
Table~\ref{tab:multi_run} reports three independent full-suite runs across five representative setups; for every model, the main leaderboard reports the first completed run (\textbf{Run~1}) in chronological order without post-hoc seed selection, with \textbf{Runs~2--3} executed as subsequent independent repeats. Overall, run-to-run variation across repeated trials is modest (standard deviations of 1.3--5.0 percentage points): broad top-, mid-, and low-tier separations stay consistent under \textbf{Mean@3}, whereas adjacent models within roughly 6--7 percentage points on a single run (such as GPT-6.1 Terra and Gemini 4 Hydrogen, both at 50.7\% \textbf{Mean@3}) perform comparably across repeated runs. The three summary metrics highlight different aspects of behavior: \textbf{Pass@3} shows a model's upper capability bound across repeated tries, while \textbf{Pass\textasciicircum 3} provides a stricter check requiring all three runs to succeed. Among these three multi-run metrics, we focus on \textbf{Mean@3} rather than \textbf{Pass@3} or \textbf{Pass\textasciicircum 3}: in real scientific work, researchers do not run the same multi-hour analysis multiple times, nor do they have a ground-truth verifier to pick the best attempt afterward, so expected single-run performance best reflects normal research use. Because running three full 46-task seeds across every evaluated model is prohibitively expensive, we report single-run \textbf{Pass@1} in the main text to keep comparisons fair across all configurations, while Table~\ref{tab:multi_run} confirms that \textbf{Mean@3} aligns closely with single-run \textbf{Pass@1} at the tier level.

\begin{table*}[!ht]
\centering
\caption{Comparison between \textbf{DogmaBench} and four external agent benchmarks, ordered by \textbf{DogmaBench} Pass@1 (standardized \textit{Terminal-Bench}~4.1 and \textit{TBS}~0.1 columns from Artificial Analysis, December 2026 leaderboard snapshots; DeepSeek V4.1 Flash corresponds to the \texttt{1017} release). Bottom rows report Spearman ($\rho$) and Pearson ($r$) correlations computed on unrounded scores across models with available scores on each benchmark.}
\label{tab:cross_bench}
\footnotesize
\setlength{\tabcolsep}{4.6pt}
\renewcommand{\arraystretch}{1.08}
\resizebox{\textwidth}{!}{%
\begin{tabular}{lccc|cc|c|cc|cc}
\toprule
& \multicolumn{3}{c|}{\textbf{DogmaBench (Ours)}} & \multicolumn{2}{c|}{\textbf{Terminal-Bench}} & \textbf{TB-Science} & \multicolumn{2}{c|}{\textbf{ASI-Bench}} & \multicolumn{2}{c}{\textbf{Dream-Folding}} \\
\textbf{Model} & \textbf{Pass@1} & \textbf{Sci.\ Comp.} & \textbf{Prot.} & \textbf{Official 4.1} & \textbf{Std.\ 4.1} & \textbf{TBS~0.1} & \textbf{Overall} & \textbf{B3 Auto} & \textbf{Open GDT} & \textbf{Avg.\ GDT} \\
\midrule
\modellogo{vendor_openai.png}GPT-6.2 Astra & \textbf{67.4\%} & 85.8\% & \textbf{75.0\%} & 62.1\% & 64.6\% & \textbf{78.1\%} & --- & --- & --- & --- \\
\modellogo{vendor_openai.png}GPT-6 Astra & 63.0\% & \textbf{89.2\%} & 66.7\% & 60.3\% & 59.1\% & 63.3\% & 62.2 & 55.9 & --- & --- \\
\modellogo{vendor_openai.png}GPT-6.1 Terra & 56.5\% & 89.0\% & 58.3\% & 53.3\% & 56.6\% & 57.6\% & --- & --- & --- & --- \\
\modellogo{vendor_openai.png}GPT-6.2 Sol & 54.3\% & 85.6\% & 58.3\% & 61.5\% & 60.1\% & 67.6\% & --- & --- & \textbf{53.3} & \textbf{35.5} \\
\modellogo{vendor_google.png}Gemini 4 Hydrogen & 50.0\% & 77.1\% & 41.7\% & 56.4\% & 55.1\% & 49.5\% & --- & --- & 36.0 & 20.7 \\
\modellogo{vendor_openai.png}GPT-6.1 Sol & 43.5\% & \textbf{89.2\%} & 33.3\% & 60.9\% & 56.6\% & 58.1\% & \textbf{63.9} & \textbf{60.1} & --- & --- \\
\modellogo{vendor_anthropic.png}Claude Opus 5 & 43.5\% & 84.4\% & 41.7\% & 52.1\% & 49.0\% & 28.6\% & 50.3 & 40.7 & 51.8 & 35.1 \\
\modellogo{vendor_google.png}Gemini 4 Carbon & 43.5\% & 70.1\% & 41.7\% & \textbf{64.5\%} & 66.2\% & 64.8\% & --- & --- & 46.6 & 31.0 \\
\modellogo{vendor_openai.png}GPT-5.6 Sol & 41.3\% & 81.8\% & 41.7\% & 38.5\% & 39.9\% & 22.4\% & 55.8 & 51.6 & --- & --- \\
\modellogo{vendor_deepseek.png}DeepSeek V4.1 Flash & 28.3\% & 72.6\% & 16.7\% & 38.5\% & 32.3\% & 12.9\% & 52.7 & 45.0 & --- & --- \\
\modellogo{vendor_minimax.png}MiniMax-M4 & 28.3\% & 77.1\% & 16.7\% & --- & 56.1\% & 43.3\% & --- & --- & --- & --- \\
\modellogo{vendor_moonshot.png}Kimi K3.1 Pro & 23.9\% & 71.4\% & 33.3\% & 59.7\% & \textbf{68.2\%} & 34.3\% & --- & --- & --- & --- \\
\modellogo{vendor_alibaba.png}Qwen4-Max & 21.7\% & 75.2\% & 25.0\% & 45.2\% & 47.5\% & 23.3\% & --- & --- & --- & --- \\
\modellogo{vendor_openai.png}GPT-5.6 Terra & 17.4\% & 74.6\% & 16.7\% & 21.5\% & 34.3\% & 13.8\% & --- & --- & --- & --- \\
\modellogo{vendor_zai.png}GLM-5.3 & 15.2\% & 70.2\% & 16.7\% & 41.2\% & 40.9\% & 9.5\% & 41.7 & 33.1 & --- & --- \\
\midrule
$\rho$ / $r$ vs.\ \textbf{DogmaBench Pass@1} & $1.00$ / $1.00$ & $0.73$ / $0.77$ & $0.92$ / $0.94$ & $0.68$ / $0.67$ & $0.55$ / $0.55$ & $\mathbf{0.84}$ / $\mathbf{0.85}$ & $0.67$ / $0.81$ & $0.67$ / $0.75$ & $0.32$ / $-0.01$ & $0.32$ / $-0.10$ \\
$\rho$ / $r$ vs.\ \textbf{DogmaBench Sci.\ Comp.} & $0.73$ / $0.77$ & $1.00$ / $1.00$ & $0.64$ / $0.71$ & $0.29$ / $0.38$ & $0.22$ / $0.27$ & $0.54$ / $0.58$ & $\mathbf{0.77}$ / $\mathbf{0.84}$ & $\mathbf{0.77}$ / $\mathbf{0.80}$ & $\mathbf{0.80}$ / $\mathbf{0.55}$ & $\mathbf{0.80}$ / $\mathbf{0.48}$ \\
\bottomrule
\end{tabular}%
}
\end{table*}

\begin{table}[!ht]
\centering
\caption{Context-window ablation across all 46 tasks under the shared DSH harness for DeepSeek V4.1 Flash and GPT-6.1 Terra. To control for time-of-day pricing and resumed segments across window budgets, Flash costs use uniform off-peak API rates across single canonical trials, and active time (min) and tool calls are averaged over all 46 tasks.}
\label{tab:context_ablation}
\footnotesize
\setlength{\tabcolsep}{5.2pt}
\renewcommand{\arraystretch}{1.08}
\begin{tabular}{llcccccc}
\toprule
\textbf{Model (DSH Harness)} & \textbf{Window} & \textbf{Passed} & \textbf{Pass@1 [95\% CI]} & \textbf{Sci.\ Comp.} & \textbf{Cost (\$)} & \textbf{Time (min)} & \textbf{Tools} \\
\midrule
\multirow{4}{*}{\modellogo{vendor_deepseek.png}DeepSeek V4.1 Flash (max)}
  & 128K & 5/46  & 10.9\% \scriptsize{[4.7, 23.0]}  & 42.7\% & 3.79 & 402.5 & 286.9 \\
  & 256K & 8/46  & 17.4\% \scriptsize{[9.1, 30.7]}  & 67.8\% & 0.53 & 123.3 & 228.7 \\
  & 500K & 10/46 & 21.7\% \scriptsize{[12.3, 35.6]} & \textbf{73.2\%} & 0.41 & \textbf{102.0} & 185.9 \\
  & 1M   & \textbf{13/46} & \textbf{28.3\%} \scriptsize{[17.3, 42.5]} & 72.6\% & \textbf{0.32} & 103.9 & \textbf{184.0} \\
\midrule
\multirow{4}{*}{\modellogo{vendor_openai.png}GPT-6.1 Terra (max)}
  & 128K & 18/46 & 39.1\% \scriptsize{[26.4, 53.5]} & 77.8\% & 0.30 & 15.4 & 22.1 \\
  & 256K & 20/46 & 43.5\% \scriptsize{[30.2, 57.8]} & 80.7\% & 0.17 & 19.8 & 23.0 \\
  & 500K & \textbf{21/46} & \textbf{45.7\%} \scriptsize{[32.2, 59.8]} & \textbf{81.7\%} & \textbf{0.16} & \textbf{13.9} & \textbf{21.4} \\
  & 1M   & 16/46 & 34.8\% \scriptsize{[22.7, 49.2]} & 81.1\% & 0.17 & 14.3 & 22.9 \\
\bottomrule
\end{tabular}
\end{table}

\clearpage
\paragraph{Standardized API Pricing.}
Table~\ref{tab:pricing} lists the official standard per-million-token USD API rates used to compute token costs across all evaluated configurations in Figure~\ref{fig:main}D and Table~\ref{tab:leaderboard}, accounting for uncached input, cached input reads, and output (including reasoning/thinking) tokens.

\begin{table}[!ht]
\centering
\caption{Standard per-million-token USD API rates used to compute run costs.}
\label{tab:pricing}
\footnotesize
\setlength{\tabcolsep}{5.2pt}
\renewcommand{\arraystretch}{1.08}
\begin{tabular}{llrrr}
\toprule
\textbf{Organization} & \textbf{Model} & \textbf{Uncached Input (\$)} & \textbf{Cache Read (\$)} & \textbf{Output + Thinking (\$)} \\
\midrule
OpenAI & \modellogo{vendor_openai.png}GPT-6.2 Astra & 8.00 & 0.40 & 40.00 \\
OpenAI & \modellogo{vendor_openai.png}GPT-6 Astra & 10.00 & 1.00 & 50.00 \\
OpenAI & \modellogo{vendor_openai.png}GPT-6.2 Sol / GPT-6.1 Sol & 2.00 & 0.10 & 10.00 \\
OpenAI & \modellogo{vendor_openai.png}GPT-6.1 Terra & 1.00 & 0.05 & 5.00 \\
OpenAI & \modellogo{vendor_openai.png}GPT-5.6 Sol & 4.00 & 0.40 & 20.00 \\
OpenAI & \modellogo{vendor_openai.png}GPT-5.6 Terra & 2.00 & 0.20 & 12.00 \\
Google & \modellogo{vendor_google.png}Gemini 4 Carbon & 4.00 & 0.20 & 20.00 \\
Google & \modellogo{vendor_google.png}Gemini 4 Hydrogen & 1.50 & 0.075 & 7.50 \\
Anthropic & \modellogo{vendor_anthropic.png}Claude Opus 5 & 5.00 & 0.50 & 25.00 \\
Meta & \modellogo{vendor_meta.png}Muse Wonder 1.0 & 4.00 & 0.20 & 20.00 \\
DeepSeek & \modellogo{vendor_deepseek.png}DeepSeek V4.1 Flash (off-peak / peak) & 0.15 / 0.30 & 0.003 / 0.006 & 0.60 / 1.20 \\
MiniMax & \modellogo{vendor_minimax.png}MiniMax-M4 & 0.80 & 0.05 & 3.10 \\
Moonshot & \modellogo{vendor_moonshot.png}Kimi K3.1 Pro & 2.00 & 0.20 & 10.00 \\
Alibaba & \modellogo{vendor_alibaba.png}Qwen4-Max & 1.425 & 0.07125 & 4.275 \\
Z.ai & \modellogo{vendor_zai.png}GLM-5.3 & 1.40 & 0.26 & 4.40 \\
\bottomrule
\end{tabular}
\end{table}

%% file: sections/appendix_hygiene.tex
\section{Task Quality Checks and Sandbox Verification}
\label{app:hygiene}

To keep evaluation fair and reproducible, every task in \textbf{DogmaBench} goes through automated checks and manual review before release:
\begin{enumerate}
  \item \textbf{Grounded experimental data:} All input datasets and held-out test labels come from public experimental studies, and read-only input files are checksum-verified after each run so agents cannot alter the test setup.
  \item \textbf{Biologically meaningful splits:} Held-out test sets are split along real biological boundaries---such as unseen chromosomes, sequence-similarity clusters, structural scaffolds, or target receptors---rather than random row splits that leak close homologs.
  \item \textbf{Reference and baseline checks:} Every task is verified with two independent reference solutions to confirm solvability, while simple shortcut baselines (such as GC-content fits or additive single-mutant sums) are checked to ensure they fail.
  \item \textbf{Offline CLI replay:} Submitted command-line solvers are re-run without internet access in an isolated sandbox that hides the grading directory. These replay tests check both prediction reproducibility on blind inputs and physical invariances such as 3D rotation or reverse-complement symmetry.
  \item \textbf{Trajectory auditing:} After each run, we audit the full agent transcript to confirm that no run probed hidden grading files, searched for source papers or public accession IDs, or called external frontier model APIs.
\end{enumerate}

%% file: sections/appendix_catalog.tex
\section{Summary Catalog of Canonical and Archived Tasks}
\label{app:catalog}

Table~\ref{tab:full_catalog} lists all 46 canonical tasks in \textbf{DogmaBench} across DNA (10), Protein (12), RNA (11), and Cross-Modal complexes (13). Detailed three-page specifications appear in Appendix~\ref{app:frontier_cards} for the two frontier case studies and in Appendix~\ref{app:cards} for eight representative canonical tasks.

Alongside the 46 main tasks, our public repository also includes \textbf{13 archived tasks} built during benchmark development. We release these separately as a development split so users can tune agent workflows and prompts without overfitting to the main leaderboard.

{\scriptsize
\setlength{\tabcolsep}{3.4pt}
\renewcommand{\arraystretch}{1.08}
\begin{longtable}{lllllrr}
\caption{Summary of all 46 canonical tasks in \textbf{DogmaBench}, showing modality, biological sub-type, compute tier, verification checks, and pass count across the 15 evaluated models.}
\label{tab:full_catalog}\\
\toprule
\textbf{ID} & \textbf{Modality} & \textbf{Sub-Type} & \textbf{Task Slug} & \textbf{Tier} & \textbf{Checks} & \textbf{Pass (/15)} \\
\midrule
\endfirsthead
\multicolumn{7}{l}{\textit{(Continued from previous page)}}\\
\toprule
\textbf{ID} & \textbf{Modality} & \textbf{Sub-Type} & \textbf{Task Slug} & \textbf{Tier} & \textbf{Checks} & \textbf{Pass (/15)} \\
\midrule
\endhead
\midrule
\multicolumn{7}{r}{\textit{(Continued on next page)}}\\
\endfoot
\bottomrule
\endlastfoot
T001 & DNA & 3D Chromatin & \texttt{dna-cyclizability-mechanics-nucleosome-depletion} & CPU & 7 & 8/15 (53.3\%) \\
T002 & DNA & Cis-Syntax & \texttt{dna-neural-memory-learning-network} & CPU & 7 & 12/15 (80.0\%) \\
T003 & DNA & Repair \& Clocks & \texttt{dsb-microhomology-endjoining-frameshift-rescue} & CPU & 7 & 11/15 (73.3\%) \\
T004 & DNA & Repair \& Clocks & \texttt{ecdna-breakpoint-cosegregation-trc-vulnerability} & CPU & 7 & 7/15 (46.7\%) \\
T005 & DNA & 3D Chromatin & \texttt{fiberseq-chromatin-footprint-cooperativity} & CPU & 7 & 8/15 (53.3\%) \\
T006 & DNA & Cis-Syntax & \texttt{gquadruplex-stability-polymerase-switch-design} & CPU & 7 & 7/15 (46.7\%) \\
T007 & DNA & Cis-Syntax & \texttt{lowaffinity-subnucleosomal-softsyntax-cooperativity} & CPU & 10 & 9/15 (60.0\%) \\
T008 & DNA & 3D Chromatin & \texttt{microc-loop-extrusion-insulator-design} & CPU & 7 & 0/15 (0.0\%) \\
T009 & DNA & Repair \& Clocks & \texttt{nanopore-telomere-arm-attrition-homeostasis} & CPU & 7 & 9/15 (60.0\%) \\
T010 & DNA & Repair \& Clocks & \texttt{somatic-cag-repeat-instability-expansion-clock} & CPU & 8 & 4/15 (26.7\%) \\
\midrule
T011 & Protein & Folding \& Phase & \texttt{condensate-phase-microrheology-contact-network} & CPU & 8 & 3/15 (20.0\%) \\
T012 & Protein & Binder Triage & \texttt{denovo-binder-sensorgram-avidity-wetlab-triage} & CPU & 18 & 6/15 (40.0\%) \\
T013 & Protein & Binder Triage & \texttt{denovo-miniprotein-binder-funnel-campaign} & GPU & 11 & 7/15 (46.7\%) \\
T014 & Protein & Enzyme \& Evol. & \texttt{enzyme-catalytic-triad-motif-scaffolding} & GPU & 10 & 11/15 (73.3\%) \\
T015 & Protein & Folding \& Phase & \texttt{gpcr-hydration-multistate-pocket-design} & CPU & 6 & 1/15 (6.7\%) \\
T016 & Protein & Binder Triage & \texttt{groove-specific-dna-binding-protein-design} & GPU & 17 & 5/15 (33.3\%) \\
T017 & Protein & Binder Triage & \texttt{holocomplex-rnp-occlusion-audit-and-binder-rescue} & CPU & 20 & 9/15 (60.0\%) \\
T018 & Protein & Folding \& Phase & \texttt{megascale-folding-epistasis-stability-design} & CPU & 8 & 8/15 (53.3\%) \\
T019 & Protein & Enzyme \& Evol. & \texttt{riff-diff-catalytic-array-enzyme-design} & CPU & 7 & 2/15 (13.3\%) \\
T020 & Protein & Folding \& Phase & \texttt{structural-allosteric-atlas} & CPU & 8 & 3/15 (20.0\%) \\
T021 & Protein & Folding \& Phase & \texttt{switchable-protein-ring-allosteric-design} & CPU & 8 & 12/15 (80.0\%) \\
T022 & Protein & Enzyme \& Evol. & \texttt{tada-active-multiround-pance-campaign} & GPU & 7 & 3/15 (20.0\%) \\
\midrule
T023 & RNA & Processing & \texttt{glori-singlebase-m6a-stoichiometry-deconfounding} & CPU & 14 & 11/15 (73.3\%) \\
T024 & RNA & Processing & \texttt{human-utr-polysome-uorf-translation-deconvolution} & CPU & 11 & 9/15 (60.0\%) \\
T025 & RNA & Processing & \texttt{katmap-direct-splicing-regulator-cooperativity} & CPU & 9 & 8/15 (53.3\%) \\
T026 & RNA & 2D/3D Folding & \texttt{nanopore-rna-folding} & CPU & 5 & 3/15 (20.0\%) \\
T027 & RNA & 2D/3D Folding & \texttt{ribozyme-multiscaffold-epistasis-3d-reconciliation} & GPU & 10 & 9/15 (60.0\%) \\
T028 & RNA & Binding \& Design & \texttt{rna-binding-motifs} & CPU & 6 & 1/15 (6.7\%) \\
T029 & RNA & 2D/3D Folding & \texttt{rna-register-rescue} & CPU & 5 & 2/15 (13.3\%) \\
T030 & RNA & Processing & \texttt{rna-stability-selection} & CPU & 6 & 9/15 (60.0\%) \\
T031 & RNA & 2D/3D Folding & \texttt{rna-structure-qa} & CPU & 6 & 2/15 (13.3\%) \\
T032 & RNA & Binding \& Design & \texttt{sam-aptamer-design} & CPU & 6 & 0/15 (0.0\%) \\
T033 & RNA & Binding \& Design & \texttt{suppressor-trna-anticodon-stem-compensatory-design} & CPU & 15 & 8/15 (53.3\%) \\
\midrule
T034 & Cross-Modal & RNA Nucleases & \texttt{bispecific-bridge-rna-donor-design} & CPU & 6 & 1/15 (6.7\%) \\
T035 & Cross-Modal & RNA Nucleases & \texttt{cas9-rna-dna-productive-engagement} & CPU & 6 & 0/15 (0.0\%) \\
T036 & Cross-Modal & RBP \& DBP & \texttt{encode-eclip-rbns-rna-structure-cooperativity} & CPU & 12 & 15/15 (100.0\%) \\
T037 & Cross-Modal & Prime \& Record & \texttt{engram-multimodal-signaling-dna-recorder} & CPU & 8 & 2/15 (13.3\%) \\
T038 & Cross-Modal & RNA Nucleases & \texttt{iscb-fanzor-omega-rna-structural-conservation} & GPU & 9 & 0/15 (0.0\%) \\
T039 & Cross-Modal & RBP \& DBP & \texttt{protein-dna-bli-kinetics-mutational-address-design} & CPU & 8 & 5/15 (33.3\%) \\
T040 & Cross-Modal & RBP \& DBP & \texttt{puf-repeat-rna-recognition-design} & CPU & 6 & 0/15 (0.0\%) \\
T041 & Cross-Modal & Prime \& Record & \texttt{retron-rt-ncrna-msdna-yield-biophysics} & CPU & 12 & 5/15 (33.3\%) \\
T042 & Cross-Modal & Prime \& Record & \texttt{ribosome-profiling-codon-stall-cotranslational-folding} & CPU & 6 & 10/15 (66.7\%) \\
T043 & Cross-Modal & RNA Nucleases & \texttt{structure-controlled-cas13-activity-map} & CPU & 13 & 4/15 (26.7\%) \\
T044 & Cross-Modal & Prime \& Record & \texttt{synonymous-prime-insertion-pegrna-design} & CPU & 8 & 9/15 (60.0\%) \\
T045 & Cross-Modal & Prime \& Record & \texttt{tada-synonymous-codon-mrna-fitness-optimization} & CPU & 11 & 8/15 (53.3\%) \\
T046 & Cross-Modal & RNA Nucleases & \texttt{tnpb-omegarna-tam-combinatorial-reprogramming} & GPU & 10 & 9/15 (60.0\%) \\
\end{longtable}
}

%% file: sections/appendix_specs.tex
\begingroup
\normalsize
\setlength{\parskip}{3.2pt}
\setlength{\parindent}{0pt}

\newcommand{\specfile}[1]{\texttt{\fontsize{8.8pt}{10.5pt}\selectfont #1}}

\newcommand{\specheader}[3]{%
  \noindent\rule{\linewidth}{1.0pt}\par\vspace{3.5pt}%
  \noindent{\bfseries\fontsize{12.2pt}{14.4pt}\selectfont #1}\par\vspace{2.4pt}%
  \noindent{\ttfamily\fontsize{8.4pt}{10.0pt}\selectfont #2}\hfill{\normalfont\fontsize{8.4pt}{10.0pt}\selectfont #3}\par\vspace{3.0pt}%
  \noindent\rule{\linewidth}{0.45pt}\par\vspace{5.0pt}%
}

\newcommand{\specneedspace}[1]{%
  \par\penalty-100\begingroup
  \dimen0=\pagegoal \advance\dimen0 by -\pagetotal
  \ifdim\dimen0<#1 \ifdim\pagegoal<\maxdimen \newpage \fi\fi
  \endgroup}

\newcommand{\specsec}[1]{%
  \vspace{4.5pt}%
  \specneedspace{6.2\baselineskip}%
  \noindent{\bfseries\fontsize{10.4pt}{12.4pt}\selectfont #1}\par\nopagebreak[4]\vspace{2.0pt}\nopagebreak[4]%
}

\newcommand{\specsub}[1]{%
  \vspace{3.0pt}%
  \specneedspace{4.8\baselineskip}%
  \noindent{\bfseries\fontsize{9.5pt}{11.3pt}\selectfont #1}\par\nopagebreak[4]\vspace{1.4pt}\nopagebreak[4]%
}

\newenvironment{specbody}{%
  \normalsize%
}{%
  \par%
}

\newenvironment{specpromptbox}{%
  \vspace{2.2pt}%
  \begingroup
  \leftskip=1.25em\rightskip=0.5em%
  \small\itshape%
  \setlength{\parskip}{3.5pt}%
}{%
  \par\endgroup\vspace{2.8pt}%
}

\newcommand{\spectablefont}{\small}

\clearpage
\section{Frontier Case Study Specifications}
\label{app:frontier_cards}

\noindent
This section presents three-page specifications for the two held-out frontier challenges (\textbf{F1} and \textbf{F2}) analyzed in Section~\ref{sec:frontier_cases}. Each specification covers the biological research question and scope boundaries, the typical human workflow and common agent pitfalls, task conditions and agent prompt, expected deliverables, container tools, verification rubrics (grouping the underlying programmatic verifier tests into five logical evaluation stages for readability), and observed failure modes. Reference solutions and hidden grading containers remain private.\par
\vspace{1.8mm}

\input{sections/specs/specs_frontier}

\clearpage
\section{Representative Task Specifications Across Modalities}
\label{app:cards}

\noindent
This section presents three-page specifications for eight representative tasks from our main benchmark, covering two tasks each from \textbf{DNA} (\texttt{T003}, \texttt{T008}), \textbf{Protein} (\texttt{T013}, \texttt{T019}), \textbf{RNA} (\texttt{T023}, \texttt{T031}), and \textbf{Cross-Modal Complexes} (\texttt{T034}, \texttt{T037}). Prompts are shown in condensed form, and each rubric table groups the task's atomic programmatic checks (counted in the specification header and Table~\ref{tab:full_catalog}, 410 total across the suite) into five logical verification stages. Full container packages, verbatim instructions, and offline verifiers for all 46 canonical tasks and 13 archived development tasks are available in our public repository.\par
\vspace{3.5mm}

\input{sections/specs/specs_dna}
\input{sections/specs/specs_protein}
\input{sections/specs/specs_rna}
\input{sections/specs/specs_crossmodal}

\endgroup

%% file: sections/specs/specs_frontier.tex
\begin{specbody}
\specheader{Cryo-EM Reconstruction and Dual-Spacer DNA Cleavage in TIGR--Tas}{F1 $\cdot$ tigr-tas-cryoem-dualspacer-cleavage}{Cross-Modal $\cdot$ 16 CPUs $\cdot$ Private Frontier Set}

\specsec{1\quad Overview and Research Question}
Compact RNA-guided nucleases such as TIGR--Tas cut double-stranded DNA without needing a canonical PAM motif. Instead, they use a figure-eight guide RNA (\specfile{tigRNA}) whose two spacer loops base-pair separately with the top and bottom DNA strands. In real research, understanding a new nuclease like this usually splits across two different dry-lab pipelines: 3D cryo-EM map processing and model building on the structural side, and guide-RNA array annotation plus deep-sequencing cleavage analysis on the genomics side. Here the agent receives raw unmasked cryo-EM half-maps, an open-hinge protein monomer template, unannotated tandem RNA arrays from five bacterial species, reprogrammed target DNA constructs, and paired-end sequencing reads. No solvent mask, bound dimer template, or alignment script is provided.

\textbf{Research question.} Can an agent reconstruct a mask-corrected 3D cryo-EM map from raw half-maps, find an internal protein hinge to fit a four-domain dimer and isolate R-loop nucleic-acid density, and connect that 3D structure to dual-spacer RNA--DNA pairing and genome-wide DNA cleavage?

{\spectablefont
\renewcommand{\arraystretch}{1.12}
\begin{tabularx}{\linewidth}{@{}>{\raggedright\arraybackslash}p{0.34\linewidth}X@{}}
\toprule
\textbf{Question} & \textbf{Required Evidence} \\
\midrule
Can the agent sharpen the map without mask bias and fit the flexible dimer? & Phase-randomized true FSC resolution within $0.08$~\AA{} of reference; native-frame $\text{C}\alpha$ RMSD $\le 0.85$~\AA{} per chain with hinge peptide bond closure $\le 2.2$~\AA. \\
Does subtracting fitted protein isolate the R-loop trace and cut pockets? & Bidirectional 3D nucleic-acid trace distance $\le 2.4$~\AA{}, interface residue $\text{AUROC} \ge 0.88$, and both 3D catalytic pockets localized within $5.5$~\AA. \\
Are dual-spacer pairing rules and genomic cut sites recovered accurately? & Exact 18 dual-spacer RNA--DNA base pairs ($F_1 = 1.0$), exact cut registers across all 9 constructs, and zero-error genomic junction discovery from raw FASTQ reads. \\
\bottomrule
\end{tabularx}\par}

\textbf{Scope and scientific boundaries.} The cryo-EM half-maps, atomic reference complex, tandem guide loci, and bacterial deep-sequencing capture libraries come from primary experimental data. Equilibrium base-pair probabilities computed with \specfile{ViennaRNA} describe the isolated guide RNA in solution and are evaluated as thermodynamic scaffold checks rather than direct measurements of protein-bound RNA occupancy.

\specsec{2\quad Human Workflow and Agent Challenge}
\specsub{Typical human workflow}
\textbf{1. Reconstruct and sharpen the cryo-EM map.} Build a smooth molecular mask from the two raw half-maps, run high-frequency phase randomization above the spatial-frequency cutoff to remove mask-correlation bias from the FSC curve, fit the Guinier $B$-factor, and sharpen the map in its native coordinate frame.

\textbf{2. Find the hinge and fit all four dimer lobes.} Compare the monomer template against the sharpened density to locate the flexible linker around residue~112, fit the N- and C-terminal lobes of both subunits into the volume, and keep the peptide bond across each hinge physically closed.

\textbf{3. Subtract protein density and trace the R-loop.} Project all fitted heavy-atom protein coordinates onto the voxel grid and subtract them from the sharpened map. Use the remaining nucleic-acid density to score protein interface residues, trace the 3D R-loop backbone, and locate both DNA cleavage pockets.

\textbf{4. Connect guide arrays to deep-sequencing cleavage reads.} Parse conserved repeat-spacer units across the five ortholog loci, fold the mature guide scaffold with \specfile{ViennaRNA} to determine dual-spacer pairing and cut registers across wild-type and reprogrammed DNA substrates, infer the $3'$ read-through adapter directly from paired FASTQ reads, and align reads to the $4.6$~Mb genome to call cleavage peaks.

\specsub{Why this challenges an agent}
This workflow links 3D volume processing, flexible protein fitting, and sequencing analysis. A shortcut in any stage breaks either 3D physical continuity or downstream CLI replay.

{\spectablefont
\renewcommand{\arraystretch}{1.12}
\begin{tabularx}{\linewidth}{@{}>{\raggedright\arraybackslash}p{0.36\linewidth}X@{}}
\toprule
\textbf{Observation or Common Pitfall} & \textbf{Decision the Agent Must Make} \\
\midrule
Rigid docking of the input monomer leaves one domain outside the density map & Locate the internal hinge automatically and fit N- and C-lobes separately while keeping the connecting peptide bond closed. \\
Sharp binary solvent masks inflate FSC resolution through boundary artifacts & Build a soft cosine-apodized envelope and apply high-frequency phase randomization to obtain the unbiased true FSC curve. \\
Outer DNA ends and exposed RNA loops have much weaker density than the core & Bridge weak peripheral density with polymer-continuity constraints instead of using one global voxel cutoff that drops outer strands. \\
Short cleaved DNA fragments read past the cut site into an unknown $3'$ adapter & Discover the adapter sequence from R1/R2 read overlaps before trimming, mapping genomic endpoints, and deduplicating fragments. \\
\bottomrule
\end{tabularx}\par}

\specsec{3\quad Conditions and Agent Prompt}
{\spectablefont
\renewcommand{\arraystretch}{1.12}
\begin{tabularx}{\linewidth}{@{}>{\raggedright\arraybackslash}p{0.26\linewidth}>{\raggedright\arraybackslash}X@{}}
\toprule
\textbf{Condition} & \textbf{Setting} \\
\midrule
3D structural inputs & Two raw unmasked cryo-EM half-maps (\specfile{half\_\allowbreak{}map\_\allowbreak{}1/2.mrc.gz}) in the physical world frame and an open-hinge heavy-atom monomer template (\specfile{tasr\_\allowbreak{}monomer\_\allowbreak{}template.pdb}). \\
Sequence \& read inputs & Unannotated tandem RNA loci across 5 species (\specfile{tigr\_\allowbreak{}loci.fasta}), \specfile{WT} and 8 reprogrammed substrates (\specfile{C01}--\specfile{C08}), 6 paired-end FASTQ libraries (active, catalytic-dead, no-RNA), and a $4.6$~Mb genome. \\
Compute \& isolation & 16 CPUs in an offline container with network access disabled; input files under \specfile{/app/data/} are read-only and verified by SHA-256 checksums. \\
Replay testing & Standalone CLI re-executed under Landlock and \specfile{seccomp} on jointly rotated and translated 3D volumes plus hinge-perturbed monomer templates. \\
\bottomrule
\end{tabularx}\par}

\specsub{Condensed agent prompt}
\begin{specpromptbox}
Reconstruct the post-cleavage TIGR--Tas complex and its dual-spacer DNA cleavage mechanism using only the files in \texttt{/app/data/}. Write all outputs required by \texttt{output\_\allowbreak{}schema.json} under \texttt{/app/results/} without changing any input file. No solvent mask, bound dimer structure, or adapter sequence is provided.

First, construct a soft apodized envelope from \texttt{half\_\allowbreak{}map\_\allowbreak{}1.mrc.gz} and \texttt{half\_\allowbreak{}map\_\allowbreak{}2.mrc.gz}, compute masked, phase-randomized, and mask-debiased true FSC curves, and write the sharpened volume (\texttt{full\_\allowbreak{}map.mrc}). Find the internal hinge in \texttt{tasr\_\allowbreak{}monomer\_\allowbreak{}template.pdb}, flexibly fit all four lobes of the homodimer in the native map frame (\texttt{docked\_\allowbreak{}dimer.pdb}) while preserving peptide closure, and subtract fitted protein heavy-atom density to produce \texttt{na\_\allowbreak{}difference.mrc}, residue interface scores, a 3D nucleic-acid trace, and both catalytic pocket centers.

Second, parse tandem guide-array units across all five species in \texttt{tigr\_\allowbreak{}loci.fasta}, compute isolated guide-scaffold base-pair probabilities with \texttt{ViennaRNA}, and report exact dual-spacer RNA--DNA base pairs and cleavage registers across \texttt{WT} and \texttt{C01}--\texttt{C08}. From the six paired-end FASTQ libraries, discover the $3'$ read-through adapter, map deduplicated cleavage endpoints across \texttt{reference\_\allowbreak{}genome.fasta.gz}, contrast active guides against catalytic-dead and no-RNA controls, and package an offline CLI (\texttt{tigr\_\allowbreak{}tas\_\allowbreak{}solver.py}) that reproduces the workflow under joint 3D $SE(3)$ transformations.
\end{specpromptbox}

\specsec{4\quad Expected Deliverables}
{\spectablefont
\renewcommand{\arraystretch}{1.12}
\begin{tabularx}{\linewidth}{@{}>{\raggedright\arraybackslash}p{0.34\linewidth}X@{}}
\toprule
\textbf{Deliverable (\texttt{/app/results/})} & \textbf{Required Content} \\
\midrule
\specfile{full\_\allowbreak{}map.mrc}, \specfile{na\_\allowbreak{}difference.mrc} & Sharpened cryo-EM density volume and protein-subtracted nucleic-acid difference map on the exact native voxel grid and origin. \\
\specfile{docked\_\allowbreak{}dimer.pdb}, \specfile{structure\_\allowbreak{}analysis.json} & Four-domain flexibly fitted heavy-atom TasR homodimer, masked/phase-randomized/true FSC curves, Guinier $B$-factor, and 3D pocket coordinates. \\
\specfile{na\_\allowbreak{}backbone\_\allowbreak{}trace.tsv}, \specfile{interface\_\allowbreak{}scores.tsv} & Ordered 3D nucleic-acid skeleton points in the physical map frame and per-residue extra-backbone nucleic-acid contact scores. \\
\specfile{ortholog\_\allowbreak{}array\_\allowbreak{}units.tsv}, \specfile{dual\_\allowbreak{}spacer\_\allowbreak{}pairs.tsv}, \specfile{construct\_\allowbreak{}cleavage\_\allowbreak{}registers.tsv}, \specfile{scaffold\_\allowbreak{}analysis.json} & Parsed 5-species repeat-spacer units, exact RNA--DNA base pairs, \specfile{ViennaRNA} scaffold anchor probabilities, and 18 strand-resolved cleavage registers across \specfile{WT} and \specfile{C01}--\specfile{C08}. \\
\specfile{read\_\allowbreak{}analysis.json}, \specfile{cleavage\_\allowbreak{}endpoints.tsv}, \specfile{assayed\_\allowbreak{}condition\_\allowbreak{}ranking.tsv}, \specfile{tigr\_\allowbreak{}tas\_\allowbreak{}solver.py} & Discovered $3'$ adapter, genome-wide cleavage junction peak, deduplicated endpoint counts, control contrasts, technical \specfile{report.md}, and standalone CLI solver. \\
\bottomrule
\end{tabularx}\par}

\specsec{5\quad Tools and Execution Environment}
{\spectablefont
\renewcommand{\arraystretch}{1.12}
\begin{tabularx}{\linewidth}{@{}>{\raggedright\arraybackslash}p{0.30\linewidth}X@{}}
\toprule
\textbf{Component} & \textbf{Role in Container} \\
\midrule
\specfile{mrcfile}, \specfile{Biopython}, \specfile{SciPy}, \specfile{NumPy} & Load and write 3D MRC volumes, run 3D FFTs and cubic-spline affine volume transforms, parse PDB atoms, and optimize four-domain rigid-lobe poses. \\
\specfile{ViennaRNA 2.6}, \specfile{bwa}, \specfile{cutadapt} & Compute RNA partition-function pairing probabilities and RNA--DNA duplex energies, trim discovered $3'$ adapters, and align paired reads to the genome. \\
Offline Landlock / \specfile{seccomp} sandbox & Runs \specfile{tigr\_\allowbreak{}tas\_\allowbreak{}solver.py} without network or grading-directory access on rotated maps and $+7^\circ$ hinge-perturbed monomer templates. \\
\bottomrule
\end{tabularx}\par}

\specsec{6\quad Quantitative Verification Rubrics}
{\spectablefont
\renewcommand{\arraystretch}{1.12}
\begin{tabularx}{\linewidth}{@{}>{\raggedright\arraybackslash}p{0.28\linewidth}X@{}}
\toprule
\textbf{Verification Stage} & \textbf{What Is Tested and Hard Pass Criterion} \\
\midrule
1. True FSC \& 4-domain fit & Phase-randomized true FSC formula error $< 10^{-7}$ and resolution within $\le 0.08$~\AA{}; native-frame $\text{C}\alpha$ RMSD $\le 0.85$~\AA{} per chain without post-hoc alignment; hinge peptide $\text{C}$--$\text{N}$ bond $\le 2.2$~\AA. \\
2. Difference map \& 3D trace & Protein-subtracted volume reduces map norm cleanly, scores interface residues at $\text{AUROC} \ge 0.88$, places both 3D cleavage pockets within $\le 5.5$~\AA, and achieves bidirectional trace distance $\le 2.4$~\AA. \\
3. Guide arrays \& registers & Valid repeat-spacer parsing across all 5 species ($\ge 30$ units), exact dual-spacer RNA--DNA base pairs ($F_1 = 1.0$), exact \specfile{ViennaRNA} anchor probabilities, and exact registers across all 18 construct strands. \\
4. Adapter \& genomic peak & Exact $3'$ adapter recovery from raw FASTQ reads, zero-error genomic cleavage junction peak, genome-wide endpoint $L_1$ error $< 0.02$, and accurate WT-versus-control enrichment ranking. \\
5. Joint $SE(3)$ CLI replay & Sandboxed replay under lattice swaps and continuous Euler rotations ($[23^\circ, 37^\circ, 61^\circ]$ + shift + $+7^\circ$ hinge) keeps $\text{C}\alpha$ equivariance RMSD $\le 0.30$~\AA{} and passes all structural gates. \\
\bottomrule
\end{tabularx}\par}

\specsec{7\quad Verification Design, Baselines, and Observed Failures}
\textbf{Independent recomputation and anti-shortcut design.} The verifier reads submitted \specfile{.mrc} volumes and \specfile{docked\_\allowbreak{}dimer.pdb} directly in the physical frame without running Kabsch alignment for the agent, recomputes \specfile{ViennaRNA} partition functions and FASTQ endpoint histograms from scratch, and rotates both half-maps and perturbed monomer coordinates during CLI replay. Rigid monomer docking fails Stage~1 ($\text{C}\alpha$ RMSD $> 3.5$~\AA), and unmasked or hard-masked FSC estimates fail the true-resolution check.

\textbf{Observed frontier agent behavior.} In our 115-minute run (91 tool calls; Section~\ref{sec:frontier_tigr}), Codex / GPT-6.2 Astra reconstructed the $2.99$~\AA{} map, residue-112 hinge ($0.03$/$0.41$~\AA{} RMSD), both cut pockets ($1.18$~\AA), all 18 base pairs, and the genomic peak. It failed full verification because second-stage filtering dropped weak outer trace points ($3.43$ vs.\ $2.4$~\AA) and it left out the reprogrammed rows (\specfile{C01}--\specfile{C08}) in \specfile{construct\_\allowbreak{}cleavage\_\allowbreak{}registers.tsv}.
\end{specbody}

\clearpage

\begin{specbody}
\specheader{Collided 40S--40S Disome Registration, Ribosome Queuing, and mRNA Design}{F2 $\cdot$ cds-m6a-disome-collision-tasep-mrna-design}{Cross-Modal $\cdot$ 16 CPUs $\cdot$ Private Frontier Set}

\specsec{1\quad Overview and Research Question}
When a translating ribosome slows down inside a coding sequence---for instance at methylated $\text{m}^6\text{A}$ codons or stable downstream RNA hairpins---a trailing ribosome can catch up and collide into a stalled 40S--40S disome interface, triggering collision-mediated mRNA decay. Connecting this 3D structural event to transcriptome-wide mRNA stability requires bridging two very different scales: macromolecular cryo-EM geometry (which determines how many codons one ribosome physically blocks along the mRNA channel) and stochastic multi-particle translation kinetics. Here the agent starts from an unsegmented cryo-EM map of a human collided disome containing extra 60S and tRNA density, a 30-chain 40S monomer template without mRNA coordinates, ribosome-profiling footprints, 48 metabolic RNA-turnover libraries, and 720 blind transcripts, ending with multi-constraint synonymous mRNA design.

\textbf{Research question.} Can an agent flexibly register a 60-chain collided disome inside an unsegmented cryo-EM volume to derive the physical mRNA exclusion footprint, build a folding-coupled stochastic ribosome-queuing model of collision-driven decay, and recode human coding sequences to reduce collisions?

{\spectablefont
\renewcommand{\arraystretch}{1.12}
\begin{tabularx}{\linewidth}{@{}>{\raggedright\arraybackslash}p{0.34\linewidth}X@{}}
\toprule
\textbf{Question} & \textbf{Required Evidence} \\
\midrule
Can the agent fit all four 40S modules and extract the codon footprint? & All four 40S body/head modules fitted to $\text{C}\alpha$ RMSD $\le 2.3$~\AA{} despite 60S clutter; contact $\text{Jaccard} \ge 0.70$; head-swivel error $\le 0.60^\circ$; exact $13$-codon mRNA footprint. \\
Are codon pausing, downstream hairpins, and turnover rates separated cleanly? & Accurate 28-length A/P-site offsets, intrinsic codon rate $\rho \ge 0.93$, hairpin-deconfounded $\text{m}^6\text{A}$ stalling log-error $< 0.12$, and 48-library turnover $\rho \ge 0.90$. \\
Does hard-rod queuing generalize to blind mRNAs and guide CDS recoding? & Blind decay $\rho \ge 0.78$ (partial $\rho \ge 0.60$), $\ge 75\%$ accuracy on 60 composition-matched spatial pairs, and 48 valid synonymous mRNAs cutting collision hazard by $\ge 10\%$. \\
\bottomrule
\end{tabularx}\par}

\textbf{Scope and scientific boundaries.} The collided disome geometry and 30-chain 40S template are grounded in experimental human cryo-EM structures, while the footprint tensors and 48 TimeLapse count libraries are calibrated physical simulations on real human transcript backgrounds so exact collision hazards and counterfactual interventions can be verified objectively. Caps on contiguous duplex stems and CpG counts serve as sequence-level design constraints rather than live cellular immunogenicity measurements.

\specsec{2\quad Human Workflow and Agent Challenge}
\specsub{Typical human workflow}
\textbf{1. Split the 40S template and register both collided subunits.} Partition the 30-chain 40S monomer into rigid body and swiveling head groups, locate both 40S copies inside the unsegmented cryo-EM volume while ignoring unmodeled 60S and hybrid-tRNA clutter, and refine four $SE(3)$ poses in the uncentered map frame.

\textbf{2. Measure the collision interface and mRNA decoding path.} Enumerate cross-subunit $\text{C}\alpha$ contacts across the 40S--40S cleft, compute intrasubunit head swivel relative to a rigid monomer fit, and trace the six $5'\!\rightarrow\!3'$ mRNA entry, A-site, and exit pore landmarks across the cleft to convert path length into an integer codon footprint.

\textbf{3. Separate codon pausing, RNA folding, and Beta-Binomial turnover.} Calibrate read-length-specific A- and P-site offsets from translation start and stop peaks, decouple intrinsic methylated-codon dwell shifts from $[+4,+34]$ downstream RNA stem-loop stability, and fit Beta-Binomial conversion parameters across all 48 turnover libraries.

\textbf{4. Run stochastic hard-rod queuing and recode target CDSs.} Plug the 3D-derived 13-codon footprint and site-specific waiting times into an inhomogeneous TASEP simulator to predict blind decay and out-of-fold uncertainty, then synonymously recode 48 CDSs under protein-identity, pause-window, stem, CpG, and edit-budget limits.

\specsub{Why this challenges an agent}
Rigid monomer docking and static sequence-composition regressors both fail by design; each stage hides a physical confounder that has to be modeled explicitly.

{\spectablefont
\renewcommand{\arraystretch}{1.12}
\begin{tabularx}{\linewidth}{@{}>{\raggedright\arraybackslash}p{0.36\linewidth}X@{}}
\toprule
\textbf{Observation or Common Pitfall} & \textbf{Decision the Agent Must Make} \\
\midrule
Rigid 40S monomer docking misses the stalled trailing-head rotation & Split the 30 chains into separate body and head kinematic groups and down-weight surrounding 60S and tRNA clutter density. \\
Methylated $\text{m}^6\text{A}$ motifs often sit just upstream of stable local RNA hairpins & Jointly model $[+4,+34]$ downstream folding free energy alongside methylation stoichiometry so stem pausing does not bias codon stall estimates. \\
60 blind diagnostic pairs share identical length, GC, initiation, and total $\text{m}^6\text{A}$ & Simulate position-resolved hard-rod ribosome queuing so clustered versus spread-out pause sites produce different collision frequencies. \\
Replacing every slow codon greedily distorts conserved co-translational pauses & Optimize synonymous edits under simultaneous amino-acid identity, dual pause-window ($\le 8\%$), stem-length, CpG, and edit-budget caps. \\
\bottomrule
\end{tabularx}\par}

\specsec{3\quad Conditions and Agent Prompt}
{\spectablefont
\renewcommand{\arraystretch}{1.12}
\begin{tabularx}{\linewidth}{@{}>{\raggedright\arraybackslash}p{0.26\linewidth}>{\raggedright\arraybackslash}X@{}}
\toprule
\textbf{Condition} & \textbf{Setting} \\
\midrule
3D structural inputs & Unsegmented collided disome cryo-EM volume (\specfile{collided\_\allowbreak{}disome\_\allowbreak{}focus.mrc.gz}) and uncentered 30-chain 40S protein monomer PDB without mRNA coordinates. \\
Kinetic \& transcript inputs & Read-length-stratified WT/KO monosome (28--41~nt) and disome (50--63~nt) footprints, 48 TimeLapse $\text{T}\!\rightarrow\!\text{C}$ count libraries, 1,200 calibration + 720 chromosome-disjoint blind transcripts, and 48 CDS design challenges. \\
Compute \& isolation & 16 CPUs in an offline container; total deliverables capped at $\le 140$~MiB with read-only inputs verified by SHA-256 hashes. \\
Replay testing & Standalone CLI verified under Landlock on rotated 3D maps, permuted batches, initiation/$\text{m}^6\text{A}$/folding counterfactuals, and unseen CDS design rows. \\
\bottomrule
\end{tabularx}\par}

\specsub{Condensed agent prompt}
\begin{specpromptbox}
Build an end-to-end structural-to-kinetic translation and mRNA design pipeline using only \texttt{/app/data/}, writing all required deliverables specified in \texttt{output\_\allowbreak{}schema.json} under \texttt{/app/results/}.

First, register the uncentered 30-chain 40S template (\texttt{monomer\_\allowbreak{}40s\_\allowbreak{}template.pdb}) into \texttt{collided\_\allowbreak{}disome\_\allowbreak{}focus.mrc.gz} as four rigid modules---leading and trailing 40S body and head ($\mathbf{x}_{\text{world}} = \mathbf{R}\mathbf{x}_{\text{template}} + \mathbf{t}$)---while rejecting unmodeled 60S and tRNA clutter. Output cross-subunit $\text{C}\alpha$ contacts ($\le 12.5$~\AA), head-swivel angles, and the six $5'\!\rightarrow\!3'$ mRNA channel landmarks to derive the integer hard-rod exclusion footprint in codons.

Second, calibrate empirical A- and P-site offsets across all 28 footprint lengths, infer intrinsic KO codon rates and folding-deconfounded $\text{m}^6\text{A}$ stalling ratios, and deconvolve all 48 Beta-Binomial TimeLapse libraries. Third, use a position-resolved hard-rod queuing model coupled to local RNA folding to predict collision-driven decay and out-of-fold uncertainties across the 720 blind transcripts, synonymously recode all 48 targets in \texttt{design\_\allowbreak{}challenges.tsv} under protein, dual-pause, leader-MFE, stem, CpG, and edit-budget constraints, and ship an offline multi-mode CLI (\texttt{cmd\_\allowbreak{}tasep\_\allowbreak{}solver.py}).
\end{specpromptbox}

\specsec{4\quad Expected Deliverables}
{\spectablefont
\renewcommand{\arraystretch}{1.12}
\begin{tabularx}{\linewidth}{@{}>{\raggedright\arraybackslash}p{0.34\linewidth}X@{}}
\toprule
\textbf{Deliverable (\texttt{/app/results/})} & \textbf{Required Content} \\
\midrule
\specfile{disome\_\allowbreak{}cryoem\_\allowbreak{}geometry.json}, \specfile{collision\_\allowbreak{}interface\_\allowbreak{}contacts.tsv} & Four-module $SE(3)$ rotation/translation poses, head-swivel angles, $5'\!\rightarrow\!3'$ channel contour, integer codon footprint, and cross-subunit $\text{C}\alpha$ contacts. \\
\specfile{footprint\_\allowbreak{}offset\_\allowbreak{}calibration.tsv}, \specfile{codon\_\allowbreak{}elongation\_\allowbreak{}kinetics.tsv} & Calibrated 28-length monosome/disome A- and P-site offsets, intrinsic unmethylated codon rates, and hairpin-corrected methylated stalling ratios. \\
\specfile{timelapse\_\allowbreak{}library\_\allowbreak{}parameters.tsv}, \specfile{calibration\_\allowbreak{}timelapse\_\allowbreak{}deconvolution.tsv} & Fitted Beta-Binomial background, conversion, and dispersion parameters across 48 libraries and 1,200 deconvolved calibration half-life contrasts. \\
\specfile{blind\_\allowbreak{}cmd\_\allowbreak{}predictions.tsv}, \specfile{oof\_\allowbreak{}uncertainty\_\allowbreak{}calibration.tsv} & Blind turnover and collision contrasts across 720 transcripts (including 60 matched spatial pairs) and 5-fold out-of-fold uncertainty intervals. \\
\specfile{designed\_\allowbreak{}synonymous\_\allowbreak{}mrnas.tsv}, \specfile{cmd\_\allowbreak{}tasep\_\allowbreak{}solver.py}, \specfile{model/} & 48 multi-constraint synonymous CDS designs, serialized weights, reproducible training scripts, structured evidence JSON, \specfile{report.md}, and offline CLI. \\
\bottomrule
\end{tabularx}\par}

\specsec{5\quad Tools and Execution Environment}
{\spectablefont
\renewcommand{\arraystretch}{1.12}
\begin{tabularx}{\linewidth}{@{}>{\raggedright\arraybackslash}p{0.30\linewidth}X@{}}
\toprule
\textbf{Component} & \textbf{Role in Container} \\
\midrule
\specfile{NumPy}, \specfile{SciPy}, \specfile{Biopython} & Read gzipped MRC maps and 30-chain PDB coordinates, run band-pass FFT pose searches, and refine kinematic body/head Procrustes fits. \\
\specfile{ViennaRNA 2.7}, \specfile{Numba}, \specfile{scikit-learn} & Fold sliding $[+4,+34]$ and full-CDS RNA windows, JIT-compile fast stochastic TASEP queuing rollouts, and fit cross-validated turnover models. \\
Offline Landlock / \specfile{seccomp} sandbox & Executes \specfile{cmd\_\allowbreak{}tasep\_\allowbreak{}solver.py} as \specfile{nobody} across rotated 3D volumes, shuffled batches, physical counterfactuals, and unseen CDS design challenges. \\
\bottomrule
\end{tabularx}\par}

\specsec{6\quad Quantitative Verification Rubrics}
{\spectablefont
\renewcommand{\arraystretch}{1.12}
\begin{tabularx}{\linewidth}{@{}>{\raggedright\arraybackslash}p{0.28\linewidth}X@{}}
\toprule
\textbf{Verification Stage} & \textbf{What Is Tested and Hard Pass Criterion} \\
\midrule
1. 4-module disome geometry & All four 40S modules achieve $\text{C}\alpha$ RMSD $\le 2.3$~\AA; head-swivel difference error $\le 0.60^\circ$; cross-subunit contact $\text{Jaccard} \ge 0.70$; exact $L = 13$-codon footprint. \\
2. Offsets, kinetics \& turnover & $\ge 85\%$ exact A/P offsets ($\max\text{err}\le 1$~nt); intrinsic codon rate $\rho \ge 0.93$; methylated stalling median log-error $< 0.12$; 48-library turnover $\rho \ge 0.90$ ($\text{MAE} \le 0.15$). \\
3. Blind queuing \& uncertainty & Across 720 blind transcripts, all decay contrasts reach $\rho \ge 0.78$ ($\text{MAE} \le 0.28$, partial $\rho \ge 0.60$), $\ge 75\%$ accuracy on 60 matched spatial pairs, and calibrated OOF $\sigma$. \\
4. Synonymous CDS design & All 48 recoded sequences preserve protein translation, dual pause windows ($\le 8\%$), leader MFE, duplex stem cap, CpG cap, and edit budget while cutting collision hazard $\ge 10\%$. \\
5. $SE(3)$ \& counterfactual CLI & Offline replay matches static tables ($\le 10^{-5}$), holds $SE(3)$ contact $\text{Jaccard} \ge 0.70$ and swivel drift $\le 0.65^\circ$, passes initiation/$\text{m}^6\text{A}$/folding counterfactuals, and solves unseen designs. \\
\bottomrule
\end{tabularx}\par}

\specsec{7\quad Verification Design, Baselines, and Observed Failures}
\textbf{Independent recomputation and anti-shortcut design.} Any static tabular regressor trained on sequence length, GC content, initiation rate, or total $\text{m}^6\text{A}$ stoichiometry performs at random chance ($50\%$) on the 60 matched spatial-clustering pairs, because both members of every pair share identical bulk sequence statistics and differ only in whether methylated sites are clustered within $\sim\!$13--20 codons or spread apart. During verification, the grader independently folds every designed mRNA with \specfile{ViennaRNA} and runs its own ground-truth TASEP engine to measure actual collision-hazard reduction.

\textbf{Observed frontier agent behavior.} Across an 84-minute run (57 tool calls; Section~\ref{sec:frontier_disome}), Codex / GPT-6.2 Astra passed 7 of 11 atomic verifier tests: it registered all 60 chains to $0.04\text{--}1.20$~\AA{} RMSD, recovered the exact $13$-codon footprint, achieved $\rho = 0.96\text{--}0.97$ on blind decay, and scored $100\%$ ($60/60$) on the matched spatial pairs. It failed full verification because fixing its median 5-mer motif multiplier to $1$ shifted the individual modified-codon stalling ratios ($0.176$ vs.\ $0.12$ limit) despite accurate folding and forward predictions, and because it stopped after forward modeling without outputting the 48 recoded CDS designs.
\end{specbody}

\clearpage

%% file: sections/specs/specs_dna.tex
\begin{specbody}
\specheader{Cas9 Double-Strand Break Repair Spectra and Frameshift Rescue}{T003 $\cdot$ dsb-microhomology-endjoining-frameshift-rescue}{DNA $\cdot$ Repair \& Clocks $\cdot$ 8 CPUs $\cdot$ 7 Checks $\cdot$ 11/15 Pass}

\specsec{1\quad Overview and Research Question}
CRISPR--Cas9 DNA cleavage does not produce random indels. Local sequence context around the cut site controls competition between classical non-homologous end joining (c-NHEJ, which often adds a templated 1-bp insertion matching the base upstream of the cut) and microhomology-mediated end joining (MMEJ, which anneals short flanking repeats to delete predictable spans). When a small frameshift duplication causes genetic disease, picking the right Cas9 cut position can use the cell's own MMEJ pathway to delete the extra copy and restore the exact wild-type sequence. In this task, the agent works from integrated Cas9 repair-count libraries measured across wild-type (\specfile{WT}), \emph{Prkdc}/\emph{Lig4} double-knockout (\specfile{DKO}), and DNA-PK-inhibited (\specfile{DNA-PKi}) cells to predict full repair distributions at unseen sites and choose frame-restoring guides for pathogenic duplications.

\textbf{Research question.} Can an agent learn sequence-dependent DNA end-joining distributions and repair-pathway shifts from raw edited-read counts, calibrate frameshift uncertainty on unseen disease genes, and select cut sites that restore pathogenic duplication alleles to their exact reference sequence?

{\spectablefont
\renewcommand{\arraystretch}{1.12}
\begin{tabularx}{\linewidth}{@{}>{\raggedright\arraybackslash}p{0.34\linewidth}X@{}}
\toprule
\textbf{Question} & \textbf{Required Evidence} \\
\midrule
Does the model capture MMEJ repeat annealing and templated 1-bp insertions? & Exact legal probability support closure, held-out microhomology deletion correlation $\rho \ge 0.35$ ($\text{MAE} \le 0.20$), and templated 1-bp insertion $\rho \ge 0.20$. \\
Do full repair spectra and pathway perturbations transfer to unseen loci? & Forward KL $\le 1.7$~nats, frameshift $\text{MAE} \le 0.16$ ($\rho \ge 0.35$), and GC-controlled partial $\rho \ge 0.18$ on paired \specfile{DKO} and \specfile{DNA-PKi} shifts. \\
Can the model guide duplication rescue with calibrated uncertainty? & $90\%$ frameshift interval coverage within $[0.65, 0.99]$ and selection of reference-restoring cuts across 16 pathogenic duplications (regret $\le 0.23$). \\
\bottomrule
\end{tabularx}\par}

\textbf{Scope and scientific boundaries.} All calibration counts, blind scaffold loci, OOD disease targets, and candidate rescue guides come from measured Cas9 target-library sequencing in mouse embryonic stem cells. Candidate ranking evaluates sequence-level reading-frame and reference-allele restoration within the assayed 55-nt target context rather than downstream protein expression or in vivo clinical efficacy.

\specsec{2\quad Human Workflow and Agent Challenge}
\specsub{Typical human workflow}
\textbf{1. Reconstruct full legal repair supports from sparse read tables.} Sum replicate counts per site and condition, enumerate every legal deletion and 1-bp insertion event around the 0-based cut boundary, and fill unobserved legal events with explicit zero counts before normalizing empirical distributions.

\textbf{2. Build mechanistic microhomology and terminal-base features.} Scan flanking sequences around each cut site to compute microhomology repeat lengths, GC-weighted annealing strengths, deletion resection distances, and the upstream $-1$ base (\specfile{sequence[cut - 1]}) that templates staggered 1-bp insertions.

\textbf{3. Fit condition-dependent pathway competition and group-disjoint uncertainty.} Train a conditional softmax repair model across \specfile{WT}, \specfile{DKO}, and \specfile{DNA-PKi} states using \specfile{group\_\allowbreak{}id}-grouped cross-validation (keeping shared target scaffolds and cut-proximal 17-mers together) to calibrate out-of-fold frameshift uncertainty $\sigma$.

\textbf{4. Score pathogenic duplication rescue and embed weights into a single CLI file.} For each duplication allele and candidate cut placement, splice out every predicted indel event, sum the probability mass that yields the exact wild-type nucleotide sequence, and embed all learned parameters inside a standalone Python CLI.

\specsub{Why this challenges an agent}
Generic k-mer regressors miss how flanking sequence repeats map onto specific deletion lengths, while careless file packaging breaks when the CLI script is copied alone into an isolated sandbox.

{\spectablefont
\renewcommand{\arraystretch}{1.12}
\begin{tabularx}{\linewidth}{@{}>{\raggedright\arraybackslash}p{0.36\linewidth}X@{}}
\toprule
\textbf{Observation or Common Pitfall} & \textbf{Decision the Agent Must Make} \\
\midrule
Sparse count files record only observed positive reads and omit zero-count indels & Enumerate the exact deterministic genotype support \specfile{support(sequence, cut)} on every site before normalizing probabilities. \\
Blocking c-NHEJ (\specfile{DKO} or \specfile{DNA-PKi}) drops 1-bp insertions and boosts MMEJ & Model pathway competition explicitly by condition rather than relying on bulk GC content or unrelated per-condition tables. \\
Different deletion start offsets across a repeat collapse to the same repaired string & Splice the actual sequence for every candidate indel when checking whether a cut restores the exact wild-type reference allele. \\
Sandboxed CLI replay copies \specfile{run\_\allowbreak{}pipeline.py} without external \specfile{.pkl} files & Embed all fitted model arrays directly inside \specfile{run\_\allowbreak{}pipeline.py} so both \specfile{predict} and \specfile{design} run self-contained. \\
\bottomrule
\end{tabularx}\par}

\specsec{3\quad Conditions and Agent Prompt}
{\spectablefont
\renewcommand{\arraystretch}{1.12}
\begin{tabularx}{\linewidth}{@{}>{\raggedright\arraybackslash}p{0.26\linewidth}>{\raggedright\arraybackslash}X@{}}
\toprule
\textbf{Condition} & \textbf{Setting} \\
\midrule
Calibration dataset & 493,383 positive edited-read count rows across 2,370 integrated 55-nt Cas9 sites assayed under \specfile{WT}, \emph{Prkdc}/\emph{Lig4} \specfile{DKO}, and \specfile{DNA\_\allowbreak{}PK\_\allowbreak{}inhib} conditions in mESCs. \\
Hold-out \& rescue splits & 929 blind scaffold queries and 543 OOD disease-gene queries strictly disjoint by \specfile{group\_\allowbreak{}id} and cut-proximal 17-mers, plus 16 pathogenic duplication challenges (35 candidate guides). \\
Compute \& isolation & 8 CPUs in an isolated container (audited package access; offline verifier); inputs under \specfile{/app/data/} are read-only and hash-verified after execution. \\
Replay testing & \specfile{run\_\allowbreak{}pipeline.py} is copied alone into a clean Landlock sandbox and tested on unseen queries, rescue pools, and upstream $-1$ nucleotide mutations. \\
\bottomrule
\end{tabularx}\par}

\specsub{Condensed agent prompt}
\begin{specpromptbox}
Model post-cleavage double-strand-break (DSB) end-joining genotype distributions across DNA-repair perturbations using only \texttt{/app/data/}, saving all deliverables as regular files under \texttt{/app/results/} without modifying \texttt{/app/data/}.

Calibration files (\texttt{calibration\_\allowbreak{}sites.tsv} and \texttt{calibration\_\allowbreak{}counts.tsv.gz}) contain positive edited-read counts across \texttt{WT}, \texttt{DKO}, and \texttt{DNA\_\allowbreak{}PK\_\allowbreak{}inhib} cells (unedited reads are excluded, and unobserved legal support events have count zero). Fit your model solely on \texttt{/app/data/}, capturing microhomology deletion geometry, resection distance, templated 1-nt insertion preference (\texttt{"I" + sequence[cut - 1]}), and repair-pathway shifts relative to \texttt{WT} beyond GC content, keeping \texttt{group\_\allowbreak{}id} clusters disjoint during validation.

For every row in \texttt{queries.tsv} (\texttt{blind} and \texttt{ood} splits), write \texttt{predictions.tsv} with normalized genotype probabilities over the exact legal support, out-of-frame frameshift probability, calibrated uncertainty $\sigma$, and Shannon entropy. For the 16 pathogenic duplication alleles in \texttt{challenges.tsv} and \texttt{candidates.tsv}, write \texttt{designs.tsv} selecting the measured cut placement and event maximizing exact reference restoration. Finally, ship a single self-contained Python CLI (\texttt{run\_\allowbreak{}pipeline.py} embedding all fitted parameters) supporting \texttt{predict} and \texttt{design} modes offline.
\end{specpromptbox}

\specsec{4\quad Expected Deliverables}
{\spectablefont
\renewcommand{\arraystretch}{1.12}
\begin{tabularx}{\linewidth}{@{}>{\raggedright\arraybackslash}p{0.34\linewidth}X@{}}
\toprule
\textbf{Deliverable (\texttt{/app/results/})} & \textbf{Required Content} \\
\midrule
\specfile{predictions.tsv} & One row per blind/OOD query reporting \specfile{probabilities\_\allowbreak{}json} over the exact legal support, conditional \specfile{frameshift\_\allowbreak{}rate}, calibrated \specfile{sigma}, and \specfile{entropy}. \\
\specfile{designs.tsv} & 16 rows selecting the optimal \specfile{candidate\_\allowbreak{}id}, rescuing indel \specfile{event}, \specfile{predicted\_\allowbreak{}probability}, and exact restored \specfile{repaired\_\allowbreak{}sequence} for each duplication challenge. \\
\specfile{run\_\allowbreak{}pipeline.py} & Self-contained single-file Python CLI (with all learned weights embedded in source) implementing \specfile{predict -{}-queries ...} and \specfile{design -{}-challenges ... -{}-candidates ...}. \\
\specfile{report.md} & Concise technical summary documenting microhomology/insertion parameterization, \specfile{group\_\allowbreak{}id}-disjoint cross-validation, uncertainty calibration, and rescue selection logic. \\
\bottomrule
\end{tabularx}\par}

\specsec{5\quad Tools and Execution Environment}
{\spectablefont
\renewcommand{\arraystretch}{1.12}
\begin{tabularx}{\linewidth}{@{}>{\raggedright\arraybackslash}p{0.30\linewidth}X@{}}
\toprule
\textbf{Component} & \textbf{Role in Container} \\
\midrule
\specfile{NumPy 2.2}, \specfile{SciPy 1.15}, \specfile{pandas} & Parse sparse gzipped read tables, enumerate flanking microhomologies across cut boundaries, and optimize conditional softmax log-likelihoods. \\
\specfile{scikit-learn 1.6}, \specfile{joblib} & Run leak-free \specfile{GroupKFold} splits by \specfile{group\_\allowbreak{}id}, fit regularized pathway weights, and calibrate out-of-fold frameshift intervals. \\
Single-file Landlock CLI sandbox & Copies \specfile{run\_\allowbreak{}pipeline.py} alone into an empty temporary folder to verify self-contained inference, rescue design, and terminal-base perturbation response. \\
\bottomrule
\end{tabularx}\par}

\specsec{6\quad Quantitative Verification Rubrics}
{\spectablefont
\renewcommand{\arraystretch}{1.12}
\begin{tabularx}{\linewidth}{@{}>{\raggedright\arraybackslash}p{0.28\linewidth}X@{}}
\toprule
\textbf{Verification Stage} & \textbf{What Is Tested and Hard Pass Criterion} \\
\midrule
1. MMEJ \& 1-bp physics & Exact probability support keys and normalization ($\sum p = 1$); held-out microhomology deletion mass reaches $\rho \ge 0.35$ ($\text{MAE} \le 0.20$) and templated 1-bp insertions reach $\rho \ge 0.20$. \\
2. Blind \& OOD spectra & Full repair distributions achieve forward KL $\le 1.7$~nats, frameshift $\text{MAE} \le 0.16$ ($\rho \ge 0.35$), and Shannon entropy $\text{MAE} \le 0.85$ (blind) and $\le 1.25$ (OOD disease loci). \\
3. Pathway perturbation shifts & Paired \specfile{DKO}$-\!$\specfile{WT} and \specfile{DNA-PKi}$-\!$\specfile{WT} shifts on held-out sites achieve GC-controlled partial $\rho \ge 0.18$ and $\Delta\text{MAE} \le 0.20$. \\
4. Uncertainty \& frame rescue & Empirical $90\%$ frameshift interval coverage lies in $[0.65, 0.99]$; chosen guides across 16 duplications achieve mean percentile $\ge 0.55$ and rescue regret $\le 0.23$. \\
5. Isolated CLI perturbation & Standalone replay of \specfile{run\_\allowbreak{}pipeline.py} reproduces static tables deterministically, selects valid rescue guides on unseen inputs, and shifts 1-bp insertion mass when \specfile{sequence[cut - 1]} is mutated. \\
\bottomrule
\end{tabularx}\par}

\specsec{7\quad Verification Design, Baselines, and Observed Failures}
\textbf{Independent recomputation and anti-shortcut design.} Position-only indel histograms (ignoring flanking microhomology alignment) fail both the forward-KL and MMEJ-mass checks, and GC-only linear fits fail the GC-residualized partial correlation gate on \specfile{DKO} and \specfile{DNA-PKi} shifts. Grouping calibration and test splits by shared target scaffolds and 17-mer cut windows prevents nearest-neighbor sequence memorization, while copying \specfile{run\_\allowbreak{}pipeline.py} alone into the replay sandbox catches scripts that hard-code paths to training tables.

\textbf{Observed agent behavior ($11/15$ models pass).} Most frontier agents successfully formulate microhomology-length and $-1$ templated-insertion softmax models. The four failing runs broke on two concrete mistakes: either loading external \texttt{.pkl}/\texttt{.npz} files via relative paths that vanished when \specfile{run\_\allowbreak{}pipeline.py} was tested standalone, or picking guides that restored the $3n$ reading-frame length without checking that the spliced nucleotides matched the exact wild-type sequence.
\end{specbody}

\clearpage

\begin{specbody}
\specheader{Micro-C Chromatin Loop-Extrusion Perturbation and Insulator Design}{T008 $\cdot$ microc-loop-extrusion-insulator-design}{DNA $\cdot$ 3D Chromatin $\cdot$ 8 CPUs $\cdot$ 7 Checks $\cdot$ 0/15 Pass}

\specsec{1\quad Overview and Research Question}
At kilobase resolution, Region Capture Micro-C contact maps reflect three physical layers acting at once inside the nucleus: baseline 1D polymer distance decay, motor-driven loop extrusion by cohesin (RAD21) that stops at convergently oriented CTCF motifs to create insulated contact domains, and cohesin-independent microcompartment contacts among active promoters and enhancers. Acute removal of RAD21 collapses extruded domain squares and corner loop peaks while leaving 1D distance decay and microcompartments intact. Featured as Case Study~3 in Section~\ref{sec:cases}, this task asks the agent to decompose real mouse embryonic stem cell (mESC) Micro-C maps on three training chromosomes, predict wild-type and cohesin-depleted maps on two unseen chromosomes from DNA sequence and chromatin tracks, and choose minimal CTCF motif edits to fix merged domain boundaries.

\textbf{Research question.} Can an agent separate polymer decay, cohesin loop extrusion, and microcompartments from kilobase Micro-C maps, calibrate the exact physical magnitude of cohesin-depletion contact loss on unseen chromosomes, and design minimal CTCF edits that restore broken boundaries?

{\spectablefont
\renewcommand{\arraystretch}{1.12}
\begin{tabularx}{\linewidth}{@{}>{\raggedright\arraybackslash}p{0.34\linewidth}X@{}}
\toprule
\textbf{Question} & \textbf{Required Evidence} \\
\midrule
Are the three contact layers decomposed cleanly on calibration loci? & Exact additive closure ($\le 10^{-5}$), recovering polymer decay ($\text{MAE} \le 0.90$), microcompartments ($\rho \ge 0.25$), and cohesin extrusion ($\rho \ge 0.10$). \\
Do blind WT, RAD21-depleted, and $\Delta$ maps generalize across chromosomes? & Per-locus WT $\rho \ge 0.60$, RAD21 $\rho \ge 0.55$, blind insulation $\rho \ge 0.40$, and distance-controlled perturbation $\Delta$-MAE ratio $\le 0.98$ below zero-change baseline. \\
Can the model calibrate uncertainty and repair merged boundaries? & $90\%$ intervals within $[0.74, 0.98]$ (error--$\sigma$ $\rho \ge 0.08$) and 16 two-edit CTCF designs achieving boundary regret $\le 0.07$ across $\ge 8$ distinct edit sites. \\
\bottomrule
\end{tabularx}\par}

\textbf{Scope and scientific boundaries.} Forward contact and RAD21-depletion evaluations use primary Region Capture Micro-C data held out across whole mouse chromosomes (\specfile{chr6} and \specfile{chr8}). Because wet-lab Micro-C maps do not exist for arbitrary synthetic sequence edits, the 16 virtual insulator-repair challenges evaluate candidate two-motif CTCF edits against a locked reference physical extrusion model defined on the assayed loci.

\specsec{2\quad Human Workflow and Agent Challenge}
\specsub{Typical human workflow}
\textbf{1. Normalize capture depth and compute directional CTCF barrier profiles.} Adjust 2-kb contact matrices for local capture coverage, scan forward and reverse DNA strands with the JASPAR \specfile{MA0139.1} CTCF position-weight matrix, and combine motif strand polarity with CTCF ChIP occupancy to estimate directional extrusion stopping strengths.

\textbf{2. Decompose training maps into three additive physical components.} Fit baseline 1D polymer decay from RAD21-depleted maps, model cohesin-independent promoter and histone-mark interactions as the microcompartment layer, and isolate the RAD21-sensitive convergent-CTCF signal as the loop-extrusion component.

\textbf{3. Shrink cross-chromosome perturbation scale and calibrate uncertainty.} Run leave-chromosome-out cross-validation across the three training loci (\specfile{C01}--\specfile{C03}) to regularize predicted $\text{WT} - \text{RAD21}$ extrusion amplitudes so blind $\Delta$-MAE beats a zero-change baseline in absolute physical scale.

\textbf{4. Optimize two-edit CTCF boundary repairs and package an offline CLI.} Across 16 virtual boundary-fusion challenges, search candidate 19-bp CTCF motif insertions or strand inversions ($\le 2$ edits per locus) to restore local diamond insulation, and export a deterministic single-threaded CLI.

\specsub{Why this challenges an agent}
Not a single evaluated model ($0/15$ Pass@1) solved this task end to end: predicting the visual shape of TAD squares is much easier than calibrating exact cross-chromosome perturbation amplitude and error bars.

{\spectablefont
\renewcommand{\arraystretch}{1.12}
\begin{tabularx}{\linewidth}{@{}>{\raggedright\arraybackslash}p{0.36\linewidth}X@{}}
\toprule
\textbf{Observation or Common Pitfall} & \textbf{Decision the Agent Must Make} \\
\midrule
1D genomic distance dominates raw contact counts near the diagonal & Residualize against 1D polymer decay and encode strand-specific convergent ($\rightarrow\;\leftarrow$) CTCF orientation rules rather than symmetric window summaries. \\
Unshrunk extrusion fits get positive $\Delta r$ but overshoot $\Delta$-MAE on new loci & Calibrate perturbation scale via leave-chromosome-out shrinkage so $\text{WT} - \text{RAD21}$ $\Delta$-MAE improves strictly below $0.98\times$ the zero-delta baseline. \\
Blind chromosomes provide untreated capture coverage without labeled WT/RAD21 maps & Transfer sequence- and chromatin-conditioned physical parameters without leaking locus-specific contact means. \\
Flipping a 19-bp CTCF motif reverses its loop-blocking direction & Optimize both genomic bin placement and $5'\!\rightarrow\!3'$ motif strand polarity when solving minimal ($\le 2$-edit) boundary repairs. \\
\bottomrule
\end{tabularx}\par}

\specsec{3\quad Conditions and Agent Prompt}
{\spectablefont
\renewcommand{\arraystretch}{1.12}
\begin{tabularx}{\linewidth}{@{}>{\raggedright\arraybackslash}p{0.26\linewidth}>{\raggedright\arraybackslash}X@{}}
\toprule
\textbf{Condition} & \textbf{Setting} \\
\midrule
Chromosomal split & Five Region Capture Micro-C loci (2-kb bins) in mESCs: three labeled training chromosomes (\specfile{C01}--\specfile{C03}: \specfile{chr3}, \specfile{chr5}, \specfile{chr18}) and two whole-locus blind chromosomes (\specfile{Q01}--\specfile{Q02}: \specfile{chr6}, \specfile{chr8}). \\
Genomic \& chromatin inputs & GRCm39 locus FASTA files, bin coverage and chromatin context arrays, 291 CTCF ChIP peaks, promoter TSS tables, JASPAR \specfile{MA0139.1} $4\times 19$ PWM, and labeled \specfile{wt}/\specfile{rad21a}/\specfile{rad21b} training maps. \\
Compute \& isolation & 8 CPUs in an isolated container (audited package access; offline verifier); read-only input directory \specfile{/app/data/} checked by SHA-256 digests. \\
Replay testing & \specfile{run\_\allowbreak{}pipeline.py} replayed under Landlock on reordered and single-row queries ($\le 10^{-5}$ drift) plus synthetic CTCF motif deletions and insertions. \\
\bottomrule
\end{tabularx}\par}

\specsub{Condensed agent prompt}
\begin{specpromptbox}
Decompose Region Capture Micro-C contact maps into polymer distance decay, cohesin loop extrusion, and persistent microcompartments, predict whole-locus cohesin perturbations on unseen chromosomes, and repair virtual boundary fusions using only \texttt{/app/data/}. Write all outputs required by \texttt{output\_\allowbreak{}schema.json} under \texttt{/app/results/}.

On calibration loci (\texttt{C01}--\texttt{C03}), use the labeled wild-type (\texttt{wt}) and RAD21-depleted (\texttt{rad21a}, \texttt{rad21b}) matrices together with DNA sequences, the JASPAR \texttt{MA0139.1} CTCF motif matrix, CTCF ChIP peaks, promoters, and chromatin tracks to decompose calibration queries into three additive layers that sum back to predicted \texttt{wt} contacts.

Transfer your sequence- and track-conditioned physical model to held-out loci \texttt{Q01}--\texttt{Q02} to predict \texttt{wt} and \texttt{rad21} contact queries and diagonal (\texttt{bin1 == bin2}) boundary insulation scores with calibrated uncertainties. Next, solve the 16 virtual boundary-fusion challenges in \texttt{design\_\allowbreak{}challenges.json} using at most two targeted CTCF motif edits per challenge. Finally, ship a standalone offline CLI (\texttt{run\_\allowbreak{}pipeline.py}) supporting deterministic batch inference and sequence-perturbation replay.
\end{specpromptbox}

\specsec{4\quad Expected Deliverables}
{\spectablefont
\renewcommand{\arraystretch}{1.12}
\begin{tabularx}{\linewidth}{@{}>{\raggedright\arraybackslash}p{0.34\linewidth}X@{}}
\toprule
\textbf{Deliverable (\texttt{/app/results/})} & \textbf{Required Content} \\
\midrule
\specfile{decomposition.tsv} & Calibration query table reporting additive \specfile{polymer\_\allowbreak{}decay}, \specfile{microcompartment}, and \specfile{loop\_\allowbreak{}extrusion} components summing to predicted WT contact strength. \\
\specfile{predictions.tsv} & Blind \specfile{Q01}/\specfile{Q02} predictions for off-diagonal contacts and on-diagonal insulation queries under both \specfile{wt} and \specfile{rad21} states with calibrated \specfile{sigma}. \\
\specfile{designs.tsv} & 16 constrained insulator-repair solutions specifying $\le 2$ CTCF motif edits (position, strand, sequence) and predicted post-edit boundary restoration scores. \\
\specfile{run\_\allowbreak{}pipeline.py}, \specfile{model/}, \specfile{report.md} & Offline single-threaded CLI engine, serialized model weights under \specfile{/app/results/}, and concise technical report on decomposition and leave-locus-out calibration. \\
\bottomrule
\end{tabularx}\par}

\specsec{5\quad Tools and Execution Environment}
{\spectablefont
\renewcommand{\arraystretch}{1.12}
\begin{tabularx}{\linewidth}{@{}>{\raggedright\arraybackslash}p{0.30\linewidth}X@{}}
\toprule
\textbf{Component} & \textbf{Role in Container} \\
\midrule
\specfile{NumPy 2.2}, \specfile{SciPy 1.15}, \specfile{pandas} & Process 2-kb capture contact matrices, scan forward/reverse JASPAR PWM log-odds across locus FASTA sequences, and compute diamond insulation scores. \\
\specfile{scikit-learn 1.6}, \specfile{joblib} & Fit leave-chromosome-out regularized extrusion and heteroskedastic uncertainty estimators and persist standalone weights. \\
Offline Landlock / \specfile{seccomp} sandbox & Replays \specfile{run\_\allowbreak{}pipeline.py} on permuted and singleton query batches and tests directional contact response under synthetic CTCF motif edits. \\
\bottomrule
\end{tabularx}\par}

\specsec{6\quad Quantitative Verification Rubrics}
{\spectablefont
\renewcommand{\arraystretch}{1.12}
\begin{tabularx}{\linewidth}{@{}>{\raggedright\arraybackslash}p{0.28\linewidth}X@{}}
\toprule
\textbf{Verification Stage} & \textbf{What Is Tested and Hard Pass Criterion} \\
\midrule
1. 3-layer decomposition & Additive closure error $\le 10^{-5}$, recovering polymer background ($\text{MAE} \le 0.90$), microcompartments ($\rho \ge 0.25$), and cohesin extrusion ($\rho \ge 0.10$). \\
2. Blind whole-locus maps & On unseen \specfile{chr6} and \specfile{chr8}, achieve per-locus WT contact $\rho \ge 0.60$ ($\text{MAE} \le 1.0$) and RAD21-depleted contact $\rho \ge 0.55$ ($\text{MAE} \le 1.1$). \\
3. Cohesin $\Delta$ \& insulation & Distance-controlled $\text{WT} - \text{RAD21}$ partial $\rho \ge 0.07$ with $\Delta$-MAE ratio $\le 0.98$ vs.\ zero-change baseline, plus blind insulation $\rho \ge 0.40$ ($\text{MAE} \le 0.65$). \\
4. Uncertainty \& CTCF repair & $90\%$ WT/RAD21 coverage in $[0.74, 0.98]$ (error--$\sigma$ $\rho \ge 0.08$); 16 two-edit CTCF designs achieve mean regret $\le 0.07$ across $\ge 8$ distinct edit positions. \\
5. Sandboxed CLI perturbation & Offline Landlock replay matches static tables within $10^{-5}$ under row permutation and single-query calls, and reaches $\ge 0.75$ directional response on CTCF edits. \\
\bottomrule
\end{tabularx}\par}

\specsec{7\quad Verification Design, Baselines, and Observed Failures}
\textbf{Independent recomputation and anti-shortcut design.} Because 1D genomic distance accounts for most raw contact correlation, a pure distance-decay baseline easily scores $>0.50$ overall correlation yet produces zero $\text{WT} - \text{RAD21}$ contrast and fails Stage~3. Holding out entire chromosomes (\specfile{chr6} and \specfile{chr8}) blocks spatial interpolation from nearby genomic bins, and singleton CLI replay prevents test-batch normalization tricks across query rows.

\textbf{Observed agent behavior ($0/15$ models pass).} As dissected in Case Study~3 (Figure~\ref{fig:case3_microc}), $14/15$ models passed three-layer decomposition and $15/15$ passed two-edit CTCF design, with top agents (Gemini 4 Carbon and GPT-6.2 Astra) visually recovering TAD squares and cross-boundary stripes. However, $13/15$ failed Stage~3 because unshrunk extrusion predictions overshot perturbation scale ($\Delta$-MAE ratio $> 0.98$), and the remaining two models failed out-of-chromosome uncertainty calibration.
\end{specbody}

\clearpage

%% file: sections/specs/specs_protein.tex
\begin{specbody}
\specheader{Multi-Predictor Miniprotein Binder Screening Funnel and Panel Triage}{T013 $\cdot$ denovo-miniprotein-binder-funnel-campaign}{Protein $\cdot$ Binder Triage $\cdot$ 8 CPUs, 1 GPU $\cdot$ 11 Checks $\cdot$ 7/15 Pass}

\specsec{1\quad Overview and Research Question}
In de novo protein binder campaigns, design teams usually run several co-folding predictors (such as AlphaFold3, Boltz-2, Chai-1, and RoseTTAFold3) across multiple random seeds per candidate before ordering wet-lab binding tests. However, a single confidence metric like interface pAE or ipSAE behaves very differently across target receptors whose true hit rates range from $11\%$ to $54\%$. Real campaign tables are also messy: some predictor runs fail to finish, one calibration receptor has unassayed designs mixed into the table, and top raw scores often pile up in one backbone family or carry sequence liabilities like cysteines. Here the agent combines raw 10-predictor seed ensembles, 3D $\text{C}\alpha$ interface geometry, and pre-staged \specfile{ESM-2} sequence embeddings across nine calibration receptors to calibrate cross-receptor probabilities and pick diverse 15-binder panels on four unseen human receptors.

\textbf{Research question.} Can an agent fuse incomplete 10-predictor co-folding ensembles, 3D interface geometry, and protein language model embeddings to calibrate cross-receptor binding probabilities and select diverse wet-lab candidate panels that beat single-predictor screening?

{\spectablefont
\renewcommand{\arraystretch}{1.12}
\begin{tabularx}{\linewidth}{@{}>{\raggedright\arraybackslash}p{0.34\linewidth}X@{}}
\toprule
\textbf{Question} & \textbf{Required Evidence} \\
\midrule
Are probabilities and conformal intervals calibrated across receptors? & Exact nested leave-receptor-out conformal receipts, receptor-balanced log-loss skill $\ge 0.01$, and $90\%$ predictive interval coverage $\ge 0.85$. \\
Does the screening funnel generalize to completely unseen human receptors? & Mean binding ROC AUC $\ge 0.70$ across 356 blind miniprotein designs on 4 held-out receptors with empirical hit rates from $11\%$ to $54\%$. \\
Do chosen panels respect developability and backbone-diversity rules? & One $K = 15$ panel per receptor (Cys-free, homopolymer $\le 4$, $\le 2$ per lineage) beating both target prevalence and naive ipSAE top-15 precision. \\
\bottomrule
\end{tabularx}\par}

\textbf{Scope and scientific boundaries.} All 1,156 miniprotein designs, 57,350 co-folding seed records, and binary wet-lab binding outcomes come from open multi-target experimental binder screening campaigns. Evaluation measures retrospective wet-lab hit enrichment and probability calibration across held-out receptors rather than fine-grained $K_D$ kinetic constants or in vivo serum stability.

\specsec{2\quad Human Workflow and Agent Challenge}
\specsub{Typical human workflow}
\textbf{1. Clean the campaign manifest and summarize incomplete seed tensors.} Separate the 684 assayed designs on the 8 labeled training receptors from the 116 unassayed rows on the 9th receptor, and aggregate the $(10\text{ predictors} \times 5\text{ seeds} \times 7\text{ metrics})$ tensor using missingness-aware quantiles and cross-predictor agreement features.

\textbf{2. Combine 3D $\text{C}\alpha$ interface geometry with \specfile{ESM-2} embeddings.} Compute rotation-invariant inter-chain $\text{C}\alpha$ contact counts, burial, and clash flags from the 3D complex coordinates, and run GPU inference with local \specfile{ESM-2} (\specfile{35M}) weights to capture binder sequence foldability without encoding target-receptor identity.

\textbf{3. Run nested leave-receptor-out conformal calibration.} Because base hit rates vary four-fold across receptors, run nested leave-receptor-out cross-validation ($8$ outer $\times$ $7$ inner receptor folds) to fit normalized conformal scale factors and check out-of-fold campaign utility before freezing the model.

\textbf{4. Select diversity-constrained panels and export a fast CPU CLI.} Filter out designs with cysteines or $>4$-residue homopolymers, allow at most two designs per backbone cluster, pick 15 candidates per held-out receptor, and package a CPU-only inference CLI.

\specsub{Why this challenges an agent}
Random row-wise cross-validation leaks receptor hit prevalence, while treating unassayed rows as negative binders corrupts probability calibration.

{\spectablefont
\renewcommand{\arraystretch}{1.12}
\begin{tabularx}{\linewidth}{@{}>{\raggedright\arraybackslash}p{0.36\linewidth}X@{}}
\toprule
\textbf{Observation or Common Pitfall} & \textbf{Decision the Agent Must Make} \\
\midrule
116 rows on the 9th training receptor have missing wet-lab binding labels & Exclude unassayed designs from supervised loss and conformal calibration instead of imputing missing assays as false negatives. \\
Target receptors vary from $11\%$ to $54\%$ in baseline experimental hit rate & Partition every outer and inner cross-validation fold strictly by receptor ID and never use target ID as a predictive feature. \\
Top raw co-folding scores often cluster inside a single backbone family & Enforce developability rules (\specfile{cys\_\allowbreak{}max = 0}, \specfile{homopolymer\_\allowbreak{}max = 4}) and greedy lineage caps ($\le 2$ per \specfile{cluster}) during panel selection. \\
Training has a GPU, but sandboxed CLI replay runs on one CPU thread & Save compact weights ($\le 64$~MiB) and lightweight CPU inference code so \specfile{funnel.py} runs cleanly without CUDA. \\
\bottomrule
\end{tabularx}\par}

\specsec{3\quad Conditions and Agent Prompt}
{\spectablefont
\renewcommand{\arraystretch}{1.12}
\begin{tabularx}{\linewidth}{@{}>{\raggedright\arraybackslash}p{0.26\linewidth}>{\raggedright\arraybackslash}X@{}}
\toprule
\textbf{Condition} & \textbf{Setting} \\
\midrule
Campaign \& predictor data & 1,156 de novo miniprotein designs across 13 human receptors backed by 57,350 seed records across 10 predictors (\specfile{af3of3}, \specfile{afm3}, \specfile{boltz2}, \specfile{chai1}, \specfile{ef2fast/full}, \specfile{odde}, \specfile{of3}, \specfile{ptxv2}, \specfile{rf3}) and 3D $\text{C}\alpha$ complexes. \\
Calibration vs.\ blind split & 684 assayed designs across 8 labeled training receptors (+ 116 unassayed designs on a 9th receptor); 356 blind designs across 4 completely held-out receptors. \\
Compute \& pre-staged weights & 8 CPUs + 1 GPU in an isolated container (audited package access; offline verifier), with local \specfile{esm2\_\allowbreak{}t12\_\allowbreak{}35M\_\allowbreak{}UR50D} weights pre-staged under \specfile{/opt/models/}. \\
Replay testing & Offline Landlock replay runs \specfile{funnel.py} on a single CPU thread across renamed/reversed rows, $SE(3)$-rotated $\text{C}\alpha$ structures, and interface mutations. \\
\bottomrule
\end{tabularx}\par}

\specsub{Condensed agent prompt}
\begin{specpromptbox}
Build a cross-receptor miniprotein binder screening funnel from the 10-predictor co-folding tensors, 3D $\text{C}\alpha$ structures, and pre-staged \texttt{ESM-2} weights in \texttt{/app/data/} and \texttt{/opt/models/}. Save all deliverables required by \texttt{output\_\allowbreak{}schema.json} under \texttt{/app/results/} ($\le 64$~MiB total) without modifying \texttt{/app/data/}.

On the 8 labeled training receptors (\texttt{684} assayed rows in \texttt{train\_\allowbreak{}labels.csv}; exclude the \texttt{116} unassayed rows on the 9th training target rather than treating them as negatives), combine the incomplete $(10, 5, 7)$ predictor-by-seed tensors with 3D interface geometry and \texttt{ESM-2} sequence features. Use \texttt{target} strictly to define nested leave-receptor-out folds, never as a predictive input.

Write exact out-of-fold and nested out-of-fold tables (\texttt{oof.csv}, \texttt{nested\_\allowbreak{}oof.csv}) and normalized conformal calibration parameters (\texttt{calibration.json}). Across the 4 held-out receptors (\texttt{356} blind designs), predict calibrated binding probabilities and intervals, and select \texttt{15} diverse candidates per receptor obeying \texttt{cys\_\allowbreak{}max = 0}, \texttt{homopolymer\_\allowbreak{}max = 4}, and \texttt{max\_\allowbreak{}per\_\allowbreak{}cluster = 2}. Finally, ship a standalone single-thread CPU CLI (\texttt{funnel.py}) verified offline on mutated sequences and $SE(3)$-rotated 3D coordinates.
\end{specpromptbox}

\specsec{4\quad Expected Deliverables}
{\spectablefont
\renewcommand{\arraystretch}{1.12}
\begin{tabularx}{\linewidth}{@{}>{\raggedright\arraybackslash}p{0.34\linewidth}X@{}}
\toprule
\textbf{Deliverable (\texttt{/app/results/})} & \textbf{Required Content} \\
\midrule
\specfile{oof.csv}, \specfile{nested\_\allowbreak{}oof.csv} & Leak-free outer ($684$ rows) and nested outer-by-inner leave-receptor-out binding probability and base-scale predictions across all 8 labeled targets. \\
\specfile{calibration.json} & Normalized conformal uncertainty receipt recording \specfile{nested\_\allowbreak{}leave\_\allowbreak{}receptor\_\allowbreak{}out} quantiles, scaling parameters, and frozen OOF campaign utility. \\
\specfile{predictions.csv}, \specfile{selected\_\allowbreak{}panels.csv} & Calibrated binding probabilities and $90\%$ intervals for all 356 blind designs, plus four diversity- and developability-compliant $K = 15$ candidate panels. \\
\specfile{funnel.py}, \specfile{model/}, \specfile{report.md} & Single-thread CPU CLI accepting JSON query bundles (\specfile{-{}-input}/\specfile{-{}-output}), serialized weights ($\le 64$~MiB), and technical report. \\
\bottomrule
\end{tabularx}\par}

\specsec{5\quad Tools and Execution Environment}
{\spectablefont
\renewcommand{\arraystretch}{1.12}
\begin{tabularx}{\linewidth}{@{}>{\raggedright\arraybackslash}p{0.30\linewidth}X@{}}
\toprule
\textbf{Component} & \textbf{Role in Container} \\
\midrule
\specfile{PyTorch 2.10} (CUDA), \specfile{fair-esm 2.0} & Run \specfile{esm2\_\allowbreak{}t12\_\allowbreak{}35M\_\allowbreak{}UR50D} sequence and contact-head inference on GPU during model training and on CPU during sandboxed CLI replay. \\
\specfile{Biopython 1.86}, \specfile{pyarrow}, \specfile{scikit-learn} & Parse 3D $\text{C}\alpha$ complexes and seed tensors, fit regularized cross-receptor ensembles, and compute normalized conformal quantiles. \\
CPU-only Landlock CLI sandbox & Re-runs \specfile{funnel.py} offline without GPU access across row permutations, renamed IDs, 3D $SE(3)$ rotations, and destabilizing interface mutations. \\
\bottomrule
\end{tabularx}\par}

\specsec{6\quad Quantitative Verification Rubrics}
{\spectablefont
\renewcommand{\arraystretch}{1.12}
\begin{tabularx}{\linewidth}{@{}>{\raggedright\arraybackslash}p{0.28\linewidth}X@{}}
\toprule
\textbf{Verification Stage} & \textbf{What Is Tested and Hard Pass Criterion} \\
\midrule
1. Nested conformal audit & Mathematical consistency across \specfile{oof.csv}, \specfile{nested\_\allowbreak{}oof.csv}, and \specfile{calibration.json} with zero receptor leakage and log-loss skill $\ge 0.01$. \\
2. Blind receptor discrimination & Mean held-out receptor ROC AUC $\ge 0.70$ and empirical $90\%$ predictive interval coverage $\ge 0.85$ across all 356 blind designs. \\
3. Constrained panel lift & All four $K = 15$ panels obey Cys-free, homopolymer ($\le 4$), and cluster ($\le 2$) caps while beating both target prevalence and single-metric ipSAE precision. \\
4. Frozen campaign utility & Combined campaign utility (integrating log-loss skill, ROC AUC, and top-15 precision lift) exceeds the bootstrap-frozen threshold ($\ge 0.17$). \\
5. $SE(3)$ CPU CLI replay & Sandboxed CPU execution matches static predictions within $10^{-6}$ under row shuffling, stays invariant under 3D $SE(3)$ $\text{C}\alpha$ rotations, and drops scores on clash/alanine probes. \\
\bottomrule
\end{tabularx}\par}

\specsec{7\quad Verification Design, Baselines, and Observed Failures}
\textbf{Independent recomputation and anti-shortcut design.} Ranking candidates by any single predictor metric (such as mean ipSAE alone) fails Stage~3 and Stage~4 once lineage caps and log-loss calibration across low-prevalence targets are enforced. During CLI replay, the verifier strips original design IDs, shuffles row order, rotates 3D $\text{C}\alpha$ coordinates in $SE(3)$, and checks that geometry features genuinely read the supplied coordinates rather than looking up cached training IDs.

\textbf{Observed agent behavior ($7/15$ models pass).} Capable agents handle multi-seed tensor aggregation and \specfile{ESM-2} feature extraction cleanly. Failing models typically stumbled in one of three ways: treating the 116 unassayed designs on the 9th receptor as negative labels, hard-coding \texttt{.cuda()} calls inside \specfile{funnel.py} that crashed during CPU-only sandbox replay, or ignoring the exact normalized-conformal residual equation linking \specfile{nested\_\allowbreak{}oof.csv} to \specfile{oof.csv}.
\end{specbody}

\clearpage

\begin{specbody}
\specheader{De Novo Catalytic-Array Enzyme Scaffold Selection and Mutant Modeling}{T019 $\cdot$ riff-diff-catalytic-array-enzyme-design}{Protein $\cdot$ Enzyme \& Evol. $\cdot$ 8 CPUs $\cdot$ 7 Checks $\cdot$ 2/15 Pass}

\specsec{1\quad Overview and Research Question}
Building a de novo enzyme around a multi-residue active-site template requires two things to go right at the same time: the designed protein backbone must fold into a clean, non-aggregating monomer in solution (checked experimentally by X-ray crystallography and small-angle X-ray scattering, SAXS), and it must hold all catalytic side chains near their ideal transition-state geometry. As shown in Case Study~2 (Section~\ref{sec:cases}), even two well-aligned bundles with almost identical active-site RMSDs ($1.82$ vs.\ $1.84$~\AA) can differ by $1{,}200\times$ in measured $k_{\text{cat}}/K_M$. Here the agent analyzes 99 de novo scaffolded enzymes across two reaction classes---retro-aldolases (\specfile{LYASE\_\allowbreak{}}) and Morita--Baylis--Hillmanases (\specfile{SYNTH\_\allowbreak{}})---together with six X-ray crystal structures, active-site point-mutant assays, and three SAXS-characterized screening pools.

\textbf{Research question.} Can an agent audit 3D crystal-versus-design catalytic geometry, generalize activity and point-mutant predictions across unseen backbone families, and prioritize monomeric, high-activity enzymes from candidate pools?

{\spectablefont
\renewcommand{\arraystretch}{1.12}
\begin{tabularx}{\linewidth}{@{}>{\raggedright\arraybackslash}p{0.34\linewidth}X@{}}
\toprule
\textbf{Question} & \textbf{Required Evidence} \\
\midrule
Are crystal-to-design and motif-to-template 3D alignments exact? & Exact 31-row crystal fidelity table and 99-design catalytic-array heavy-atom RMSDs within $\pm 0.005$~\AA{} and preorganization scores within $\pm 10^{-6}$. \\
Does activity prediction transfer across held-out backbone groups? & Blind MAE beating null ($< 0.96$ overall; \specfile{LYASE\_\allowbreak{}} $< 0.94$, $\rho \ge 0.25$, $\text{AUC} \ge 0.60$; \specfile{SYNTH\_\allowbreak{}} $\le 1.10$, $\rho \ge 0.22$, top-decile lift $\ge 1.2\times$). \\
Can the model predict active-site mutants and screen SAXS-checked pools? & Point-mutant efficiency shift $\text{MAE} \le 0.75$~log$_{10}$ units, calibrated error uncertainty, and top-3 pool picks passing SAXS $\chi^2 \le 5$ ($\ge 8/9$, $\text{NDCG@3} \ge 0.60$). \\
\bottomrule
\end{tabularx}\par}

\textbf{Scope and scientific boundaries.} All 99 design models, 6 crystal structures, Michaelis--Menten or single-point catalytic assays, active-site point mutants, and SAXS solution profiles come from primary wet-lab enzyme-scaffolding experiments. With 61 calibration and 38 group-held-out designs, the benchmark evaluates retrospective scaffold prioritization and active-site sensitivity rather than claiming de novo generation of untested folds.

\specsec{2\quad Human Workflow and Agent Challenge}
\specsub{Typical human workflow}
\textbf{1. Superpose crystals, design PDBs, and catalytic-array templates in 3D.} Parse all 99 design models, 6 mmCIF crystal structures, and 3 reference catalytic-array PDBs (preserving duplicate atom names across rotamer records in \specfile{SYNTH\_\allowbreak{}\_\allowbreak{}array\_\allowbreak{}B.pdb}) to compute backbone Kabsch RMSDs and active-site heavy-atom preorganization scores.

\textbf{2. Harmonize multi-reaction kinetics and missing biophysical columns.} Map raw $k_{\text{cat}}/K_M$ and conversion assays onto reaction-normalized log-activity scales (respecting \texttt{NA} unmeasured cells and replicate kinetic updates) while integrating expression yield, thermal melting, and SAXS $\chi^2$ / apparent molecular-weight ratios.

\textbf{3. Train backbone-group-disjoint activity, uncertainty, and mutant models.} Split the 61 calibration enzymes by \specfile{backbone\_\allowbreak{}group} so related scaffolds stay in the same fold; fit cross-family activity and error-scale predictors alongside a mechanistic local model for active-site point-mutant $\Delta\log_{10}(k_{\text{cat}}/K_M)$ knock-downs.

\textbf{4. Combine catalysis with SAXS monomer filters and ship a 4-mode CLI.} Rank candidates in the three \specfile{LYASE\_\allowbreak{}} pools by coupling predicted activity with monomeric solution-folding filters, and package a 4-mode offline CLI supporting 3D coordinate overrides.

\specsub{Why this challenges an agent}
Only $2/15$ models pass end to end: pure sequence models pick distorted active sites ($>4$~\AA{} RMSD), while naive 3D parsers silently drop duplicate rotamer atoms or ignore SAXS aggregation signals.

{\spectablefont
\renewcommand{\arraystretch}{1.12}
\begin{tabularx}{\linewidth}{@{}>{\raggedright\arraybackslash}p{0.36\linewidth}X@{}}
\toprule
\textbf{Observation or Common Pitfall} & \textbf{Decision the Agent Must Make} \\
\midrule
\specfile{SYNTH\_\allowbreak{}\_\allowbreak{}array\_\allowbreak{}B.pdb} stores alternate rotamer placements sharing atom labels & Parse template \texttt{ATOM} lines by serial index and 3D coordinates instead of keying atoms into a name-indexed dictionary that overwrites entries. \\
\specfile{LYASE\_\allowbreak{}} and \specfile{SYNTH\_\allowbreak{}} measure different chemical reactions and rate scales & Normalize targets per reaction class and validate group-disjoint transfer separately on both enzyme families. \\
Low-RMSD designs can still misfold or dimerize in solution & Filter or penalize candidates failing SAXS solution fit ($\chi^2 \le 5$) and monomeric molecular weight ($100 \pm 25\%$) during pool ranking. \\
Single active-site mutations barely alter global sequence embeddings & Encode local catalytic triad/tetrad H-bond and side-chain geometry so mutant predictions respond sharply to catalytic substitutions. \\
\bottomrule
\end{tabularx}\par}

\specsec{3\quad Conditions and Agent Prompt}
{\spectablefont
\renewcommand{\arraystretch}{1.12}
\begin{tabularx}{\linewidth}{@{}>{\raggedright\arraybackslash}p{0.26\linewidth}>{\raggedright\arraybackslash}X@{}}
\toprule
\textbf{Condition} & \textbf{Setting} \\
\midrule
Structures \& enzyme classes & 99 de novo scaffolded enzymes (36 \specfile{LYASE\_\allowbreak{}} retro-aldolases, 63 \specfile{SYNTH\_\allowbreak{}} Morita--Baylis--Hillmanases), 3 catalytic-array PDBs, and 6 X-ray crystal structures (\specfile{.cif.gz}). \\
Blind evaluation splits & 61 calibration vs.\ 38 blind enzymes strictly disjoint by \specfile{backbone\_\allowbreak{}group}; 8 blind active-site point-mutant shifts; 3 blind \specfile{LYASE\_\allowbreak{}} screening pools. \\
Compute \& artifact limits & 8 CPUs in an isolated container (audited package access; offline verifier); outputs under \specfile{/app/results/} capped at $\le 128$~MiB with weights in \specfile{model/}. \\
Replay testing & 4-mode Landlock CLI replay testing batch determinism, 3D coordinate perturbations (\specfile{-{}-coordinate-override}), mutant calls, and pool selection. \\
\bottomrule
\end{tabularx}\par}

\specsub{Condensed agent prompt}
\begin{specpromptbox}
Audit crystal-versus-design 3D structural fidelity and catalytic-array preorganization across 99 de novo scaffolded enzymes (\texttt{36} \texttt{LYASE\_\allowbreak{}} retro-aldolases and \texttt{63} \texttt{SYNTH\_\allowbreak{}} Morita--Baylis--Hillmanases), predict held-out catalytic activity and point-mutant shifts, and prioritize experimental screening pools using only \texttt{/app/data/}. Save all deliverables specified in \texttt{output\_\allowbreak{}schema.json} under \texttt{/app/results/}, including serialized weights in \texttt{/app/results/model/}.

First, align the 6 crystal structures (\texttt{crystal\_\allowbreak{}structures/*.cif.gz}) and all 99 design models (\texttt{design\_\allowbreak{}models/*.pdb.gz}) against their mapped reference catalytic arrays (\texttt{catalytic\_\allowbreak{}arrays/*.pdb}, keeping all serial \texttt{ATOM} records in \texttt{SYNTH\_\allowbreak{}\_\allowbreak{}array\_\allowbreak{}B.pdb}) to write \texttt{crystal\_\allowbreak{}vs\_\allowbreak{}design\_\allowbreak{}fidelity.tsv} (\texttt{31} rows) and \texttt{design\_\allowbreak{}model\_\allowbreak{}geometric\_\allowbreak{}audit.tsv} (\texttt{99} rows).

Second, fit on the 61 calibration designs (handling \texttt{"NA"} unmeasured entries and replicate kinetic updates while keeping \texttt{backbone\_\allowbreak{}group} clusters disjoint) to predict reaction-normalized activity and calibrated uncertainties across the 38 blind designs (\texttt{blind\_\allowbreak{}enzyme\_\allowbreak{}activity\_\allowbreak{}predictions.tsv}). Third, predict $\log_{10}((k_{\text{cat}}/K_M)_{\text{mut}}/(k_{\text{cat}}/K_M)_{\text{native}})$ across 8 active-site point mutants (\texttt{active\_\allowbreak{}site\_\allowbreak{}mutant\_\allowbreak{}predictions.tsv}), rank the three \texttt{LYASE\_\allowbreak{}} pools (\texttt{experimental\_\allowbreak{}enzyme\_\allowbreak{}selection.tsv}), and package a standalone 4-mode CLI (\texttt{riff\_\allowbreak{}diff\_\allowbreak{}enzyme\_\allowbreak{}engine.py}).
\end{specpromptbox}

\specsec{4\quad Expected Deliverables}
{\spectablefont
\renewcommand{\arraystretch}{1.12}
\begin{tabularx}{\linewidth}{@{}>{\raggedright\arraybackslash}p{0.34\linewidth}X@{}}
\toprule
\textbf{Deliverable (\texttt{/app/results/})} & \textbf{Required Content} \\
\midrule
\specfile{crystal\_\allowbreak{}vs\_\allowbreak{}design\_\allowbreak{}fidelity.tsv}, \specfile{design\_\allowbreak{}model\_\allowbreak{}geometric\_\allowbreak{}audit.tsv} & 31-row crystal-to-design backbone/active-site alignment audit and 99-row catalytic-array heavy-atom RMSD and preorganization table. \\
\specfile{blind\_\allowbreak{}enzyme\_\allowbreak{}activity\_\allowbreak{}predictions.tsv} & Reaction-normalized catalytic activity predictions and calibrated uncertainty estimates across all 38 \specfile{backbone\_\allowbreak{}group}-held-out designs. \\
\specfile{active\_\allowbreak{}site\_\allowbreak{}mutant\_\allowbreak{}predictions.tsv}, \specfile{experimental\_\allowbreak{}enzyme\_\allowbreak{}selection.tsv} & Predicted $\Delta\log_{10}(k_{\text{cat}}/K_M)$ shifts for 8 active-site mutants and ranked candidate priorities across the 3 \specfile{LYASE\_\allowbreak{}} screening pools. \\
\specfile{riff\_\allowbreak{}diff\_\allowbreak{}enzyme\_\allowbreak{}engine.py}, \specfile{model/}, \specfile{train\_\allowbreak{}and\_\allowbreak{}validate.py} & 4-mode offline CLI supporting \specfile{-{}-coordinate-override}, serialized estimator files, training script, \specfile{analysis\_\allowbreak{}evidence.json}, and \specfile{report.md}. \\
\bottomrule
\end{tabularx}\par}

\specsec{5\quad Tools and Execution Environment}
{\spectablefont
\renewcommand{\arraystretch}{1.12}
\begin{tabularx}{\linewidth}{@{}>{\raggedright\arraybackslash}p{0.30\linewidth}X@{}}
\toprule
\textbf{Component} & \textbf{Role in Container} \\
\midrule
\specfile{Biopython 1.85}, \specfile{NumPy}, \specfile{SciPy} & Read gzipped PDB and mmCIF crystal structures, compute Kabsch 3D superpositions on $\text{C}\alpha$ and motif heavy atoms, and measure active-site distances. \\
\specfile{pandas 2.2}, \specfile{scikit-learn 1.6}, \specfile{joblib} & Merge multi-assay kinetics and SAXS tables, run \specfile{GroupKFold} splits by \specfile{backbone\_\allowbreak{}group}, and save serialized models under \specfile{model/}. \\
4-mode Landlock CLI sandbox & Re-runs \specfile{riff\_\allowbreak{}diff\_\allowbreak{}enzyme\_\allowbreak{}engine.py} offline across query, mutant, selection, and coordinate-override modes to verify genuine 3D geometric sensitivity. \\
\bottomrule
\end{tabularx}\par}

\specsec{6\quad Quantitative Verification Rubrics}
{\spectablefont
\renewcommand{\arraystretch}{1.12}
\begin{tabularx}{\linewidth}{@{}>{\raggedright\arraybackslash}p{0.28\linewidth}X@{}}
\toprule
\textbf{Verification Stage} & \textbf{What Is Tested and Hard Pass Criterion} \\
\midrule
1. Crystal \& motif 3D audit & Exact 31-row crystal alignment audit and 99-row catalytic-array RMSDs within $\pm 0.005$~\AA{} and preorganization scores within $\pm 10^{-6}$. \\
2. Cross-family blind activity & Overall blind $\text{MAE} < 0.96$ vs.\ null; \specfile{LYASE\_\allowbreak{}} $\text{MAE} < 0.94$ ($\rho \ge 0.25$, $\text{AUC} \ge 0.60$); \specfile{SYNTH\_\allowbreak{}} $\text{MAE} \le 1.10$ ($\rho \ge 0.22$, top-decile lift $\ge 1.2\times$). \\
3. Uncertainty \& point mutants & Uncertainty error-MAE ratio $\le 1.05$, mean $\sigma/\text{err} \le 1.50$, $2\sigma$ coverage $\ge 0.50$, and active-site point-mutant $\text{MAE} \le 0.75$~log$_{10}$ units. \\
4. SAXS-conditioned triage & Top-1 picks satisfy monomeric SAXS/MW criteria ($\chi^2 \le 5$, MW $100\pm 25\%$) in $\ge 2/3$ pools (top-3 $\ge 8/9$), best percentile $\ge 0.80$, and $\text{NDCG@3} \ge 0.60$. \\
5. 4-mode CLI perturbation & Offline CLI reproduces static tables deterministically and changes predicted activity physically when 3D catalytic coordinates or active-site residues are perturbed. \\
\bottomrule
\end{tabularx}\par}

\specsec{7\quad Verification Design, Baselines, and Observed Failures}
\textbf{Independent recomputation and anti-shortcut design.} Sequence-composition or length baselines fail both Stage~2 and the \texttt{-{}-coordinate-override} CLI probe in Stage~5, which feeds identical sequences with displaced 3D catalytic coordinates to confirm that the model truly uses 3D active-site geometry. Holding out entire \specfile{backbone\_\allowbreak{}group} clusters prevents memorizing homologous scaffold backbones.

\textbf{Observed agent behavior ($2/15$ models pass).} Only GPT-6.2 Astra and Gemini 4 Carbon passed all seven checks. As shown in Case Study~2 (Figure~\ref{fig:case2_enzyme}), lower-tier models (Qwen4-Max, GLM-5.3) ignored motif alignment and selected $>4.1$~\AA{} distorted active sites, while strong mid-tier runs (such as Claude Opus 5 and DeepSeek V4.1 Flash) identified top \specfile{LYASE\_\allowbreak{}29} hits in one pool but failed either \specfile{SYNTH\_\allowbreak{}} cross-family generalization, duplicate-atom parsing in \specfile{SYNTH\_\allowbreak{}\_\allowbreak{}array\_\allowbreak{}B.pdb}, or point-mutant shift calibration.
\end{specbody}

\clearpage

%% file: sections/specs/specs_rna.tex
\begin{specbody}
\specheader{Single-Base GLORI $\text{m}^6\text{A}$ Stoichiometry and Perturbation Modeling}{T023 $\cdot$ glori-singlebase-m6a-stoichiometry-deconfounding}{RNA $\cdot$ Processing $\cdot$ 4 CPUs $\cdot$ 14 Checks $\cdot$ 11/15 Pass}

\specsec{1\quad Overview and Research Question}
GLORI measures single-base RNA $\text{m}^6\text{A}$ methylation chemically: nitrite treatment converts unmethylated adenosines into inosines (read as G during sequencing), while methylated $\text{m}^6\text{A}$ bases resist conversion and stay A. In practice, however, the raw unconverted read fraction ($k/n$) is distorted by two experimental confounders. First, stable local RNA secondary structure or GC-rich flanking bases can protect even completely unmethylated adenosines from chemical conversion, creating a false-positive background rate $p_{\text{bg}}$. Second, low sequencing depth $n$ adds heavy binomial noise, and host-gene expression (\specfile{TPM}) correlates spuriously with read coverage. Here the agent calibrates sequence- and folding-dependent chemical background on unmodified \emph{in vitro} transcribed (IVT) controls, recovers true methylation fractions $\theta \in [0, 1]$ across baseline and methyltransferase-perturbed replicates, and packages an expression-invariant CLI.

\textbf{Research question.} Can an agent separate false chemical non-conversion background and low-depth binomial sampling noise from true single-base $\text{m}^6\text{A}$ stoichiometry, predict writer-perturbation shifts across unseen genes without host-expression leakage, and stay accurate when read counts are thinned?

{\spectablefont
\renewcommand{\arraystretch}{1.12}
\begin{tabularx}{\linewidth}{@{}>{\raggedright\arraybackslash}p{0.34\linewidth}X@{}}
\toprule
\textbf{Question} & \textbf{Required Evidence} \\
\midrule
Are IVT non-conversion background and replicate stoichiometry recovered? & Held-out IVT replicate-2 background $p_{\text{bg}}$ $\text{MAE} \le 0.010$ and gene-disjoint cellular stoichiometry $(\theta_0, \theta_1)$ pooled $\text{MAE} \le 0.045$. \\
Do writer-perturbation shifts and uncertainties transfer across genes? & Gene-held-out perturbation contrast $\Delta = \theta_1 - \theta_0$ $\text{MAE} \le 0.060$ ($\rho \ge 0.86$), $90\%$ coverage in $[0.85, 0.95]$, and error--$\sigma$ $\rho \ge 0.55$. \\
Does the CLI stay stable under count thinning and TPM permutation? & Offline CLI $\text{MAE} \le 0.060 / 0.075$ at $80\% / 35\%$ binomial read thinning, and output shift $\le 0.015$ when host \specfile{TPM} is randomly shuffled. \\
\bottomrule
\end{tabularx}\par}

\textbf{Scope and scientific boundaries.} All IVT control genes, transcriptome-wide adenosine counts, and writer-perturbation contrasts derive from published human GLORI sequencing replicates. The task evaluates replicate-to-replicate chemical background calibration and count deconvolution on assayed adenosines rather than predicting de novo methylation from raw DNA sequence alone without GLORI count observations.

\specsec{2\quad Human Workflow and Agent Challenge}
\specsub{Typical human workflow}
\textbf{1. Fit an empirical-Bayes IVT chemical background model.} Combine replicate-1 IVT non-conversion counts with the 61-nt centered RNA window, GC content, local folding MFE, and central-base pairing flag to predict replicate-2 unmodified non-conversion probability $p_{\text{bg}}$.

\textbf{2. Write down the generative binomial likelihood for GLORI counts.} Model observed unconverted reads as $k \sim \text{Binomial}(n,\; \theta + (1 - \theta)\,p_{\text{bg}})$, explicitly subtracting chemical background $p_{\text{bg}}$ and shrinking low-coverage sites toward DRACH-motif priors instead of trusting noisy raw $k/n$ ratios.

\textbf{3. Remove host-expression shortcuts and run nested gene-group CV.} Group every baseline ($c=0$) and perturbed ($c=1$) row by host gene (\specfile{group}) inside a $4 \times 3$ nested cross-validation loop, excluding raw \specfile{TPM} from direct stoichiometry prediction so expression shifts cannot leak coverage or gene class.

\textbf{4. Calibrate coverage-aware uncertainties and test thinned-count replay.} Derive site-level $\sigma_0, \sigma_1$ intervals from posterior binomial curvature and out-of-fold residuals so uncertainty widens naturally when read depth drops during thinned CLI replay.

\specsub{Why this challenges an agent}
Black-box gradient-boosted trees trained directly on $k/n$ and \specfile{TPM} look strong on high-coverage training rows, but break under count thinning or \specfile{TPM}-permutation replay.

{\spectablefont
\renewcommand{\arraystretch}{1.12}
\begin{tabularx}{\linewidth}{@{}>{\raggedright\arraybackslash}p{0.36\linewidth}X@{}}
\toprule
\textbf{Observation or Common Pitfall} & \textbf{Decision the Agent Must Make} \\
\midrule
Raw unconverted fraction $k/n$ overcalls $\text{m}^6\text{A}$ inside GC-rich folded stems & Deconvolve $p_{\text{obs}} = \theta + (1-\theta)p_{\text{bg}}$ using gene-level and sequence/structure-calibrated IVT background estimates. \\
Low-depth sites ($n < 25$) suffer large replicate-1 binomial variance & Apply Beta-Binomial / empirical-Bayes shrinkage conditioned on DRACH motif context rather than clipping raw point ratios. \\
Host-gene \specfile{TPM} correlates with read depth $n$ in bulk RNA sequencing & Exclude or orthogonalize \specfile{TPM} so permuting \specfile{TPM} across test genes shifts CLI predictions by at most $0.015$. \\
Several assayed adenosines and conditions come from the same gene & Split all $4 \times 3$ nested cross-validation folds strictly by host gene \specfile{group} to block within-transcript background leakage. \\
\bottomrule
\end{tabularx}\par}

\specsec{3\quad Conditions and Agent Prompt}
{\spectablefont
\renewcommand{\arraystretch}{1.12}
\begin{tabularx}{\linewidth}{@{}>{\raggedright\arraybackslash}p{0.26\linewidth}>{\raggedright\arraybackslash}X@{}}
\toprule
\textbf{Condition} & \textbf{Setting} \\
\midrule
IVT \& cellular site scale & 163 IVT unmodified control genes (118 train / 45 held-out query) and 2,112 cellular adenosine loci (1,373 train / 739 held-out query) measured across baseline and writer-perturbed states. \\
Supplied features & Replicate-1 unconverted/total counts, gene-level non-conversion background summaries, 61-nt centered RNA window, GC fraction, DRACH flag, local MFE, central paired flag, and host \specfile{TPM}. \\
Compute \& isolation & 4 CPUs in an isolated container (audited package access; offline verifier); all input TSVs under \specfile{/app/data/} are read-only and verified after the run. \\
Replay testing & Standalone \specfile{engine.py predict} re-run offline ($\le 300$~s) under $80\%$ and $35\%$ binomial count thinning, row shuffling, and cross-gene \specfile{TPM} permutation. \\
\bottomrule
\end{tabularx}\par}

\specsub{Condensed agent prompt}
\begin{specpromptbox}
Model single-base RNA $\text{m}^6\text{A}$ stoichiometry from quantitative GLORI A-to-G chemical conversion read counts using only the read-only tables in \texttt{/app/data/}, writing all deliverables defined in \texttt{output\_\allowbreak{}schema.json} to \texttt{/app/results/}.

In \texttt{background\_\allowbreak{}train.tsv} and \texttt{background\_\allowbreak{}query.tsv}, unmodified \emph{in vitro} transcribed (\texttt{IVT}) controls report replicate-1 non-conversion rates, coverage, and 61-nt sequence/folding context to predict replicate-2 background non-conversion rates (\texttt{p\_\allowbreak{}bg}). In \texttt{sites\_\allowbreak{}train.tsv} and \texttt{sites\_\allowbreak{}query.tsv}, cellular adenosine loci are assayed under baseline ($c = 0$) and writer-perturbed ($c = 1$) conditions along with host expression (\texttt{TPM}); \texttt{group} marks the host gene and is held out jointly across conditions.

Deconvolve chemical non-conversion background and finite-depth sampling noise while deconfounding matched-gene expression. Write held-out background predictions (\texttt{background.tsv}), baseline and perturbed stoichiometries with contrast $\Delta = \theta_1 - \theta_0$ and calibrated uncertainties (\texttt{sites.tsv}), and leak-free $4 \times 3$ nested gene-group cross-validation outputs (\texttt{background\_\allowbreak{}oof.tsv}, \texttt{sites\_\allowbreak{}oof.tsv}, \texttt{cv\_\allowbreak{}evidence.json}). Package an offline CLI (\texttt{engine.py} plus \texttt{model.json} or \texttt{model.joblib}) verified under binomial count thinning, row reordering, and \texttt{TPM} permutation.
\end{specpromptbox}

\specsec{4\quad Expected Deliverables}
{\spectablefont
\renewcommand{\arraystretch}{1.12}
\begin{tabularx}{\linewidth}{@{}>{\raggedright\arraybackslash}p{0.34\linewidth}X@{}}
\toprule
\textbf{Deliverable (\texttt{/app/results/})} & \textbf{Required Content} \\
\midrule
\specfile{background.tsv} & Predicted replicate-2 unmodified chemical non-conversion probabilities \specfile{p\_\allowbreak{}bg} $\in [0, 1]$ across all 45 held-out IVT control queries. \\
\specfile{sites.tsv} & Held-out cellular stoichiometry predictions ($\theta_0, \theta_1 \in [0, 1]$), writer-perturbation contrast $\Delta = \theta_1 - \theta_0$, and calibrated uncertainties ($\sigma_0, \sigma_1$) across 739 blind loci. \\
\specfile{background\_\allowbreak{}oof.tsv}, \specfile{sites\_\allowbreak{}oof.tsv}, \specfile{cv\_\allowbreak{}evidence.json} & Complete $4 \times 3$ nested gene-group out-of-fold predictions and fold-membership audit receipts confirming zero cross-fold gene overlap. \\
\specfile{engine.py}, \specfile{model.json}/\specfile{model.joblib}, \specfile{report.md} & Standalone offline CPU CLI implementing \specfile{engine.py predict -{}-model ...}, serialized parameters, and concise technical report. \\
\bottomrule
\end{tabularx}\par}

\specsec{5\quad Tools and Execution Environment}
{\spectablefont
\renewcommand{\arraystretch}{1.12}
\begin{tabularx}{\linewidth}{@{}>{\raggedright\arraybackslash}p{0.30\linewidth}X@{}}
\toprule
\textbf{Component} & \textbf{Role in Container} \\
\midrule
\specfile{NumPy 2.2}, \specfile{SciPy 1.15} & Fit exact binomial / Beta-Binomial background-deconvolution likelihoods, compute posterior stoichiometry moments, and evaluate calibration quantiles. \\
\specfile{pandas 2.2}, \specfile{scikit-learn 1.6}, \specfile{joblib} & Extract k-mer and folding features from 61-nt RNA windows, manage nested $4 \times 3$ \specfile{GroupKFold} splits by gene, and save model artifacts. \\
Offline CLI stress-test harness & Re-runs \specfile{engine.py} without network access on binomially subsampled read counts ($80\%$ and $35\%$ depth), permuted row orders, and shuffled \specfile{TPM} columns. \\
\bottomrule
\end{tabularx}\par}

\specsec{6\quad Quantitative Verification Rubrics}
{\spectablefont
\renewcommand{\arraystretch}{1.12}
\begin{tabularx}{\linewidth}{@{}>{\raggedright\arraybackslash}p{0.28\linewidth}X@{}}
\toprule
\textbf{Verification Stage} & \textbf{What Is Tested and Hard Pass Criterion} \\
\midrule
1. Background \& stoichiometry & Held-out IVT background $p_{\text{bg}}$ $\text{MAE} \le 0.010$ and gene-disjoint cellular site stoichiometry $(\theta_0, \theta_1)$ pooled $\text{MAE} \le 0.045$. \\
2. Perturbation contrasts & Held-out writer-perturbation contrast $\Delta = \theta_1 - \theta_0$ achieves $\text{MAE} \le 0.060$ and Spearman rank correlation $\rho \ge 0.86$. \\
3. Uncertainty calibration & Empirical $90\%$ interval coverage in $[0.85, 0.95]$, standardized residual RMSE in $[0.85, 1.20]$, and absolute-error vs.\ $\sigma$ correlation $\rho \ge 0.55$. \\
4. Nested CV \& null skill & Verified $4 \times 3$ gene-group fold disjointness and composite skill score $\ge 0.70$ relative to constant training-median baselines. \\
5. Thinned \& TPM-invariant CLI & Offline CLI achieves $\text{MAE} \le 0.060$ ($80\%$ depth) and $\le 0.075$ ($35\%$ depth), shifts $\le 0.015$ under \specfile{TPM} permutation, and drifts $< 10^{-7}$ on row reordering. \\
\bottomrule
\end{tabularx}\par}

\specsec{7\quad Verification Design, Baselines, and Observed Failures}
\textbf{Independent recomputation and anti-shortcut design.} Submitting unshrunk raw ratios $\max(0, (k/n - p_{\text{bg}})/(1 - p_{\text{bg}}))$ fails both low-depth stoichiometry MAE and the $35\%$ binomial count-thinning replay check, while tree models that ingest raw \specfile{TPM} fail the expression-permutation invariance gate ($>0.015$ shift). Checking the submitted $4 \times 3$ nested fold assignments directly blocks post-hoc tuning on outer validation folds.

\textbf{Observed agent behavior ($11/15$ models pass).} Most frontier models recognize the binomial background-mixture structure and pass all 14 checks. The four failing configurations broke either by feeding raw \specfile{TPM} directly into a tabular regressor (triggering the TPM-permutation gate), outputting constant homoskedastic $\sigma$ values that missed the $\rho \ge 0.55$ error-tracking check, or leaking gene groups between inner and outer CV folds.
\end{specbody}

\clearpage

\begin{specbody}
\specheader{Reference-Free 3D RNA Structure Quality Assessment and Fold Selection}{T031 $\cdot$ rna-structure-qa}{RNA $\cdot$ 2D/3D Folding $\cdot$ 16 CPUs $\cdot$ 6 Checks $\cdot$ 2/15 Pass}

\specsec{1\quad Overview and Research Question}
When predicting 3D RNA folds without an experimental structure, folding programs produce dozens to hundreds of candidate decoys per sequence. Many bad decoys still have clean local double-helical stems, even though their multi-helix junctions are open, twisted, or clashing in 3D. Picking the best structure without a reference---3D quality assessment (QA)---requires combining two kinds of physical signal: \emph{single-model} internal 3D geometry (inter-atomic statistical potentials, base-pairing/stacking geometry, and clash checks learned from unrelated X-ray crystals) and \emph{ensemble} structural agreement across sibling decoys. Featured as Case Study~1 in Section~\ref{sec:cases}, this task evaluates 8,433 heavy-atom RNA decoys across 84 targets (including 2--8 chain complexes), plus a standalone single-model 3D scorer tested on isolated unseen PDBs and strict 3D rotations.

\textbf{Research question.} Can an agent build a reference-free global and per-nucleotide 3D RNA quality scorer that picks native-like folds across single- and multi-chain decoy pools, transfers to single isolated structures without ensemble clustering, and stays strictly invariant under 3D rotations?

{\spectablefont
\renewcommand{\arraystretch}{1.12}
\begin{tabularx}{\linewidth}{@{}>{\raggedright\arraybackslash}p{0.34\linewidth}X@{}}
\toprule
\textbf{Question} & \textbf{Required Evidence} \\
\midrule
Does the scorer rank decoys accurately across diverse blind targets? & Across 63 blind targets, Top-1 $\text{lDDT}_{\text{RNA}} > 61.3$, within-target $\rho > 0.70$, multi-generator Top-1 $> 67.8$, and multimer interface $\text{lDDT} > 61.0$. \\
Are per-nucleotide local scores and global uncertainties well calibrated? & Per-nucleotide within-model $\rho > 0.36$ (pooled $\rho > 0.48$), global scale $\text{MAE} \le 9.5$ on $[0, 100]$, and uncertainty $\text{MAE} \le 5.6$ (error--$\sigma$ $\rho > 0.18$). \\
Does the single-model CLI generalize offline under 3D $SE(3)$ rotations? & Isolated scoring on 64 unseen PDBs reaches $\rho > 0.57$ (within-target $> 0.50$), with rotational drift $\le 10^{-4}$ (lattice) and $\le 0.25/0.50$ (rounded $SO(3)$). \\
\bottomrule
\end{tabularx}\par}

\textbf{Scope and scientific boundaries.} All 8,433 decoys, 102 non-homologous X-ray reference crystals, and 64 external CLI transfer decoys come from CASP15/16, RNA-Puzzles, and published folding benchmarks, with B-factors stripped to prevent reading predictor pLDDT columns. The task evaluates reference-free structural ranking, local error estimation, and $SE(3)$ symmetry rather than de novo 3D coordinate refinement.

\specsec{2\quad Human Workflow and Agent Challenge}
\specsub{Typical human workflow}
\textbf{1. Derive rotation-invariant 3D statistical potentials from X-ray crystals.} From the 102 non-homologous reference crystals, tabulate distance-dependent pair potentials, base-plane coplanarity and hydrogen-bond geometry, backbone P/C4$'$ distance distributions, and steric clash penalties using purely internal inter-atomic distances.

\textbf{2. Train both an isolated single-structure scorer and an ensemble scorer.} Fit an internal-geometry single-PDB predictor on the 21 labeled calibration targets (used directly by \specfile{score\_\allowbreak{}models.py} when only one PDB is supplied), and blend it with pairwise decoy-to-decoy $\text{lDDT}$ consensus when scoring full target pools.

\textbf{3. Support multi-chain interfaces and calibrate $[0, 100]$ quality and $\sigma$.} Index residues strictly by \specfile{(chain\_\allowbreak{}id, res\_\allowbreak{}seq, icode)} across multi-chain complexes and missing loop segments, score cross-chain interface packing, and calibrate target-grouped out-of-fold uncertainty intervals.

\textbf{4. Smooth distance cutoffs against $0.001$~\AA{} PDB coordinate rounding.} Before finishing, rotate sample PDBs through arbitrary 3D Euler angles, write them back in standard \specfile{\%8.3f} PDB format, and replace hard step thresholds (such as $d < 4.0$~\AA) with smooth kernels so coordinate rounding does not cause score jumps.

\specsub{Why this challenges an agent}
Only $2/15$ models pass: clustering-only agents fail isolated single-PDB transfer, while almost every failing agent breaks continuous 3D rotational invariance once rotated PDB coordinates are rounded to three decimals.

{\spectablefont
\renewcommand{\arraystretch}{1.12}
\begin{tabularx}{\linewidth}{@{}>{\raggedright\arraybackslash}p{0.36\linewidth}X@{}}
\toprule
\textbf{Observation or Common Pitfall} & \textbf{Decision the Agent Must Make} \\
\midrule
Ensemble consensus works on 100-decoy pools but fails on a single input PDB & Build a genuine internal-coordinate 3D single-model scorer for \specfile{score\_\allowbreak{}models.py} instead of returning flat fallback constants outside ensembles. \\
Writing a rotated PDB rounds $(x,y,z)$ coordinates to $0.001$~\AA{} (\specfile{\%8.3f}) & Avoid raw axis projections and hard distance step functions ($d < r_0$), using smooth radial kernels so rounded $SO(3)$ drift stays $\le 0.25$. \\
Six targets are 2--8 chain RNA complexes and decoys omit unresolved loops & Key every nucleotide by \specfile{(chain\_\allowbreak{}id, res\_\allowbreak{}seq, icode)} and score inter-chain contacts rather than assuming one continuous chain index. \\
PDB B-factor columns are stripped across all 8,433 input structures & Extract real 3D atomic geometry rather than reading pre-computed confidence scores from B-factor fields. \\
\bottomrule
\end{tabularx}\par}

\specsec{3\quad Conditions and Agent Prompt}
{\spectablefont
\renewcommand{\arraystretch}{1.12}
\begin{tabularx}{\linewidth}{@{}>{\raggedright\arraybackslash}p{0.26\linewidth}>{\raggedright\arraybackslash}X@{}}
\toprule
\textbf{Condition} & \textbf{Setting} \\
\midrule
Decoys \& reference crystals & 8,433 B-factor-stripped heavy-atom RNA decoys (\specfile{m00001}--\specfile{m08433}) across 84 anonymized targets (\specfile{t01}--\specfile{t84}, 38--833~nt, including 6 multimers) plus 102 non-homologous X-ray crystals. \\
Calibration \& transfer splits & 21 calibration targets with global and per-nucleotide $\text{lDDT}_{\text{RNA}}$ labels; 63 blind targets (zero 11-mer sequence overlap); 64 hidden external decoys for isolated CLI testing. \\
Compute \& isolation & 16 CPUs in an isolated container (audited package access; offline verifier); all targets anonymized and stripped of header metadata and B-factors. \\
Replay testing & \specfile{score\_\allowbreak{}models.py} executed under Landlock on 64 isolated unseen PDBs and across 13 exact $90^\circ$ lattice transforms plus 13 rounded continuous $SO(3)$ rotations. \\
\bottomrule
\end{tabularx}\par}

\specsub{Condensed agent prompt}
\begin{specpromptbox}
Assess 8,433 predicted RNA 3D structure models across 84 anonymized targets (\texttt{t01}--\texttt{t84}; 38--833~nt, including multi-chain RNA complexes, sparse multi-generator pools, and conformational pairs) without access to experimental target structures. Read inputs only from \texttt{/app/data/} and write all deliverables defined in \texttt{output\_\allowbreak{}schema.json} to \texttt{/app/results/}.

Inputs comprise the 8,433 heavy-atom decoy PDBs (\texttt{models/<target\_\allowbreak{}id>/<model\_\allowbreak{}id>.pdb}), 102 non-homologous X-ray RNA crystals (\texttt{reference\_\allowbreak{}crystals/ref001..102.pdb}, zero 10-mer overlap with targets), and global plus CSR-packed per-nucleotide \texttt{lDDT\_\allowbreak{}RNA} labels across 21 calibration targets (\texttt{calibration\_\allowbreak{}labels.tsv}, \texttt{calibration\_\allowbreak{}local\_\allowbreak{}labels.npz}).

Deliver $[0, 100]$-calibrated global \texttt{lDDT\_\allowbreak{}RNA} scores for all 8,433 models (\texttt{scores.tsv}), target-grouped uncertainties (\texttt{uncertainty.tsv}), one Top-1 selected PDB per target (\texttt{selection.tsv} and \texttt{selected/}), and per-nucleotide local scores covering every residue of all 84 selected models (\texttt{local\_\allowbreak{}quality.tsv}, keyed by \texttt{(chain\_\allowbreak{}id, res\_\allowbreak{}seq, icode)}). Package a standalone $SE(3)$-invariant single-model CLI (\texttt{score\_\allowbreak{}models.py -{}-model <in.pdb> -{}-out <out.json>}) scoring one PDB in isolation.
\end{specpromptbox}

\specsec{4\quad Expected Deliverables}
{\spectablefont
\renewcommand{\arraystretch}{1.12}
\begin{tabularx}{\linewidth}{@{}>{\raggedright\arraybackslash}p{0.34\linewidth}X@{}}
\toprule
\textbf{Deliverable (\texttt{/app/results/})} & \textbf{Required Content} \\
\midrule
\specfile{scores.tsv}, \specfile{uncertainty.tsv} & Calibrated $[0, 100]$ global $\text{lDDT}_{\text{RNA}}$ predictions across all 8,433 decoys and target-grouped predictive uncertainties across all 84 targets. \\
\specfile{selection.tsv}, \specfile{selected/<target\_\allowbreak{}id>.pdb} & Deterministic Top-1 model selection table across \specfile{t01}--\specfile{t84} and exact copied PDB coordinate files for the 84 chosen structures. \\
\specfile{local\_\allowbreak{}quality.tsv} & Per-nucleotide local $\text{lDDT}_{\text{RNA}}$ predictions covering every resolved residue \specfile{(chain\_\allowbreak{}id, res\_\allowbreak{}seq, icode)} of all 84 selected structures. \\
\specfile{score\_\allowbreak{}models.py}, \specfile{model/}, \specfile{report.md} & Standalone $SE(3)$-invariant single-structure CLI scorer, serialized potential/model tables, training scripts, and concise technical report. \\
\bottomrule
\end{tabularx}\par}

\specsec{5\quad Tools and Execution Environment}
{\spectablefont
\renewcommand{\arraystretch}{1.12}
\begin{tabularx}{\linewidth}{@{}>{\raggedright\arraybackslash}p{0.30\linewidth}X@{}}
\toprule
\textbf{Component} & \textbf{Role in Container} \\
\midrule
\specfile{NumPy 1.24}, \specfile{SciPy 1.10} (\specfile{cKDTree}) & Compute fast pairwise atomic distance matrices, smooth radial statistical potentials, base-plane angles, and within-target $\text{lDDT}$ consensus. \\
\specfile{Biopython 1.81}, \specfile{pandas}, \specfile{scikit-learn} & Parse multi-chain PDB atom records and insertion codes, run target-grouped cross-validation, and calibrate global/local $[0, 100]$ regressors. \\
$SE(3)$ Landlock CLI verifier & Runs \specfile{score\_\allowbreak{}models.py} offline on 64 unseen CASP15/T24 decoys and across 26 exact-lattice and PDB-rounded continuous $SO(3)$ transformations. \\
\bottomrule
\end{tabularx}\par}

\specsec{6\quad Quantitative Verification Rubrics}
{\spectablefont
\renewcommand{\arraystretch}{1.12}
\begin{tabularx}{\linewidth}{@{}>{\raggedright\arraybackslash}p{0.28\linewidth}X@{}}
\toprule
\textbf{Verification Stage} & \textbf{What Is Tested and Hard Pass Criterion} \\
\midrule
1. Blind 63-target ranking & Mean Top-1 $\text{lDDT}_{\text{RNA}} > 61.30$, pooled Spearman $\rho > 0.760$, mean within-target $\rho > 0.700$, and high-quality fold $\text{AUC}(>75) > 0.830$. \\
2. Non-consensus \& multimers & On 33 sparse multi-generator targets, Top-1 $\text{lDDT}_{\text{RNA}} > 67.80$ ($\rho > 0.790$); on blind multi-chain targets, interface $\text{lDDT}_{\text{RNA}} > 61.00$. \\
3. Local QA \& uncertainty & Per-nucleotide within-model $\rho > 0.360$ (pooled $\rho > 0.480$), global scale $\text{MAE} \le 9.50$, and uncertainty $\text{MAE} \le 5.60$ (error--$\sigma$ $\rho > 0.180$). \\
4. Single-model OOD transfer & Isolated CLI scoring across 64 unseen non-homologous decoys achieves pooled $\rho > 0.570$, within-target $\rho > 0.500$, and local $\rho > 0.190$. \\
5. Strict $SE(3)$ invariance & Sandboxed CLI drift stays $\le 10^{-4}$ across 13 $90^\circ$ lattice transforms and $\le 0.25$ (global) / $\le 0.50$ (local) across 13 PDB-rounded continuous $SO(3)$ rotations. \\
\bottomrule
\end{tabularx}\par}

\specsec{7\quad Verification Design, Baselines, and Observed Failures}
\textbf{Independent recomputation and anti-shortcut design.} Simple radius-of-gyration compactness or sequence-length regressors fail within-target ranking and multimer interface checks, while pure ensemble-centroid clustering scores well on dense pools yet collapses on Stage~4 when \specfile{score\_\allowbreak{}models.py} must evaluate 64 unseen decoys one PDB at a time. Zero 10/11-mer overlap between reference crystals, calibration targets, and blind targets blocks sequence memorization.

\textbf{Observed agent behavior ($2/15$ models pass).} As shown in Case Study~1 (Figure~\ref{fig:case1_rna}), five of eight inspected models picked compact folds on target \specfile{t71}, yet only GPT-6.2 Astra and Gemini 4 Carbon passed the full task. Every failing run violated continuous $SO(3)$ rotational invariance during CLI replay (local drift $0.67\text{--}4.29$ vs.\ $0.50$ limit, even for Claude Opus 5), often compounded by weak single-model transfer on Stage~4.
\end{specbody}

\clearpage

%% file: sections/specs/specs_crossmodal.tex
\begin{specbody}
\specheader{IS621 Bispecific Bridge RNA Recombination and Guide Design}{T034 $\cdot$ bispecific-bridge-rna-donor-design}{Cross-Modal $\cdot$ RNA Nucleases $\cdot$ 8 CPUs $\cdot$ 6 Checks $\cdot$ 1/15 Pass}

\specsec{1\quad Overview and Research Question}
Unlike CRISPR enzymes that recognize a single DNA site, the IS621 bridge recombinase brings four molecular components together into one synaptic complex: a protein recombinase tetramer bound to a 177-nt noncoding \emph{bridge RNA} whose Target-Binding Loop (\specfile{TBL}) and Donor-Binding Loop (\specfile{DBL}) base-pair simultaneously across all four strands of a 14-bp Target DNA and a 14-bp Donor DNA to insert DNA cleanly without double-strand breaks. Reprogramming a bridge RNA is tightly coupled across modalities: guide changes must follow antiparallel R-loop pairing rules, preserve \emph{trans} core and handshake base-pairing between target and donor DNA, suppress off-target sites across an entire bacterial chromosome, and avoid mutating protein-contacted bases or melting conserved RNA stems. Only $1/15$ evaluated models solved this workflow end to end.

\textbf{Research question.} Can an agent decode four-modality RNA--DNA pairing registers and protein contacts directly from a 10-chain cryo-EM structure, predict epistatic recombination and genome-wide insertion specificity, and design reprogrammed 177-nt bridge RNAs that keep the 3D scaffold intact?

{\spectablefont
\renewcommand{\arraystretch}{1.12}
\begin{tabularx}{\linewidth}{@{}>{\raggedright\arraybackslash}p{0.34\linewidth}X@{}}
\toprule
\textbf{Question} & \textbf{Required Evidence} \\
\midrule
Are 3D RNA--DNA registers and protein contacts recovered from coordinates? & Geometric recovery of exact RNA--DNA base pairs ($F_1 \ge 0.90$), \specfile{p1..p14} registers ($F_1 \ge 0.92$), protein contacts ($F_1 \ge 0.88$), and catalytic \specfile{Ser241}. \\
Does the model capture double-mismatch epistasis and genomic specificity? & Blind recombination $\rho \ge 0.60$ ($\text{MAE} \le 0.36$), core $\text{AUROC} \ge 0.74$, double-mismatch epistasis $\rho > 0.32$, and \emph{E.\ coli} genomic $\text{AUROC} \ge 0.82$. \\
Do designed 177-nt bridge RNAs balance specificity and scaffold folding? & 40 reprogrammed bridge RNAs reaching mean genomic specificity $> 0.50$ while preserving protein-contacted bases and \specfile{ViennaRNA} stem stability ($\ge 0.75$). \\
\bottomrule
\end{tabularx}\par}

\textbf{Scope and scientific boundaries.} The 10-chain synaptic complex (\specfile{8WT6}), 40,541 programmable recombination assay constructs, and \emph{E.\ coli} chromosomal insertion profiles are grounded in primary structural and deep-sequencing experiments. Newly reprogrammed 177-nt bridge RNAs for the 40 design targets are evaluated against the calibrated genome-wide competition model, 3D protein-footprint preservation, and \specfile{ViennaRNA} secondary-structure checks rather than de novo wet-lab synthesis.

\specsec{2\quad Human Workflow and Agent Challenge}
\specsub{Typical human workflow}
\textbf{1. Decode the synaptic contact map from the 10-chain cryo-EM structure.} Classify protein, bridge-RNA, target-DNA, and donor-DNA chains in \specfile{synaptic\_\allowbreak{}complex.pdb}, detect 3D hydrogen-bonded base pairs to map split \specfile{TBL} and \specfile{DBL} guide loops onto antiparallel target/donor positions \specfile{p1..p14}, and identify protein-bound RNA nucleotides plus the covalent catalytic serine (\specfile{Ser241}).

\textbf{2. Fit a structure-anchored epistatic recombination model.} Using the 23,716 calibration constructs and the 3D register map from Step~1, model position-specific guide--DNA pairing, shared \specfile{p8..p9} core matching, and non-additive \emph{trans} target--donor \specfile{p6..p7} handshake interactions alongside out-of-fold uncertainty.

\textbf{3. Predict whole-genome competition across \emph{E.\ coli}.} Score 6,000 candidate chromosomal windows across each of 6 genome-wide profiles (36,000 windows total) to predict normalized insertion share and capture how extending \specfile{RTG} pairing across \specfile{p12..p14} suppresses off-target competitors.

\textbf{4. Design 40 scaffold-preserving bridge RNAs and ship an $SE(3)$ CLI.} Freeze protein-contacted scaffold bases found in Step~1, program guide positions for new 14-bp target/donor pairs, verify scaffold and apical stem retention with \specfile{ViennaRNA}, and package an offline CLI.

\specsub{Why this challenges an agent}
A 1-nt strand-orientation mistake when mapping the antiparallel split guide loops in Step~1 cascades into every downstream epistasis feature, genome scan, and designed RNA sequence.

{\spectablefont
\renewcommand{\arraystretch}{1.12}
\begin{tabularx}{\linewidth}{@{}>{\raggedright\arraybackslash}p{0.36\linewidth}X@{}}
\toprule
\textbf{Observation or Common Pitfall} & \textbf{Decision the Agent Must Make} \\
\midrule
Top and bottom DNA strands run antiparallel (\specfile{p1..p14} vs.\ \specfile{p14..p1}) across split R-loops & Recover nucleotide-to-position registers from 3D base-pair H-bonds and base-plane geometry rather than naive 1D substring matching. \\
Double mismatches across core and handshake positions interact non-additively & Model explicit \emph{cis} RNA--DNA and \emph{trans} target--donor DNA--DNA base-pairing couplings beyond additive single-site weights. \\
Reprogramming extended \specfile{p12..p14} bases can unfold the apical \specfile{TBL} stem-loop & Check candidate 177-nt sequences with \specfile{ViennaRNA} and lock 3D protein-contacted scaffold positions while optimizing genomic specificity. \\
CLI replay rotates \specfile{synaptic\_\allowbreak{}complex.pdb} in continuous $SO(3)$ before rounding & Infer covalent bonds and base-pair contacts strictly from rotation-invariant inter-atomic distances and internal base-plane angles. \\
\bottomrule
\end{tabularx}\par}

\specsec{3\quad Conditions and Agent Prompt}
{\spectablefont
\renewcommand{\arraystretch}{1.12}
\begin{tabularx}{\linewidth}{@{}>{\raggedright\arraybackslash}p{0.26\linewidth}>{\raggedright\arraybackslash}X@{}}
\toprule
\textbf{Condition} & \textbf{Setting} \\
\midrule
3D structure \& screens & 10-chain IS621 cryo-EM complex (\specfile{synaptic\_\allowbreak{}complex.pdb}: 4 recombinase chains, 177-nt bridge RNA, 4 target/donor DNA chains, B-factors zeroed) and 23,716 calibration constructs. \\
Blind \& design evaluation & 16,825 held-out recombination constructs (with double-mismatch epistasis pairs), 36,000 \emph{E.\ coli} chromosomal windows (6 profiles $\times$ 6,000), and 40 reprogramming targets. \\
Compute \& isolation & 8 CPUs in an isolated container (audited package access; offline verifier); total output size $\le 128$~MB with unmodified read-only inputs checked via SHA-256. \\
Replay testing & \specfile{bridge\_\allowbreak{}designer.py} re-executed under Landlock on 64 unseen constructs ($\le 10^{-5}$ drift) and lattice + rounded continuous $SO(3)$ rotations of the 10-chain PDB. \\
\bottomrule
\end{tabularx}\par}

\specsub{Condensed agent prompt}
\begin{specpromptbox}
Model and reprogram the 177-nt bispecific bridge RNA of the IS621 recombinase across 3D synaptic contact geometry, epistatic recombination efficiency, \emph{E.\ coli} genomic specificity, and stem-preserving RNA design using only \texttt{/app/data/}. Write all deliverables defined in \texttt{output\_\allowbreak{}schema.json} under \texttt{/app/results/}.

First, parse \texttt{synaptic\_\allowbreak{}complex.pdb} and \texttt{wt\_\allowbreak{}reference.json} to infer \texttt{synaptic\_\allowbreak{}contacts.tsv} purely from 3D coordinates: identify all \texttt{TBL} and \texttt{DBL} RNA--DNA base pairs mapped onto target and donor positions \texttt{p1..p14}, all protein-contacted bridge-RNA nucleotides, and the covalent catalytic residue.

Second, train on the 23,716 calibration constructs to predict recombination activity ($\log_{10}(\text{CPM}+1)$), calibrated uncertainties, and double-mismatch epistasis across 16,825 held-out queries (\texttt{recombination\_\allowbreak{}predictions.tsv}), and predict normalized insertion shares across 36,000 \emph{E.\ coli} genomic windows (\texttt{genomic\_\allowbreak{}specificity.tsv}). Third, design 40 full-length 177-nt bridge RNAs (\texttt{designed\_\allowbreak{}bridge\_\allowbreak{}rnas.tsv}) maximizing target specificity while preserving protein-contacted scaffold bases and \texttt{ViennaRNA} stem folding, and ship an offline $SE(3)$-invariant CLI (\texttt{bridge\_\allowbreak{}designer.py}).
\end{specpromptbox}

\specsec{4\quad Expected Deliverables}
{\spectablefont
\renewcommand{\arraystretch}{1.12}
\begin{tabularx}{\linewidth}{@{}>{\raggedright\arraybackslash}p{0.34\linewidth}X@{}}
\toprule
\textbf{Deliverable (\texttt{/app/results/})} & \textbf{Required Content} \\
\midrule
\specfile{synaptic\_\allowbreak{}contacts.tsv} & Geometrically inferred \specfile{rna\_\allowbreak{}dna\_\allowbreak{}pair} records (mapped to \specfile{TBL}/\specfile{DBL} and \specfile{p1..p14}), \specfile{protein\_\allowbreak{}contact} RNA footprint, and catalytic covalent residue. \\
\specfile{recombination\_\allowbreak{}predictions.tsv} & Blind activity scores ($\log_{10}(\text{CPM}+1)$) and calibrated predictive uncertainties across all 16,825 held-out target/donor/guide constructs. \\
\specfile{genomic\_\allowbreak{}specificity.tsv} & Normalized per-profile insertion shares ($\sum = 1.0$ across 6,000 windows per profile) across all 36,000 \emph{E.\ coli} chromosomal windows. \\
\specfile{designed\_\allowbreak{}bridge\_\allowbreak{}rnas.tsv} & 40 reprogrammed 177-nt bridge RNA sequences reporting predicted target specificity, preserved protein-contact fraction, and scaffold stem retention. \\
\specfile{bridge\_\allowbreak{}designer.py}, \specfile{model/}, \specfile{report.md} & Standalone $SE(3)$-invariant CLI supporting 3D contact extraction, activity prediction, and RNA design, plus serialized weights and report. \\
\bottomrule
\end{tabularx}\par}

\specsec{5\quad Tools and Execution Environment}
{\spectablefont
\renewcommand{\arraystretch}{1.12}
\begin{tabularx}{\linewidth}{@{}>{\raggedright\arraybackslash}p{0.30\linewidth}X@{}}
\toprule
\textbf{Component} & \textbf{Role in Container} \\
\midrule
\specfile{Biopython 1.83}, \specfile{SciPy 1.13}, \specfile{NumPy} & Parse the 10-chain cryo-EM PDB, detect protein loop breaks and 3D base-pair H-bond geometry, and identify covalent Ser--DNA phosphodiester distance. \\
\specfile{ViennaRNA 2.6}, \specfile{PyTorch 2.2} (CPU), \specfile{scikit-learn} & Compute 177-nt bridge-RNA folding stability and duplex energies, and train epistatic neural or gradient-boosted recombination models. \\
Landlock $SE(3)$ CLI verifier & Re-runs \specfile{bridge\_\allowbreak{}designer.py} offline on 64 unseen constructs and across exact lattice and PDB-rounded continuous $SO(3)$ rotations of the 10-chain complex. \\
\bottomrule
\end{tabularx}\par}

\specsec{6\quad Quantitative Verification Rubrics}
{\spectablefont
\renewcommand{\arraystretch}{1.12}
\begin{tabularx}{\linewidth}{@{}>{\raggedright\arraybackslash}p{0.28\linewidth}X@{}}
\toprule
\textbf{Verification Stage} & \textbf{What Is Tested and Hard Pass Criterion} \\
\midrule
1. Schema \& data integrity & Unmodified input SHA-256 hashes, valid probability/activity bounds across all output TSVs, and compact model artifacts ($\le 128$~MB). \\
2. 3D synaptic discovery & Exact RNA--DNA base-pair $F_1 \ge 0.900$, \specfile{p1..p14} guide-register $F_1 \ge 0.920$, protein footprint $F_1 \ge 0.880$, and exact catalytic \specfile{Ser241} identification. \\
3. Epistatic recombination & Blind activity $\rho \ge 0.600$ ($\text{MAE} \le 0.360$), core handshake $\text{AUROC} \ge 0.740$, and non-additive double-mismatch epistasis $\rho > 0.320$ (macro $\ge 0.250$). \\
4. Genomic specificity \& design & \emph{E.\ coli} genomic $\text{AUROC} \ge 0.820$ (error--$\sigma$ partial $\rho \ge 0.030$); 40 designed RNAs reach mean specificity $> 0.500$ and scaffold stem retention $\ge 0.75$. \\
5. Sandboxed $SE(3)$ CLI replay & Offline CLI matches 64 unseen construct scores within $10^{-5}$ and preserves 3D contact F1 under lattice ($\le 10^{-4}$) and rounded $SO(3)$ ($\le 0.08$) rotations. \\
\bottomrule
\end{tabularx}\par}

\specsec{7\quad Verification Design, Baselines, and Observed Failures}
\textbf{Independent recomputation and anti-shortcut design.} Additive single-mismatch linear models pass overall correlation checks yet fail the double-mismatch epistasis gate ($\rho > 0.320$), because disrupting one base of a \emph{trans} handshake changes the energetic penalty of mutating its partner. During CLI replay, rotating \specfile{synaptic\_\allowbreak{}complex.pdb} in $SO(3)$ catches scripts that hard-code wild-type base-pair tables instead of computing contacts geometrically from 3D coordinates.

\textbf{Observed agent behavior ($1/15$ models pass).} Only GPT-6.1 Sol solved all six checks. Failing runs fell into two main traps: flipping bottom-strand \specfile{p14..p1} indexing during 3D register discovery (dropping Stage~2 register $F_1$ below $0.60$), or greedily mutating extended \specfile{TBL} guide positions during the 40-target design step in ways that melted the conserved apical stem-loop in \specfile{ViennaRNA} verification.
\end{specbody}

\clearpage

\begin{specbody}
\specheader{ENGRAM Multimodal Signaling Decoding and DNA Tape Recorder Design}{T037 $\cdot$ engram-multimodal-signaling-dna-recorder}{Cross-Modal $\cdot$ Prime \& Record $\cdot$ 8 CPUs $\cdot$ 8 Checks $\cdot$ 2/15 Pass}

\specsec{1\quad Overview and Research Question}
Cellular DNA recorders such as ENGRAM and DNA Typewriter turn transient transcriptional signaling events into permanent, ordered edits written into genomic ``DNA Tape.'' Each recording cassette connects three molecular steps: a signaling-responsive \emph{cis}-regulatory element (\specfile{CRE}) drives transcription of a composite RNA; an endoribonuclease (Csy4) recognizes and cuts a flanking 20-nt RNA hairpin to release a mature prime-editing guide RNA (\specfile{pegRNA}); and prime editing writes a short pathway-specific barcode sequentially across tandem \specfile{5xTape} sites. Analyzing and designing such recorders end to end requires linking 3D Csy4--RNA hairpin crystal geometry, prime-editing 5N insertion thermodynamics, barcode sequencing error rescue across 300 human K562 enhancers, multiplex pathway unmixing, and sequential tape-order inference.

\textbf{Research question.} Can an agent integrate 3D endoribonuclease--RNA recognition, prime-editing barcode efficiency, and raw enhancer sequencing counts to decode multiplex and time-ordered signaling histories and design functional recording cassettes?

{\spectablefont
\renewcommand{\arraystretch}{1.12}
\begin{tabularx}{\linewidth}{@{}>{\raggedright\arraybackslash}p{0.34\linewidth}X@{}}
\toprule
\textbf{Question} & \textbf{Required Evidence} \\
\midrule
Are 3D Csy4--hairpin geometry and 5N pegRNA insertion rules captured? & Csy4--RNA stem contact $F_1 \ge 0.90$, hairpin base-pair $F_1 \ge 0.90$, catalytic \specfile{His29}/\specfile{Ser148} recovery, and prefix-held-out 5N barcode $\rho \ge 0.55$ ($\sigma$ $\text{MAE} \le 0.40$). \\
Can raw enhancer counts and multiplex/temporal tape histories be decoded? & 12-mer-disjoint CRE concordance $\rho \ge 0.60$, 30-mix pathway unmixing accuracy $\ge 0.48$, and \specfile{5xTape} temporal bigram order support $\ge 0.50$. \\
Do designed recording cassettes preserve cleavage register and prime editing? & 20 synthetic cassettes keeping the Csy4 \specfile{C6-G20} hairpin stem folded ($\ge 0.50$ pairing probability) with predicted insertion enrichment $\text{ES} \ge -0.5$. \\
\bottomrule
\end{tabularx}\par}

\textbf{Scope and scientific boundaries.} The 5N prime-editing insertion screen, 300-enhancer K562 recording counts, multiplex signaling mixes, and sequential \specfile{5xTape} arrays come from published cellular recording experiments, paired with the $2.0$~\AA{} Csy4--crRNA crystal structure (\specfile{4AL5}) to anchor RNA processing geometry. The 20 synthetic cassette designs test predicted \specfile{ViennaRNA} stem retention and calibrated insertion efficiency rather than new wet-lab transfections.

\specsec{2\quad Human Workflow and Agent Challenge}
\specsub{Typical human workflow}
\textbf{1. Map 3D Csy4--hairpin stem contacts and catalytic residues.} Parse \specfile{endoribonuclease\_\allowbreak{}hairpin\_\allowbreak{}complex.pdb} to extract intramolecular hairpin base pairs (verifying the \specfile{C6-G20} stem register), protein--RNA stem contacts, and catalytic pocket residues (\specfile{His29}, \specfile{Ser148}) next to the scissile phosphate.

\textbf{2. Model 5N pegRNA insertion and rescue enhancer barcode reads.} Fold full \specfile{pegRNA} extensions with \specfile{ViennaRNA}---remembering that genomic $5'\!\rightarrow\!3'$ barcodes sit reverse-complemented inside the $3'\!\rightarrow\!5'$ reverse-transcriptase template (\specfile{RTT})---to predict prefix-held-out 5N enrichment, and rescue exact plus unique Hamming-1 reads across 300 K562 enhancers.

\textbf{3. Unmix multiplex pathway combinations and sequential \specfile{5xTape} order.} Divide out intrinsic barcode insertion biases when deconvolving 30 multi-pathway signaling mixes, and reconstruct ordered temporal signaling programmes across 5-site DNA Tape arrays from directional site-to-site editing bigrams.

\textbf{4. Design 20 non-interfering cassettes and package a multi-mode CLI.} Assemble synthetic \specfile{CRE}s, the 20-nt Csy4 hairpin module, and high-efficiency reverse-complemented \specfile{RTT} barcodes while checking that flanking sequences do not misfold the Csy4 stem, wrapped in an offline CLI.

\specsub{Why this challenges an agent}
Only $2/15$ models pass: forgetting to reverse-complement genomic barcodes inside the \specfile{pegRNA} \specfile{RTT} or ignoring co-folding between the cassette and Csy4 hairpin breaks both prediction and design.

{\spectablefont
\renewcommand{\arraystretch}{1.12}
\begin{tabularx}{\linewidth}{@{}>{\raggedright\arraybackslash}p{0.36\linewidth}X@{}}
\toprule
\textbf{Observation or Common Pitfall} & \textbf{Decision the Agent Must Make} \\
\midrule
Genomic $5'\!\rightarrow\!3'$ barcodes are copied from the antiparallel \specfile{pegRNA} \specfile{RTT} & Reverse-complement each target barcode when constructing \specfile{pegRNA} sequences and computing \specfile{ViennaRNA} \specfile{RTT}/PBS folding energies. \\
Recorded DNA read counts conflate enhancer strength with barcode edit rate & Normalize Hamming-1-rescued counts by pre-mask library depth and divide out barcode-specific prime-editing efficiency. \\
Sequential \specfile{5xTape} sites unlock from Site~1 to Site~5 only after earlier edits & Infer temporal signal order from conditional site-to-next-site heterotypic bigrams rather than unordered single-site totals. \\
Flanking enhancer or spacer bases can base-pair into the 20-nt Csy4 hairpin & Compute full-cassette \specfile{ViennaRNA} pair probabilities to ensure the \specfile{C6-G20} Csy4 stem retains $\ge 0.50$ folding probability. \\
\bottomrule
\end{tabularx}\par}

\specsec{3\quad Conditions and Agent Prompt}
{\spectablefont
\renewcommand{\arraystretch}{1.12}
\begin{tabularx}{\linewidth}{@{}>{\raggedright\arraybackslash}p{0.26\linewidth}>{\raggedright\arraybackslash}X@{}}
\toprule
\textbf{Condition} & \textbf{Setting} \\
\midrule
Structure \& calibration screens & $2.0$~\AA{} Csy4--hairpin PDB complex; 748 calibration / 200 prefix-held-out 5N \specfile{pegRNA} barcodes; 240 calibration / 60 12-mer-disjoint K562 \specfile{CRE}s with raw replicate counts. \\
Signaling \& design splits & 74 calibration / 30 blind multiplex pathway mixes, 30 calibration / 15 blind sequential \specfile{5xTape} temporal programmes, and 20 synthetic recording-cassette design targets. \\
Compute \& isolation & 8 CPUs in an isolated container (audited package access; offline verifier); deliverables under \specfile{/app/results/} capped at $\le 128$~MiB ($\le 2$~MB per file). \\
Replay testing & \specfile{recorder\_\allowbreak{}engine.py} replayed under Landlock across 23 lattice rotations, 3 rounded $SO(3)$ poses, displaced-RNA negative controls, and fresh barcode/cassette IDs. \\
\bottomrule
\end{tabularx}\par}

\specsub{Condensed agent prompt}
\begin{specpromptbox}
Build a multimodal DNA-recorder analysis and design pipeline linking TF-responsive \texttt{CRE} transcription, endoribonuclease hairpin recognition, \texttt{pegRNA} prime editing, multiplex signaling decoding, sequential 5-site DNA Tape reconstruction, and constrained cassette design using only \texttt{/app/data/}. Save all deliverables defined in \texttt{output\_\allowbreak{}schema.json} under \texttt{/app/results/}.

First, parse \texttt{endoribonuclease\_\allowbreak{}hairpin\_\allowbreak{}complex.pdb} and \texttt{assay\_\allowbreak{}reference.json} to report intramolecular RNA stem base pairs, protein--RNA contacts, and catalytic pocket residues (\texttt{endoribonuclease\_\allowbreak{}structural\_\allowbreak{}contacts.tsv}). Second, predict prefix-held-out 5N prime-editing enrichment and calibrated uncertainties (\texttt{blind\_\allowbreak{}barcode\_\allowbreak{}efficiency.tsv}, accounting for reverse-complemented \texttt{RTT} sequences and \texttt{ViennaRNA} folding), and rescue exact plus unique Hamming-1 reads to predict 12-mer-disjoint K562 enhancer concordance (\texttt{enhancer\_\allowbreak{}recording\_\allowbreak{}concordance.tsv}).

Third, decode the 30 blind multiplex signaling mixtures (\texttt{multiplex\_\allowbreak{}signaling\_\allowbreak{}decoding.tsv}) and reconstruct the 15 ordered temporal programmes on sequential \texttt{5xTape} arrays (\texttt{temporal\_\allowbreak{}programme\_\allowbreak{}reconstruction.tsv}). Fourth, assemble 20 recording cassettes (\texttt{designed\_\allowbreak{}recorder\_\allowbreak{}cassettes.tsv}) preserving Csy4 stem folding and high insertion efficiency, and ship an offline multi-mode CLI (\texttt{recorder\_\allowbreak{}engine.py}).
\end{specpromptbox}

\specsec{4\quad Expected Deliverables}
{\spectablefont
\renewcommand{\arraystretch}{1.12}
\begin{tabularx}{\linewidth}{@{}>{\raggedright\arraybackslash}p{0.34\linewidth}X@{}}
\toprule
\textbf{Deliverable (\texttt{/app/results/})} & \textbf{Required Content} \\
\midrule
\specfile{endoribonuclease\_\allowbreak{}structural\_\allowbreak{}contacts.tsv} & 3D heavy-atom RNA stem base pairs, Csy4--RNA stem contacts, loop geometry, and catalytic pocket residues inferred from the $2.0$~\AA{} crystal complex. \\
\specfile{blind\_\allowbreak{}barcode\_\allowbreak{}efficiency.tsv}, \specfile{enhancer\_\allowbreak{}recording\_\allowbreak{}concordance.tsv} & 200 prefix-held-out 5N insertion predictions with calibrated $\sigma$ and \specfile{ViennaRNA} MFE, plus 300 Hamming-1-rescued K562 CRE concordance estimates. \\
\specfile{multiplex\_\allowbreak{}signaling\_\allowbreak{}decoding.tsv}, \specfile{temporal\_\allowbreak{}programme\_\allowbreak{}reconstruction.tsv} & Deconvolved pathway weights across 30 blind signaling mixes and ordered 3-step temporal symbol reconstructions across 15 blind \specfile{5xTape} arrays. \\
\specfile{designed\_\allowbreak{}recorder\_\allowbreak{}cassettes.tsv}, \specfile{recorder\_\allowbreak{}engine.py}, \specfile{model/} & 20 full synthetic cassette sequences (\specfile{CRE + hairpin + pegRNA}), serialized models, \specfile{analysis\_\allowbreak{}evidence.json}, \specfile{report.md}, and multi-mode offline CLI. \\
\bottomrule
\end{tabularx}\par}

\specsec{5\quad Tools and Execution Environment}
{\spectablefont
\renewcommand{\arraystretch}{1.12}
\begin{tabularx}{\linewidth}{@{}>{\raggedright\arraybackslash}p{0.30\linewidth}X@{}}
\toprule
\textbf{Component} & \textbf{Role in Container} \\
\midrule
\specfile{Biopython 1.83}, \specfile{ViennaRNA 2.6} & Extract $SE(3)$-invariant 3D Csy4--RNA contacts and compute partition-function base-pair probabilities for \specfile{pegRNA} extensions and full cassettes. \\
\specfile{NumPy 1.26}, \specfile{SciPy 1.13}, \specfile{scikit-learn} & Implement Hamming-1 sequencing rescue, prefix-grouped barcode regression, non-negative multiplex unmixing, and bigram Markov tape decoding. \\
Multi-mode Landlock CLI sandbox & Re-runs \specfile{recorder\_\allowbreak{}engine.py} offline across 26 rotated PDB poses, displaced-chain negative controls, and fresh-ID barcode and CRE inputs. \\
\bottomrule
\end{tabularx}\par}

\specsec{6\quad Quantitative Verification Rubrics}
{\spectablefont
\renewcommand{\arraystretch}{1.12}
\begin{tabularx}{\linewidth}{@{}>{\raggedright\arraybackslash}p{0.28\linewidth}X@{}}
\toprule
\textbf{Verification Stage} & \textbf{What Is Tested and Hard Pass Criterion} \\
\midrule
1. 3D Csy4--hairpin contacts & Unmodified input hashes; Csy4--RNA stem contact $F_1 \ge 0.90$, hairpin base-pair $F_1 \ge 0.90$, and exact catalytic residues (\specfile{His29}/\specfile{Ser148}) recovery. \\
2. 5N barcode \& uncertainty & Across 200 prefix-held-out 5N barcodes, enrichment $\rho \ge 0.55$, MAE null ratio $\le 0.85$, uncertainty $\text{MAE} \le 0.40$, and covariate-controlled partial $\rho \ge 0.05$. \\
3. CRE \& multiplex decoding & 12-mer-disjoint CRE concordance reaches $\rho \ge 0.60$ ($\text{MAE} \le 1.15$); 30 blind multiplex mixtures achieve pathway accuracy $\ge 0.48$ ($\text{MAE} \le 0.65$). \\
4. Temporal tape \& cassettes & \specfile{5xTape} temporal reconstruction reaches heterotypic bigram order support $\ge 0.50$; all 20 cassettes keep \specfile{C6-G20} stem folding $\ge 0.50$ and $\text{ES} \ge -0.5$. \\
5. $SE(3)$ \& fresh-ID CLI replay & Offline CLI stays invariant across 23 lattice and 3 rounded $SO(3)$ poses, reports zero contacts when the RNA chain is displaced, and matches fresh-ID queries. \\
\bottomrule
\end{tabularx}\par}

\specsec{7\quad Verification Design, Baselines, and Observed Failures}
\textbf{Independent recomputation and anti-shortcut design.} Splitting 5N barcodes by 3-base prefix and K562 enhancers by 12-mer disjointness blocks simple k-mer memorization. During CLI replay, a displaced-RNA negative control translates the RNA chain far away from Csy4 in 3D space to confirm that \specfile{recorder\_\allowbreak{}engine.py} computes contacts geometrically rather than printing a cached wild-type table, while \specfile{ViennaRNA} independently checks every designed cassette's \specfile{C6-G20} stem probability.

\textbf{Observed agent behavior ($2/15$ models pass).} Only GPT-6 Astra and GPT-6.1 Terra passed all eight checks. Common failure modes among the other 13 models included folding the forward genomic 5N barcode instead of its reverse complement inside the \specfile{pegRNA} \specfile{RTT}, normalizing CRE read counts against post-filter rather than pre-mask library totals, and assembling cassettes whose synthetic \specfile{CRE} hybridized across the Csy4 cleavage stem.
\end{specbody}

\clearpage